\pdfoutput=1
\documentclass{article}
\usepackage{microtype,graphicx,booktabs,multirow}
\usepackage[hyperfootnotes=false]{hyperref}

\usepackage[preprint]{icml2027}
\hypersetup{pdfsubject={Preprint on the query complexity of diffusion sampling}}
\usepackage{bookmark}
\usepackage{flushend}
\usepackage{amsmath,amssymb,amsthm,mathtools}
\usepackage{enumitem}
\usepackage{tikz}
\usetikzlibrary{arrows.meta}
\newtheorem{stepbound}{Lemma}
\newtheorem{theorem}{Theorem}
\newtheorem{proposition}[theorem]{Proposition}
\newtheorem{lemma}[theorem]{Lemma}
\newtheorem{corollary}[theorem]{Corollary}

\newcommand{\R}{\mathbb R}
\newcommand{\E}{\mathbb E}
\newcommand{\Prb}{\mathbb P}
\newcommand{\N}{\mathcal N}
\newcommand{\TV}{\operatorname{TV}}
\newcommand{\KL}{\operatorname{KL}}
\newcommand{\tr}{\operatorname{tr}}
\newcommand{\op}{\mathrm{op}}
\newcommand{\F}{\mathrm F}
\newcommand{\wh}{\widehat}
\newcommand{\dd}{\mathrm d}
\newcommand{\Cov}{\operatorname{Cov}}
\newcommand{\Var}{\operatorname{Var}}
\newcommand{\Rea}{\operatorname{Re}}
\newcommand{\ww}{\mathcal W}
\newcommand{\GG}{\mathcal G}
\newcommand{\eps}{\varepsilon}
\newcommand{\law}{\mathcal L}
\newcommand{\I}{I_d}
\newcommand{\lead}[1]{\textbf{#1.}\enspace}
\newcommand{\sech}{\operatorname{sech}}
\newcommand{\one}{\mathbf 1}
\newcommand{\En}{\mathcal E}
\newcommand{\HH}{\mathsf H}
\newcommand{\Dt}{\mathcal D_t}
\newcommand{\ind}{\mathbf 1}
\newcommand{\clip}{\operatorname{clip}}
\newcommand{\PiB}{\Pi_\beta}

\newcommand{\Ber}{\operatorname{Ber}}
\newcommand{\Prob}{\mathbb P}
\newcommand{\U}{\mathcal U}
\newcommand{\hull}{\overline{\mathrm{conv}}}
\newcommand{\Ccal}{\mathcal C}
\newcommand{\1}{\mathbf 1}
\newcommand{\norm}[1]{\lVert #1\rVert}
\newcommand{\wt}{\widetilde}
\newcommand{\ones}{\mathbf{1}}
\newcommand{\cost}{\mathcal Q}

\newcommand{\ellstar}{H_\ast}

\newcommand{\Werr}{\mathcal E}
\newcommand{\scor}{\widehat s}

\newcommand{\hidden}{\mathrm{hid}}
\newcommand{\known}{\mathrm{loc}}
\newcommand{\Qh}{\cost_{\hidden}}
\newcommand{\Qk}{\cost_{\known}}
\newcommand{\Estar}{E_{\mathrm{crit}}}

\icmltitlerunning{Score Accuracy and the Query Complexity of Diffusion Sampling}
\begin{document}
\twocolumn[
\icmltitle{Score Accuracy and the Query Complexity of Diffusion Sampling}
\begin{icmlauthorlist}
\icmlauthor{Shihao Wang}{osu}\qquad
\icmlauthor{Xueru Zhang}{osu}
\end{icmlauthorlist}
\icmlaffiliation{osu}{Department of Computer Science and Engineering,\\The Ohio State University}
\icmlcorrespondingauthor{\\Shihao Wang}{wang.17571@osu.edu}
\icmlcorrespondingauthor{\\Xueru Zhang}{zhang.12807@osu.edu}
\icmlkeywords{diffusion models, query complexity, score estimation, sampling, lower bounds}
\vskip 0.3in
]
\printAffiliationsAndNotice{\raggedright}

\bookmark[level=0,dest=section.1]{1. Introduction}
\bookmark[level=1,dest=table.caption.1]{Table 1. Comparison of query bounds}
\bookmark[level=0,dest=section.2]{2. Problem setup and main result}
\bookmark[level=1,dest=theorem.1]{Result 1. Score accuracy}
\bookmark[level=0,dest=section.3]{3. How much noise should we add?}
\bookmark[level=1,dest=figure.caption.2]{Figure 1. How noise changes the effect of a score error}
\bookmark[level=1,dest=algorithm.1]{Algorithm 1. One sampling rate}
\bookmark[level=1,dest=stepbound.1]{Lemma 1. Error on a block}
\bookmark[level=0,dest=section.4]{4. Why are the extra queries necessary?}
\bookmark[level=1,dest=stepbound.2]{Lemma 2. Doubling list sizes}
\bookmark[level=0,dest=section.5]{5. When does knowing the error location help?}
\bookmark[level=1,dest=theorem.2]{Result 2. Location given}
\bookmark[level=1,dest=theorem.3]{Result 2. Location hidden}

\bookmark[level=0,dest=section.6]{6. When do more calls stop helping?}
\bookmark[level=1,dest=theorem.4]{Result 3. Feasibility}
\bookmark[level=0,dest=section.7]{7. Related work}
\bookmark[level=0,dest=section.8]{8. An open question}
\bookmark[level=0,dest=disclosure]{AI Disclosure Statement}
\bookmark[level=0,dest=references]{References}
\bookmark[level=0,dest=proofguide]{Guide to the proofs}
\bookmark[level=0,dest=appendix.A]{Result 1. Accuracy and query cost}
\bookmark[level=1,dest=appendix.A]{A. The sampler and its accuracy guarantee}
\bookmark[level=2,dest=algorithm.2]{Algorithm 2. Adaptive steps with a fixed query budget}
\bookmark[level=1,dest=appendix.B]{B. Reconstructing scores from a few noise levels}
\bookmark[level=2,dest=subsection.B.4]{B.4. Preserving the leading constant}
\bookmark[level=1,dest=appendix.C]{C. Choosing step lengths by testing the covariance}
\bookmark[level=1,dest=appendix.D]{D. Predicting the probability flow on a short interval}
\bookmark[level=1,dest=appendix.E]{E. Sampling the endpoint of a short diffusion step}
\bookmark[level=2,dest=subsection.E.6]{E.6. A fixed mesh that preserves the error coefficient}
\bookmark[level=1,dest=appendix.F]{F. Controlling score errors at predicted locations}
\bookmark[level=1,dest=appendix.G]{G. Bounding the number of visits on the reference path}
\bookmark[level=1,dest=appendix.H]{H. Total error and query cost}
\bookmark[level=2,dest=subsection.H.2]{H.2. Proof of the upper bound}
\bookmark[level=1,dest=appendix.I]{I. Lower bounds and proof of Theorem 1}
\bookmark[level=2,dest=\getrefbykeydefault{books:common}{anchor}{appendix.I}]{Lemma I.2. A common reference}
\bookmark[level=2,dest=subsection.I.3]{I.3 to I.5. Proof of Lemma I.2}
\bookmark[level=2,dest=subsection.I.6]{I.6. Proof of Theorem 1}
\bookmark[level=0,dest=appendix.J]{Result 2. Location of the score error}
\bookmark[level=1,dest=appendix.J]{J. How many queries must each interval receive?}
\bookmark[level=2,dest=theorem.J.1]{Theorem J.1. Several possible error profiles}
\bookmark[level=1,dest=appendix.K]{K. How to spend more calls on selected intervals}
\bookmark[level=1,dest=appendix.L]{L. Reconstructing scores across an unknown interval}
\bookmark[level=2,dest=\getrefbykeydefault{fig:recovery}{anchor}{figure.caption.7}]{Figure 2. Which nodes survive both deletions?}
\bookmark[level=1,dest=appendix.M]{M. From general profiles to a single interval}
\bookmark[level=2,dest=subsection.M.1]{M.1. Proof of Theorems 2 and 3}
\bookmark[level=2,dest=subsection.M.3]{M.3. Partial location information}
\bookmark[level=0,dest=appendix.N]{Result 3. Feasibility}
\bookmark[level=1,dest=theorem.N.1]{Theorem N.1. Query bounds near the threshold}
\bookmark[level=1,dest=subsection.N.1]{N.1. Initialization by repeated fixed steps}
\bookmark[level=1,dest=subsection.N.2]{N.2. Upper bounds on the sampling error}
\bookmark[level=1,dest=subsection.N.3]{N.3. Indistinguishable targets}
\bookmark[level=0,dest=appendix.O]{Extensions and comparisons}
\bookmark[level=1,dest=appendix.O]{O. Per-level error bounds and finer grids}
\bookmark[level=1,dest=appendix.P]{P. How fixing the available levels changes the query cost}
\bookmark[level=1,dest=appendix.Q]{Q. Comparing the query bounds on a common grid}
\bookmark[level=2,dest=subsection.Q.4]{Q.4. A Jacobian threshold can be linear in the dimension}
\hypersetup{bookmarksdepth=-1}

\lefthyphenmin=3\relax
\righthyphenmin=3\relax

\begin{abstract}
How many score evaluations does a diffusion sampler need for one sample? We target the Gaussian smoothing of any law on a $d$-dimensional cube. For a fixed score oracle on a public grid, weighted mean squared error at most $E^2$ and forward KL tolerance $\delta^2$, the optimal worst-case cost is $\wt\Theta(\sqrt d+d(E/\delta)^2)$ over a polynomial range of accuracies. Our sampler takes longer steps by injecting less noise when scores are accurate. Revealing an interval containing all but $\delta^2/d$ of the error can cut the cost from nearly $d$ to nearly $\sqrt d$. For sufficiently wide intervals the rates persist almost to the critical error $(\sqrt 2+o(1))\delta$, beyond which sampling is impossible.
\end{abstract}

\section{Introduction}\label{sec:intro}

A diffusion model learns to remove Gaussian noise \citep{sohl,ddpm,song}. To generate a sample, we start with noise and repeatedly ask the model for the score, the gradient of the log density of the noisy data \citep{se}. Each evaluation estimates the score at one point and noise level. We measure sampling cost by the number of evaluations per sample \citep{edm,dpms}.

Early guarantees allow general data distributions \citep{early,llt,cll}. Faster rates often rely on additional assumptions, such as smooth scores \citep{midpoint,ddram}, low-dimensional structure \citep{intrinsic} or stronger control of score errors \citep{gcs}.

Following \citet{benton} and \citet{ccdr}, we measure score error in weighted mean square and require forward KL at most $\delta^2$. We target the Gaussian smoothing of any law on a cube. On our grid the rejection sampler of \citet{ccdr} uses $\wt O(d)$ score evaluations per sample. \citet{xp} show that samplers with a polynomial query budget may need $\wt\Omega(\sqrt d)$ distinct levels (Table~\ref{tab:compare}).

To obtain matching bounds, we start with a simple question. Once a sampler has visited enough levels, what could it gain from further calls? Asking again at the same point gives exactly the same answer. Asking at a nearby point may give a worse one, since the model is accurate only on average.

\lead{Result 1. Score accuracy explains the gap} Let $E^2$ bound the weighted mean squared error. For inverse-polynomial or larger $\delta$ and $d^{-A}\le E\le c_E\delta$ with fixed $A>0$ and small $c_E$, the optimal number of calls is $\wt\Theta(\sqrt d+d(E/\delta)^2)$. Nearly $\sqrt d$ calls suffice when $E/\delta\le d^{-1/4}$. For a small fixed ratio, nearly $d$ calls are necessary. Our sampler still visits only $\wt O(\sqrt d)$ levels. It spends the extra calls at new points on those levels.

\begin{table*}[t]
\caption{Queries per sample at forward KL tolerance $\delta^2$. Appendix~\ref{app:compare} transfers earlier bounds to our grid. The first four rows assume $d^{-A}\le E\le c_E\delta$. Results~2--3 allow background error $\delta^2/d$ and extra error $E^2$ in an interval of width $H$. Result~2 holds for $E\le c_E\delta$. For $H\ge C_H H_*$, its rates extend almost to the respective thresholds in Result~3 (Theorem~\ref{thm:threshold}). Here $H_*=\sqrt{\log(d/\delta)/d}$.}
\label{tab:compare}
\centering
\begin{tabular*}{\textwidth}{@{\extracolsep{\fill}}lll@{}}
\toprule
\textbf{Total error bound \eqref{eq:budget}} & \textbf{Guarantee} & \textbf{Total queries}\\
\midrule
\citet{benton} & Upper bound & $\wt O(d/\delta^2)$\\
\citet{ccdr} & Upper bound & $\wt O(d)$\\
\citet{xp} & Lower bound & $\wt\Omega(\sqrt d)$\\
\addlinespace[2pt]
\textbf{Ours (Result 1)} & \textbf{Matching bounds} (upper \S\ref{sec:profile}, lower \S\ref{sec:search}) & $\wt\Theta\big(\sqrt d+d(E/\delta)^2\big)$\\
\midrule
\textbf{Localized error \eqref{eq:promise}} & \textbf{Interval information} & \textbf{Optimal total queries}\\
\midrule
\multirow{3}{*}{\textbf{Result 2.} Location (\S\ref{sec:location})} & Given interval, $0<H\le1$ & $\wt\Theta\big(\sqrt d+dH(E/\delta)^2\big)$\\
 & Hidden interval, $H\ge C_H H_*$ & $\wt\Theta\big(\sqrt d+d(E/\delta)^2\big)$\\
 & Hidden interval, $H\le cH_*$ & $\wt\Theta(\sqrt d)$\\
\addlinespace[2pt]
\textbf{Result 3.} Feasibility (\S\ref{sec:limit}) & $E>\Estar(H)$, given or hidden & \multirow{2}{*}{$\boldsymbol{\infty}$\quad (sampling impossible)}\\
 $H\ge C_H H_*$ & $\Estar(H)=(\sqrt{2}+o(1))\delta$ & \\
\bottomrule
\end{tabular*}
\end{table*}

\lead{Result 2. Knowing where the error lies can save a factor of nearly $\sqrt d$} Where should the extra calls go? Suppose all but a small background error lies in an interval of width $H$ in log noise standard deviation. Revealing its location multiplies the extra cost $d(E/\delta)^2$ by $H$. The width alone need not help. Fix a small $E/\delta>0$ and take $H$ a large constant times $\sqrt{\log(d/\delta)/d}$. On the same inputs the cost falls from nearly $d$ calls to nearly $\sqrt d$ when we reveal the interval. For much narrower intervals, nearby levels suffice to estimate the missing scores without locating the errors.

\lead{Result 3. Beyond a critical error, no number of calls suffices} For sufficiently wide intervals the critical error is $(\sqrt 2+o(1))\delta$ with or without the location. The optimal rates persist almost up to this limit. At $E=\sqrt 2\,\delta$, two different targets can give identical replies to every query. Even knowing the interval cannot help, since no output law meets the KL tolerance for both targets.

\lead{Our approach} Can we match the lower bound of \citet{xp} with a few calls per level on average? With accurate scores, we inject little noise and take long steps, so we need few queries. With less accurate scores, a bias can shift a step by more than its random spread. We inject more noise to reduce this relative shift. To stay close to the predicted path, we then take shorter steps and make more queries (Section~\ref{sec:profile}). We prove these extra calls are necessary by using score errors to hide changes in the target even at the right levels (Section~\ref{sec:search}).

\section{Problem setup and main result}\label{sec:results}

Result~1 closes the gap in Table~\ref{tab:compare} by showing how the optimal query count depends on the score error bound~$E^2$. Following \citet{xp}, we smooth laws on a cube with Gaussian noise. We use weighted mean square and forward KL as in \citet{benton} and \citet{ccdr}.

\lead{One sample} Let $X$ have any law $\nu$ on $[-R,R]^d$, with fixed $R>2\gamma>0$. Write $q_v$ for the law and density of $Y=X+\sqrt v Z$ for independent $Z\sim\N(0,\I)$. The target is $\pi=q_{\gamma^2}$. The sampler's output law $S$ must satisfy
\begin{equation}\label{eq:target}
                     \KL(\pi\|S)\le\delta^2 .
\end{equation}
Our only access to $\nu$ is a fixed Borel oracle. A query at $(v_k,y)$ returns an estimate $\scor_{v_k}(y)$ of $\nabla\log q_{v_k}(y)$. We seek the smallest cap on calls per run that guarantees \eqref{eq:target} for every admissible input. Queries may be adaptive. We count every oracle call, including those made in parallel.

\lead{Available levels} In inverse noise $t=1/\sqrt v$ we start at $a=\delta/(2\sqrt d L)$, where Gaussian noise nearly hides $X$, and stop at $T=1/\gamma$. Here $n=d/\delta$ and $L=\log n$. The step test in Section~\ref{sec:profile} can query down to $a/2$.

We estimate scores between points of a fixed public grid by sampling nearby levels. The available noise variances are geometrically spaced \citep[cf.][Eq.~11]{ccdr}. In log noise $x=\log(T/t)$ take $0=x_1<\cdots<x_K=X_*=\log(2T/a)$ with spacing $\Delta=X_*/\lceil X_*(d+L)L\rceil$. Then $K=\Theta(dL^2)$ and $v_k=v(x_k)=\gamma^2e^{2x_k}$.

\lead{Error at one level} The best predictor of $Z$ from $Y$ in mean square is $-\sqrt v\,\nabla\log q_v(Y)$ \citep{vincent,efron}. Using $-\sqrt v\,\scor_v(Y)$ instead incurs excess loss
\begin{equation}\label{eq:z}
 z(x)=v\,\E_{Y\sim q_v}\|\scor_v(Y)-\nabla\log q_v(Y)\|^2.
\end{equation}

\lead{Combining levels} For a fixed loss per level, doubling the number of levels doubles the unweighted sum. The path KL bound in Section~\ref{sec:profile} suggests weighting the mean squared score error $e_k^2=z(x_k)/v_k$ by the variance increment. For $r=e^{2\Delta}-1$, let $\Delta_k=v_{k+1}-v_k=rv_k$ for $k<K$ and $\Delta_K=rv_K$. The error on a set $D$ of levels is
\begin{equation}\label{eq:weight}
 W(D)=\sum_{x_k\in D}\Delta_k e_k^2=r\sum_{x_k\in D}z(x_k).
\end{equation}
For smooth profiles this approximates $2\int_D z\,\dd x$ on intervals, since $r\sim2\Delta$. In Result~1 we tell the sampler only an upper bound $E^2$ on the total error $\En^2$,
\begin{equation}\label{eq:budget}
   \En^2=W([0,X_*])\le E^2 .
\end{equation}
Throughout, $d$ is large, $d^{-A'}\le\delta\le1/10$ for fixed $A'>0$, and tildes hide powers of $L$.

\begin{theorem}[Total error]\label{thm:main}
Fix $A>0$. For $d^{-A}\le E\le c_E\delta$, with $c_E>0$ sufficiently small, the optimal cap under \eqref{eq:budget} is
\begin{equation}\label{eq:rate}
 Q^*(d,E,\delta)=\wt\Theta\big(\sqrt d+d(E/\delta)^2\big).
\end{equation}
Our sampler uses only $O(\sqrt d\,L^{3/2})$ distinct levels per run. Every sampler satisfying \eqref{eq:target} uniformly under \eqref{eq:budget} needs $\Omega_A(\sqrt{d/\log d}+d(E/\delta)^2)$ calls in expectation even when $X$ is uniform on $\{\pm R/3\}^d$ and the oracle is exact. If its expected cost on this input is at most $d^2$, it visits $\Omega_A(\sqrt{d/\log d})$ distinct levels in expectation.
\end{theorem}

At $E/\delta=d^{-1/8}$ we need $\wt\Theta(d^{3/4})$ calls but only $\wt O(\sqrt d)$ levels. We spend the extra calls on shorter steps.

\section{How much noise should we add?}\label{sec:profile}

Shorter steps alone may just follow a biased score more closely. For the upper bound in Result~1 we use them to inject more noise without moving too far in any one step.

\begin{figure}[t]
\centering
\begin{tikzpicture}[x=1pt,y=1pt,every node/.style={inner sep=0pt,font=\footnotesize}]
\definecolor{scoreblue}{HTML}{155783}
\path[use as bounding box] (0,0) rectangle (232,72);
\foreach \xoff/\gap/\aval/\kval in {0/3.005204/{1/16}/{289/64},120/1.414214/{1}/{1}}{
 \begin{scope}[shift={(\xoff,0)}]
 \node at (56,67) {$\eta=\aval$};
 \begin{scope}[shift={(38,16)},x=11.8pt,y=1pt]
 \fill[scoreblue!20] (-3.10,0) -- plot[domain=-3.10:6.10,samples=139,variable=\u]
      (\u,{28*exp(-.5*max((\u)*(\u),(\u-\gap)^2))}) -- (6.1,0) -- cycle;
 \foreach \ctr in {0,\gap}{
   \draw[black!45,densely dotted,line width=.45pt] (\ctr,0)--(\ctr,35);}
 \draw[black!83,line width=.88pt] plot[domain=-3.10:6.10,samples=92,variable=\u]
      (\u,{28*exp(-.5*(\u)*(\u))});
 \draw[scoreblue,line width=1pt,dash pattern=on 2.6pt off 1.55pt] plot[domain=-3.1:6.10,samples=92,variable=\u]
      (\u,{28*exp(-.5*(\u-\gap)^2)});
 \draw[black!70,line width=.35pt] (-3.12,0)--(6.12,0);
 \draw[black!85,line width=.45pt,{Stealth[length=2.6pt,width=2pt]}-{Stealth[length=2.6pt,width=2pt]}] (0,35)--(\gap,35);
 \node at ({.5*\gap},41) {$\pgfmathprintnumber[fixed,precision=2]{\gap}\,\sigma$};
 \end{scope}
 \node at (56,6) {$\mathrm{KL}=\kval$};
 \end{scope}}
\end{tikzpicture}
\caption{Exact (solid) and estimated (dashed) Gaussian steps along the mean error $e$, for $ht\|e\|^2=1$. Increasing $\eta$ from $1/16$ to $1$ narrows the gap in units of $\sigma=\sqrt{2\eta h/t}$.}
\label{fig:rates}
\end{figure}
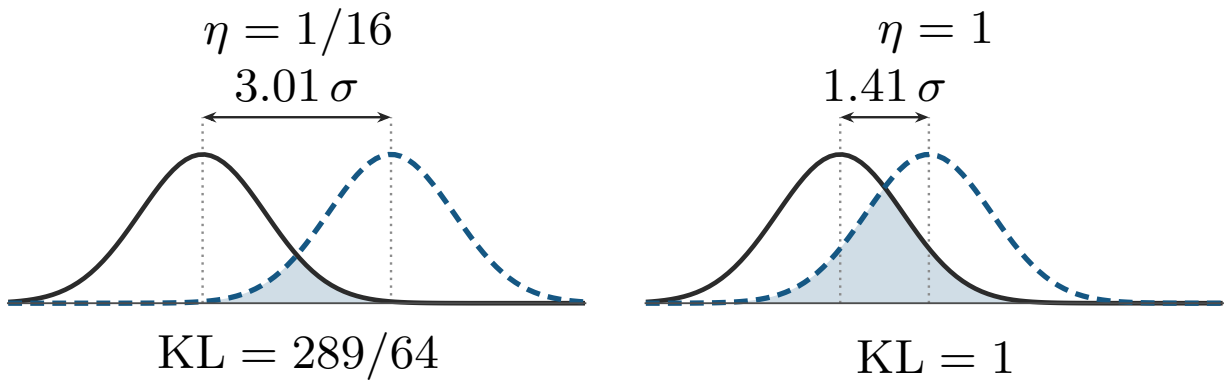

\subsection{A choice of paths to the same target}

We want to vary the noise strength while keeping $Y_t\sim p_t=\law(tX+Z)$. Then $Y_T/T$ always has law $\pi$.

The path $tX+Z$ has velocity $X$, with conditional mean $m_t(y)=\E[X\mid tX+Z=y]$. Thus $\partial_t p_t=-\nabla\cdot(p_t m_t)$. Brownian noise of variance rate $2\eta/t$ adds $(\eta/t)\Delta p_t$ to this equation. To cancel it, add $(\eta/t)\nabla\log p_t$ to the velocity. Since $\nabla\log p_t(y)=t m_t(y)-y$, we get
\begin{equation}\label{eq:flow}
\begin{aligned}
 \dd Y_t&=\big[(1+\eta)m_t(Y_t)-\eta Y_t/t\big]\,\dd t\\
        &\quad+\sqrt{2\eta/t}\,\dd B_t .
\end{aligned}
\end{equation}
For Brownian motion $B_t$ and $Y_a\sim p_a$, any deterministic piecewise constant $\eta(t)>0$ thus gives $Y_t\sim p_t$.

\lead{What the extra noise buys} Freeze the coefficients at $(t,y)$. A mean error $e=\wh m_t(y)-m_t(y)$ shifts a Gaussian step of length $h$ by $(1+\eta)he$. Its covariance is $(2\eta h/t)\I$, so the KL between the steps is
\[
 ht\|e\|^2g(\eta),\qquad g(\eta)=\frac{(1+\eta)^2}{4\eta}.
\]
Halving $h$ halves the KL but doubles the step count. Raising $\eta$ from $1/16$ to one nearly doubles the shift yet quadruples the standard deviation. The two steps become harder to distinguish (Figure~\ref{fig:rates}).

The same $g(\eta)$ governs the entire path. If both paths start at $p_a$ and $\wh m$ is bounded and Borel, Girsanov's theorem gives the KL from the exact path to the estimated path as
\begin{equation}\label{eq:charge}
       \int_a^T g(\eta)\,t\,\E_{p_t}\|\wh m_t-m_t\|^2\,\dd t .
\end{equation}
To relate \eqref{eq:charge} to the score loss \eqref{eq:z}, suppose we had scores at every level. Write $F_x=\sqrt v\,\nabla\log q_v$ and $x(t)=\log(T/t)$. Since $t m_t(y)=y+F_{x(t)}(y/t)$, substituting the estimated score and projecting onto the radius-$R\sqrt d$ ball gives $t^2\E_{p_t}\|\wh m_t-m_t\|^2\le z(x(t))$. As $|\dd x|=\dd t/t$, constant $\eta$ costs at most $g(\eta)\int_0^{\log(T/a)}z(x)\,\dd x$.

\subsection{How much noise can we afford?}\label{sec:afford}

Why not minimize $g$ at $\eta=1$? We predict the motion and correct it by rejection sampling. To keep the correction local, we limit the noise displacement, about $\sqrt{2d\eta/B}$ at $B$ steps per unit of log time. Take $\eta=B/d$ for $B\le d$, ignoring logarithms. Then $g(\eta)\asymp d/B$. For integrated error $O(E^2)$ it suffices that
\[
           (d/B)E^2\lesssim\delta^2
       \quad\Longrightarrow\quad B\gtrsim d(E/\delta)^2 .
\]

\lead{Where the $\sqrt d$ term comes from} Even with exact scores, a long step can miss a sharp change in velocity. The velocity has Jacobian $\nabla m_t=tC_t$ for $C_t(y)=\Cov(X\mid tX+Z=y)$ \citep{deriv}. For equiprobable $X=\pm R\ones$, one unknown sign gives $\|C_t(0)\|_{\F}=R^2d$. Yet for large $t\sqrt d$ the coordinate sum usually reveals the sign. In general, large covariance signals a rapid drop in uncertainty \citep{mont,benton},
\[
 -\frac{\dd}{\dd t}\E_{p_t}\tr C_t=2t\,\E_{p_t}\|C_t\|_{\F}^2 .
\]
The drop is at most $R^2d$. By Cauchy--Schwarz we get $\int_a^T\E\|C_t\|_{\F}\dd t=O(\sqrt{dL})$. This suggests a $\wt O(\sqrt d)$ baseline if we split steps where $h\|C_t\|_{\F}$ exceeds $\theta=c_\theta/L$.

\subsection{Turning the path into a sampler}

Algorithm~\ref{alg:rates} uses the mean to decide whether to split, predict the motion and correct the endpoint. How can a few levels supply this mean at times chosen adaptively?

\lead{Reusing levels} On a time block of width $w\asymp1/\sqrt{dL}$ each Gaussian center moves at most $R\sqrt d\,w$. A degree-$O(L)$ polynomial then approximates $m_t(y)$ for typical $y$. Use $O(L)$ Chebyshev bins per block and draw one level per interior bin. At each $y$ fit by weighted least squares to
\[
 U_k(y)=\Pi\!\left(\frac{y+t_k^{-1}\scor_{v_k}(y/t_k)}{t_k}\right)
\]
at $t_k=1/\sqrt{v_k}$. Here $\Pi$ projects onto the radius-$R\sqrt d$ ball. Project the fit as well to obtain $\wh m_t(y)$ (Appendix~\ref{app:grid}).

Reuse $O(\sqrt d\,L^{3/2})$ levels per run. Redraw between runs so errors cannot target a fixed set (Theorem~\ref{pool:minimum}).

\lead{Split decision} For $V\sim\N(0,\I)$ we have $\E\|C_tV\|^2=\|C_t\|_{\F}^2$. Since $\nabla m_t=tC_t$, two means probe $C_tV$. Set $\rho=b_0/(t\sqrt d)$ for small $b_0$ and normalize to offset the variance of $\rho V$,
\[
 y_\pm=\frac{y\pm\rho V}{\sqrt{1+\rho^2}},\qquad
 \tilde t=\frac{t}{\sqrt{1+\rho^2}} .
\]
For $y\sim p_t$ independent of $V$, both points have law $p_{\tilde t}$, where we control the error. Divide $\wh m_{\tilde t}(y_+)-\wh m_{\tilde t}(y_-)$ by $2t\rho/(1+\rho^2)$. A tiny error can flip a hard vote, giving infinite conditional KL. As the norm rises from $\theta/h$ to $2\theta/h$, raise the chance of a yes vote linearly from $0.001$ to $0.999$. Split if at least $1/24$ of $O(L)$ directions vote yes.

\lead{Prediction} Even on an accepted step the mean velocity can move us much farther than the noise. Start with $z_{t+r}=y+r\wh m_t(y)$. Integrate the fitted mean along each prediction to get the next. Perturb the query points since \eqref{eq:z} need not control errors on this path.

\lead{Endpoint correction} It remains to sample the displacement from $z_{t+h}$. Set $\tau^2=2\eta\log(1+h/t)$. In time $u=\log(1+r/t)/\log(1+h/t)$ the residual $(Y_{t+r}-z_{t+r})/\tau$ has unit diffusion coefficient. Dropping its drift gives a Gaussian proposal. Rejection sampling with clipped drift gives an approximate draw $\xi$ at $u=1$.

\begin{algorithm}[t]
\caption{Sampling at rate $B\in[\sqrt d,d]$}\label{alg:rates}
\small
\begin{enumerate}[label=\arabic*.,leftmargin=1.65em,labelsep=.4em,nosep]
\item Draw levels (Section~\ref{grid:sample}) and independently $y\sim\N(0,\I)$.
\item Set $D=BL^2$. If $D>d$ or the fixed mesh has a smaller cap, use it from $y$ at $\eta=1$ (Section~\ref{trans:fallback}) and return $Y_T/T$.
\item Set $\eta=D/d$, $\theta=c_\theta/L$. Divide $[a,T]$ into $\lceil(T-a)\sqrt d/\theta\rceil$ equal cells. Allow $\lceil C_{\rm v}DL^2\rceil$ visits.
\item \textbf{while} cells remain, visit the first cell $[t,t+h]$. If out of visits, return $G/T$ for fresh $G\sim\N(0,2\I)$.
\item \quad \textbf{Split decision.} Split if $h/t>c_z/(DL)$. Otherwise accept if $h\le\theta/d$ and vote (Section~\ref{mesh:vote}) if $h>\theta/d$.
\item \quad On a split, cut uniformly in the middle third and continue with the left child.
\item \quad \textbf{Prediction.} Refine $z$ for $O(L)$ rounds via \eqref{pilot:rule}.
\item \quad \textbf{Endpoint correction.} Draw $\xi$ (Section~\ref{trans:finite}), update $y\gets z_{t+h}+\tau\xi$ and remove the accepted cell.
\item \textbf{return} $y/T$.
\end{enumerate}
\end{algorithm}

\subsection{Why repeated calls do not multiply the error}\label{sec:local}

We bound the error of each fit, then track its KL cost by step length. This explains the factor $L^2$ in $D=BL^2$.

\begin{stepbound}[Error on a block]\label{lem:reuse}
In the adaptive branch the expected KL cost in \eqref{assembly:charge} of score errors on a time block $\mathcal B$ of width $w$ is at most
\[
 C(d/B)\big(W(x(\mathcal B))+wn^{-16}\big).
\]
\end{stepbound}

\begin{proof}
With fitting weight $\omega_k$, the coefficient of $z(x_k)$ is $\alpha_k=\omega_k/t_k^2$. Sampling within bins proportionally to $1/\alpha_k$ equalizes expected weights at $O(\Delta)$ by \eqref{grid:draw}. Thus
\[
 W_{\mathcal B}=wn^{-16}+\sum_{k\text{ drawn in }\mathcal B}\alpha_k z(x_k)
\]
has expectation $O(W(x(\mathcal B))+wn^{-16})$.

Fix the levels and potential splits. The reference uses true means and endpoints from one exact path. Apply the KL chain rule from reference to sampler before capping visits. Record decisions, perturbed locations and endpoints.

For bin $i$ let $A_i=n^{-16}+\sup_{s\in i}s\E_{p_s}\|\wh m_s-m_s\|^2$. By \eqref{grid:block}, $\sum_{i\subset\mathcal B}|i|A_i\lesssim W_{\mathcal B}$. Set $A(I)=\max_{\bar i\cap I\ne\emptyset} A_i$. For steps crossing blocks, bound this by the sum of the maxima in each block, with empty maximum zero.

\lead{Split decision} A test at $\tilde t$ on $I=[t,t+h]$ costs $O(dL^3(h/t)hA(\widetilde I))$ by \eqref{mesh:voteKL}, with $\widetilde I$ the image of $I$ under $t\mapsto\tilde t$. Along each branch $h/t$ decays geometrically from at most $c_z/(DL)$ once tests begin, giving $O(dL^2W_{\mathcal B}/D)$ by Lemma~\ref{grid:packing}.

\lead{Prediction} Independent noise would count a shared shift at every point. At offsets $0<r_1<\cdots<r_m<h$ add $\tau(Z+\mathcal W_{r_i/h})$ with one fresh standard Gaussian $Z$ and independent Brownian motion $\mathcal W$ per round. Given identical past locations, let $q(r)$ be the difference of predicted centers, so $q(0)=0$. The first location and successive increments are conditionally independent, giving KL
\[
\begin{aligned}
 &\frac{h}{2\tau^2}\left(\frac{\|q(r_1)\|^2}{h+r_1}
 +\sum_{i=2}^m\frac{\|q(r_i)-q(r_{i-1})\|^2}{r_i-r_{i-1}}\right)\\
 &\qquad\le\frac{h}{2\tau^2}\int_0^h\|q'(r)\|^2\dd r .
\end{aligned}
\]
The increments cancel any common shift. Cauchy--Schwarz on disjoint intervals gives the bound.

Initially $q'$ is the starting mean error. Later it combines errors linearly at shared locations from the last round. A visit can bias the start, but $\E[\one_{\rm visit}f(Y_t)]\le\E_{p_t}f$ for $f\ge0$. Retaining visit and acceptance indicators, \eqref{local:dom} and \eqref{pilot:transfer} bound the mean squared error at these locations by $O(A(I)/t)$. Thus \eqref{local:square} gives $O(h^2A(I)/(t\tau^2))=O(hA(I)/\eta)$ per round.

At each depth, cells with $h/t\le c_z/(DL)$ meeting bin $i$ are disjoint up to endpoints and shorter than $i$, totaling at most $3|i|$. Thus $O(L)$ rounds including the final velocity and $O(L)$ depths cost $O(L^2W_{\mathcal B}/\eta)$.

\lead{Endpoint correction} Given the start, the reference endpoint is independent of the prediction. We counted the velocity error in \eqref{trans:conditional} above. The remaining score error integrates over disjoint steps, costing $O(W_{\mathcal B}/\eta)$ by \eqref{grid:energy}. Taking $D=BL^2$ reduces the largest multiplier $L^2/\eta$ to $d/B$. Average over levels to conclude.
\end{proof}

\lead{Enforcing the cap} Section~\ref{sec:afford} bounds the covariance integral in expectation. On a reference path \eqref{count:path} bounds it by $O(DL)$ with high probability. Votes rarely split unless $h\|C_t\|_{\F}\gtrsim1/L$, and random cuts limit visits to narrow peaks. Theorem~\ref{count:thm} gives $O(DL^2)$ visits at $O(L^4)$ calls each except with probability $O(n^{-30})$. The fallback costs $O(n^{-29})$ in KL (Appendix~\ref{app:assembly}).

Clipping and simulation add $O(n^{-13})$ overall. A Gaussian start costs $o(\delta^2)$. Summing over blocks on the cheaper valid mesh, Theorem~\ref{thm:upper} gives $O(\min\{BL^8,dL^2\})$ calls and
\begin{equation}\label{eq:interface}
 \KL(\pi\|S)\le\delta^2/4+C_1(d/B)\En^2 .
\end{equation}
Taking $B=\max\{\sqrt d,2C_1d(E/\delta)^2\}$ proves the upper bound in Theorem~\ref{thm:main}.

\section{Why are the extra queries necessary?}\label{sec:search}

For the lower bound in Result~1 we hide a change in the target even at the right noise level. We compare how often a sample must reveal it with how often one query can.

Take the uniform law on $\{\pm R/3\}^d$ as our reference. Move a fraction $\alpha$ of its mass to random vertices. Write $Q$ and $P$ for the original and modified laws smoothed at $\gamma^2$. Run the sampler with the same randomness on exact scores for $Q$ and approximate scores for $P$. Let $\mathcal D$ be the event that some reply differs. Off $\mathcal D$ the outputs agree.

\subsection{What a sample must reveal}

We want a set $A$ that a sample from $P$ often hits but any fixed point rarely does. As in \citet{xp}, draw a list of $M$ independent uniform sign vectors. Let $\ell_w$ be the log density ratio of a noisy vertex $(R/3)w$ to the reference $q_v$. Under word $w$, $\ell_w$ has mean $d\mathcal I(x)$ and fluctuations of order $\sqrt d$ on $[0,1]$, by independence across signs. Here $\mathcal I$ is mutual information per sign.

Each word contributes $e^{\ell_w}/M$ to the list's density ratio. We can typically recognize a sample from the list when $d\mathcal I(x)-\log M\gg\sqrt d$. For $\log M-d\mathcal I(x)\gg\sqrt d$ its law resembles $q_v$ \citep{hanverdu,cuff}. Thus the list size sets the transition level.

To weaken each list's effect on the score, give equal mass to independent lists of sizes $N_j=2^j$ and divide it uniformly within each list. Take all $j$ with $d\mathcal I(x)=\log N_j$ somewhere in the middle third of $I=[0,1]$. Since $-\mathcal I'\asymp1$ there \citep{immse}, we get $m\asymp d$ lists, each of mass $a_0=\alpha/m$.

At $x=0$ let $A$ mean that some listed word has $\ell_w>(d\mathcal I(0)+\max_j\log N_j)/2$. Concentration gives $P(A)\ge(1-o(1))\alpha$. For fixed $y$, $\E_w e^{\ell_w(y)}=1$, so a union bound gives $\Prob_{\rm lists}(y\in A)\le e^{-\Omega(d)}$. This holds for the independent reference output too.

How much mass should we move? Hellinger distance bounds the change in $\sqrt{P(A)}$ by $\delta$ for any valid output law $S$ under $P$. Taking $\alpha=9\delta^2$ leaves
\[
 \sqrt{S(A)}\ge\sqrt{P(A)}-\sqrt{\KL(P\|S)}
                  \ge (2-o(1))\delta .
\]
Section~\ref{sec:two-costs} shows that at least half the draws meet \eqref{eq:budget}. Restricting to them at most doubles the reference hit probability. Since the outputs agree off $\mathcal D$, we get $\Prob(\mathcal D)\gtrsim\delta^2$ over the lists and sampler randomness.

\subsection{What one query can reveal}

Even a tiny change in an exact score can expose the lists. For word $w$ in slot $l$ of list $j$, put $R_l=e^{\ell_w(y)}/N_j$. The new density is $q_vD$ with $D=1-\alpha+a_0\sum_l R_l$. Our goal is to cancel $\nabla\log D$ wherever we can afford to.

Cap each $R_l$ in $D$ at scale $U$, replacing it by $\int_0^{R_l}\chi(s/U)\,\dd s$. Here $\chi$ decreases smoothly from one on $[0,1]$ to zero on $[2,\infty)$ with $|\chi'|\le2$. Call the result $D_c$. The reply
\[
       \nabla\log q_v+\nabla\log D-\nabla\log D_c
\]
equals the reference score when all $R_l\le U$. Raising $U$ hides more changes at greater cost. Taking $N_j=2^j$ avoids a factor $m$ in both the disagreement probability and the cost.

\begin{stepbound}[Doubling list sizes]\label{lem:double}
For any $m$ distinct dyadic sizes with $ma_0\le1/2$, fix $U\ge1$, $x\in[0,1]$ and $y$. Over the lists,
\[
 \Prob\{\max_l R_l>U\}\le2/U,\quad
 v\E[D\|\nabla\log D_c\|^2]\lesssim d a_0^2 U .
\]
\end{stepbound}

\begin{proof}
For a uniform word put $Z=e^{\ell_w(y)}$. Using the same $Z$ to sum the union bound over sizes gives
\[
 \sum_j N_j\Prob\{Z>N_jU\}
 =\E\!\sum_{N_j<Z/U}\!N_j\le 2/U .
\]
A slot contributes $V_l=a_0\chi(R_l/U)\nabla R_l$ to $\nabla D_c$ only if $Z<2N_jU$. Since $\sqrt v\|\nabla R_l\|\lesssim\sqrt d R_l$, summing in the opposite direction gives
\[
 v\sum_l\E\|V_l\|^2
 \lesssim da_0^2\,\E\!\left[Z\!\!\sum_{N_j\ge Z/(2U)}\!\!\frac Z{N_j}\right]
 \le 4da_0^2 U .
\]
The means could still add up. The posterior $\E_*$ of $w$ given $y$ at variance $v$ weights the uniform law by $Z$, so $\nabla\ell_w=(R/(3v))(w-\E_*w)$. Hence
\[
 \begin{aligned}
  \E\sum_l V_l&=\frac{a_0R}{3v}\Cov_*(w,\psi(\ell_w)),\\
  \psi(s)&=\sum_j\chi(e^s/(N_jU)).
 \end{aligned}
\]
Only one summand varies at a time, so $\psi$ is $4$-Lipschitz. Given $y$, signs are independent with means $\tanh\beta_i$, $\beta_i=Ry_i/(3v)$. Hence
\[
 \|\Cov_*(w)\|_{\op}\le1,\qquad
 \Var_*(\ell_w)=\sum_i\frac{\beta_i^2}{\cosh^2\beta_i}\le d.
\]
Thus $\Var_*\psi(\ell_w)\le16d$. Cauchy--Schwarz in each direction gives $v\|\E\sum_l V_l\|^2\lesssim da_0^2$.

By independence $V=\sum_l V_l$ satisfies $v\E\|V\|^2\lesssim da_0^2U$, as does $V-V_l$ by the $L^2$ triangle inequality. To weight by $D$, note $D_c\ge1/2$ and
\[
 D\le2D_c+a_0\sum_{l:R_l>2U}R_l .
\]
On each tail $V_l=0$. Replace $V$ there by $V-V_l$, independent of $R_l$. Since $a_0\sum_l\E R_l=\alpha$, we get
\[
 \E\frac{D\|V\|^2}{D_c^2}
 \le4\E\|V\|^2+4\alpha\max_l\E\|V-V_l\|^2.\qedhere
\]
\end{proof}

\subsection{Two costs on the same exact input}\label{sec:two-costs}

We want the largest cutoff the budget allows. Integrating Lemma~\ref{lem:double} against $q_v$ gives $\E_{\rm lists}z(x)\lesssim da_0^2U$ in $I$. Since the weights there sum to $O(1)$, take a small $\kappa$ and set
\[
 U=\kappa dE^2/\alpha^2\asymp E^2/(da_0^2) .
\]
If $U<1$, use true scores in $I$ since $1/U$ bounds any probability. Beyond $I$ the generating word's $\ell_w$ typically falls $\Omega(d)$ below $\log N_j$. Even cutoff $p^{40}$ for $p=d/E$ costs only $O(dp^{-40}\gamma^2/v)$ per level in expectation (Lemma~\ref{lem:code-moments}).

As $r\sum_k\gamma^2/v_k\le2$, we have $\E_{\rm lists}\En^2\le E^2/2$. At least half the draws meet \eqref{eq:budget}. Keeping only these at most doubles each fixed query's chance of revealing the change.

Fix the sampler's randomness and record all $N$ queries on the exact reference. This sequence is independent of the lists. If the runs disagree, the first differing reply must occur on this sequence. We can therefore sum over it without conditioning on earlier agreement. Averaging gives
\[
 \delta^2\lesssim\Prob(\mathcal D)\lesssim(p^{-40}+1/U)\E_QN .
\]
For $\E_QN\le d^2$, outside calls contribute $o(\delta^2)$. To reach probability of order $\delta^2$ we therefore need $\E_QN\gtrsim\delta^2U\asymp d(E/\delta)^2$ calls on the exact input.

\lead{Counting levels} This bound shrinks with $E$. To force visits even at high accuracy, pack $\asymp\sqrt{d/\log p}$ disjoint intervals of width $C\sqrt{(\log p)/d}$ in $[0,1]$. For each interval in turn, move mass $1/2$ and use true scores inside. Lemma~\ref{books:common} with zero extra allowance hides the change outside, where all calls together reveal it with probability $o(1)$. Yet $\mathcal D$ must have constant probability. Thus the same reference run visits each interval with constant probability. Summing proves Theorem~\ref{thm:main} since $\log p=O_A(\log d)$.

\section{When does knowing the error location help?}\label{sec:location}

Result~1 relates query complexity to total score error. Since KL costs add across blocks in Section~\ref{sec:profile}, we might need extra calls only where the error is large. How much can we save by knowing where that is?

For Result~2 take an interval $I\subseteq[0,1]$ of width $H$. Outside $I$, a budget $b=\delta^2/d$ can hide small score changes. At $B=\sqrt d$ it costs $O(\sqrt d\,b)=o(\delta^2)$ in \eqref{eq:interface}, leaving room for reconstruction (Section~\ref{sec:recover}). We allow extra error $E^2$ in $I$,
\begin{equation}\label{eq:promise}
 W(I^c)\le b,\qquad \En^2\le b+E^2 .
\end{equation}
The sampler knows $0<H\le1$ and $0\le E\le c_E\delta$. We compare the optimal caps $\Qk$ with $I$ given (Theorem~\ref{thm:location}) and $\Qh$ with $I$ hidden (Theorem~\ref{thm:width}).

\begin{theorem}[Known interval]\label{thm:location}
For every $0<H\le1$, the optimal cap given $I$ is
\[
             \Qk(H,E)=\wt\Theta\big(\sqrt d+dH(E/\delta)^2\big).
\]
\end{theorem}

\begin{theorem}[Hidden interval]\label{thm:width}
There are constants $0<c=c(A^\prime)<C_H$ such that, for $\ellstar=\sqrt{L/d}$, the optimal cap when the position of $I$ is unknown is
\[
 \Qh(H,E)=
 \begin{cases}
 \wt\Theta(\sqrt d), & 0<H\le c\ellstar,\\
 \wt\Theta(\sqrt d+d(E/\delta)^2),& C_H\ellstar\le H\le1 .
 \end{cases}
\]
For $H\le c\ellstar$ the upper bound requires only $W(I^c)\le b$. The fixed oracle may return arbitrary finite vectors inside $I$.
\end{theorem}

\subsection{How knowing the interval saves queries}\label{sec:given}

For Theorem~\ref{thm:location}'s upper bound, use rate $B$ near $I$ and $\sqrt d$ elsewhere. Up to logs and edge effects, Lemma~\ref{assembly:schedule} gives
\[
 \underbrace{\sqrt d+HB}_{\text{calls}}\qquad
 \underbrace{\sqrt d\,b+(d/B)E^2}_{\text{score contribution to KL}} .
\]
A single grid node may carry all of $E^2$, so we keep $B\asymp\max\{\sqrt d,d(E/\delta)^2\}$. Widen $I$ to at least $C_HH_*$ and cover nearby steps that query inside. This uses $B$ over length $O(H+H_*)$, with $H_*B=\wt O(\sqrt d)$ (Appendix~\ref{app:upper}).

For the lower bound in Theorem~\ref{thm:location}, we count calls inside $I$ so we can sum over locations in Section~\ref{sec:wide}. As in Section~\ref{sec:search}, moving mass $\alpha=9\delta^2$ forces $\Prob(\mathcal D)\gtrsim\delta^2$.

When $H\ge C_HH_*$, $d\mathcal I$ crosses $m\asymp dH$ values $\log N_j=j\log 2$ in the middle third of $I$ since $-\mathcal I'\asymp1$. Split $\alpha$ evenly among these lists. At either end $|d\mathcal I(x)-\log N_j|\gtrsim dH$ gives tails $e^{-\Omega(dH^2)}$ by \eqref{eq:info-tail}.

Grid weights in $I$ sum to $(2+o(1))H$. Budget $E^2/(4H)$ per level for $z$. Lemma~\ref{lem:double} suggests the cutoff
\[
 dU\left(\frac{\alpha}{dH}\right)^2\asymp\frac{E^2}{H}
       \quad\Longrightarrow\quad U\asymp dHE^2/\alpha^2 .
\]
If $U<1$, use true scores in $I$. At $p=n$ masking outside $I$ costs $\le2n^{-2}\le b$. For $E>0$ and $\E_Q N\le d^2$, Lemma~\ref{books:common} and \eqref{books:union} bound the reference calls $N(I)$ in $I$,
\[
 \delta^2\lesssim d^2 n^{-40}+\E_Q N(I)/U,
 \qquad \E_Q N(I)\gtrsim dH E^2/\delta^2 .
\]
With $I$ fixed, the level tests use only $b$ and force $\Omega(\sqrt{d/L})$ calls even at $E=0$. For $H<C_HH_*$ this covers $dH(E/\delta)^2=O(\sqrt{dL})$ up to logs, proving Theorem~\ref{thm:location}.

\subsection{The cost of hiding a wide interval}\label{sec:wide}

For Theorem~\ref{thm:width}'s upper bound at $H\ge C_HH_*$, use the total budget $b+E^2$ in \eqref{eq:interface}. Can searching for $I$ save calls?

For the lower bound in Theorem~\ref{thm:width}, the queries on $Q$ cannot depend on the hidden $I$. Summing the expected counts from Section~\ref{sec:given} over disjoint intervals cancels the saving,
\[
 \E_Q N\ge\sum_i\E_Q N(I_i)
 \gtrsim\underbrace{(1/H)}_{\text{locations}}\,
         \underbrace{dHE^2/\delta^2}_{\text{calls per location}} .
\]
Section~\ref{sec:given} supplies the baseline. With $\ell$ bits about $I$, the extra cost scales by $\max\{H,2^{-\ell}\}$ up to logs (Appendix~\ref{app:cases}).

\subsection{Recovering scores across a short hidden interval}\label{sec:recover}

For $H\le cH_*$, Section~\ref{sec:given} gives the baseline lower bound in Theorem~\ref{thm:width}. Theorem~\ref{thm:width}'s upper bound uses nearby levels to predict scores without locating $I$. By \eqref{eq:interface} at $B=\sqrt d$, expected weighted squared error $o(\sqrt d\,b)$ suffices.

Why does a short gap help? We can fit on a much wider block of width $w$. At its center $x_c$ let $Y=X+\sqrt{v(x_c)}Z$. Moving to $x=x_c+h$ changes the log density given $X$ by
\[
 \log R_h=-dh+\tfrac12(1-e^{-2h})\norm Z^2 .
\]
Fixed moments of $R_h$ are at most $\exp(O(dw^2))$. As $dH_*^2=L$, we can take $w$ a small fraction of $H_*$ to keep them below $n^\epsilon$ while $H/w$ stays small. Reweighting gives
\begin{equation}\label{eq:reweight}
 F_x(y)=\frac{-e^{-h}\E[ZR_h\mid Y=y]}{\E[R_h\mid Y=y]} .
\end{equation}
Complex zeros of the denominator can spoil a polynomial fit to the ratio. For typical $y$ we approximate the two parts separately by $P_0,Q_0$ of degree $m=O(L)$ with $\tfrac12 n^{-\epsilon}\le Q_0\le 2n^\epsilon$ for small $\epsilon>0$.

We know neither the coefficients nor which replies to trust. Split each block into $M=O_{A'}(L)$ equal bins and draw one uniform interior level $x'_j$ per bin. At most $k$ consecutive bins meet $I$, with $k/M,m/M$ small.

\lead{Fitting around the gap} Try deleting each run of $k$ bins. At least one covers all affected nodes. For each request fit degree-$m$ polynomials $P,Q$ to $O_j=\sqrt{v(x'_j)}\,\scor_{v(x'_j)}(y)$ by minimizing $M^{-1}\sum_{j\text{ retained}}\|P-QO_j\|^2$ plus a small quadratic penalty. Bound $Q$ as above at all nodes and the requested level. Clip and rescale the winning ratio $P/Q$.

What if we delete the wrong bins? The winning deletion and one covering all affected bins leave at least $M-2k$ common nodes outside $I$ (Figure~\ref{fig:recovery}). At each one
\[
 PQ_0-P_0Q=(P-QO_j)Q_0-(P_0-Q_0O_j)Q .
\]
After a correct deletion, the background error controls the objective for $P_0,Q_0$ up to negligible terms. The winner costs no more. Thus at every shared node, both squared residuals are bounded by $M$ times this same objective.

The left side has degree at most $2m$. Its norm exceeds the largest shared value on $O(m)$ intervals of total relative length $\lambda=O((k+m)/M)$. Chebyshev interpolation from the rest costs $\exp(O(m\sqrt\lambda))\le n^\epsilon$ (Appendix~\ref{app:recovery}). Dividing by $QQ_0$ thus controls the error even inside $I$.

Changing densities costs at most $n^{2\epsilon}$ on the good set. Each bin spreads $O(w/M)$ over $\asymp w/(M\Delta)$ levels, giving each $O(\Delta)$ in expectation. With $M$ calls per request at shared levels, Lemma~\ref{lem:repair} gives expected error $O(Mn^{12\epsilon}b)=o(\sqrt d\,b)$. Apply \eqref{eq:interface} with fresh randomness given the nodes, then average by KL convexity to prove Theorem~\ref{thm:width}.

\section{When do more calls stop helping?}\label{sec:limit}

For Result~3 we lift the restriction $E\le c_E\delta$ in Section~\ref{sec:location}. With $I$ given or hidden, let $\Estar(H)$ be the supremum of $E\ge0$ allowing a finite cap under \eqref{eq:promise}. For $H\le cH_*$ it is infinite by Theorem~\ref{thm:width}.

Why expect $\sqrt2\,\delta$ for wider intervals? At $\eta=1$, \eqref{eq:charge} costs at most $\int z\,\dd x$ in KL. For smooth $z$ the grid charges about $r/\Delta\sim2$ times as much. This suggests a total budget of $(r/\Delta)\delta^2$ including the background $b$.

\begin{theorem}[Feasibility]\label{thm:threshold}
Put $\kappa_d=r/\Delta-1/d$, $\omega=1/\sqrt{dL}$. For large constants $C_H,C_0$ and $C_H H_*\le H\le1$, with or without $I$,
\[
 \kappa_d-C_0\omega\le \Estar(H)^2/\delta^2\le\kappa_d+n^{-10}<2 .
\]
The total query rates in Theorems~\ref{thm:location} and~\ref{thm:width} hold up to $E^2/\delta^2=\kappa_d-C_0\omega$. Even revealing $I$ and all estimated scores at all positive variances need not suffice at $E^2/\delta^2=\kappa_d+n^{-10}$.
\end{theorem}

\subsection{Two targets with identical replies}

For Theorem~\ref{thm:threshold}'s upper bound on $\Estar(H)$, we adapt Section~\ref{sec:search} so two targets share every reply even given $I$. We use reflection to match their errors at each level. Let $V$ be uniform on $M$ random sign vectors scaled by $R/3$ and $V^-$ its reflection. Swapping weights gives
\[
 P_\pm=\tfrac{1\pm\theta}{2}V+\tfrac{1\mp\theta}{2}V^-,
 \qquad D=(V+V^-)/2 .
\]
A fair sign $\Sigma$ selects $P_\Sigma$. The component label $J$ agrees with $\Sigma$ with probability $(1+\theta)/2$. Subscript $x$ denotes smoothing at $v(x)$. For $Y_x\sim P_{\Sigma,x}$ set $K(x)=\mathrm I(\Sigma;Y_x)$. Both oracles return the score of $D_x$, forcing a common output law $S$. Averaging gives
\[
 \tfrac12\sum_\pm\KL(P_{\pm,0}\|S)= K(0)+\KL(D_0\|S).
\]
Hence $K(0)>\delta^2$ rules out success. By reflection $K(x)=\KL(P_{\pm,x}\|D_x)$ for either sign. The heat equation gives $-K'(x)=z(x)$ \citep{verdu}, so the error integrated over $I$ equals the information lost about $\Sigma$ there.

To make $K$ drop from just above $\delta^2$ to nearly zero in $I$, choose $\theta$ with $\mathrm I(\Sigma;J)=(1+n^{-12})\delta^2$. Center the transition at the midpoint $x_c$ with $|\log M-d\mathcal I(x_c)|\le1$.

At the first quarter point $x_-$ use the test of Section~\ref{sec:search} with threshold $u_-=(d\mathcal I(x_-)+\log M)/2$. The generating word typically passes and its reflection fails. Other slots pass with total probability at most $Me^{-u_-}$. By the third quarter $x_+$ both lists resemble the reference. Appendix~\ref{app:threshold} gives one list with error $e\le n^{-60}$ in recovering $J$ at $x_-$ and $K(x_+)\le n^{-60}$. Thus $K(x_-)\ge\mathrm I(\Sigma;J)-h_2(e)>\delta^2$ for binary entropy $h_2$.

\lead{From the curve to the grid} A grid node could hit a peak of $z$. Reflection gives both targets the same curve. Scaling the words by $e^{-\tau}$ for uniform $\tau\in[0,\Delta]$ shifts it to $z(x+\tau)$ while $K(\tau)\ge K(x_-)>\delta^2$. Averaging gives
\[
 \E_\tau\En^2
 =\frac r\Delta\int_0^{X_*+\Delta}\!\!z(x)\,\dd x
 =\frac r\Delta\big[K(0)-K(X_*+\Delta)\big].
\]
Cells starting outside $I$ miss its middle half, so $\E_\tau W(I^c)=O(n^{-60}\log n)$. Choose a shift with $\En^2+n^5W(I^c)$ at most its mean. Since $K(0)\le\mathrm I(\Sigma;J)$, both targets meet $W(I^c)\le b$ and $\En^2/\delta^2\le r/\Delta+n^{-10}$. Subtracting $b/\delta^2$ leaves $\kappa_d+n^{-10}$.

\subsection{Sampling just below the threshold}

For Theorem~\ref{thm:threshold}'s lower bound on $\Estar(H)$ and its query upper bounds, we must sample just below the cost of hiding the pair. With grid weight $r$ and spacing $\Delta$, our goal is
\[
 \KL(\pi\|S)\le
 (1+O(\omega))\frac{\Delta}{r}\En^2+O(\omega\delta^2).
\]
At $E^2/\delta^2=\kappa_d-C_0\omega$ we have $\En^2\le(r/\Delta-C_0\omega)\delta^2$, so large $C_0$ absorbs the losses. Even at $B=d$, \eqref{eq:interface} hides a constant and reserves $\delta^2/4$. The fit and the simulation must preserve $\Delta/r$, leaving only $O(\omega\delta^2)$ for initialization.

\lead{Fitting between levels} At $\eta=1$, integrated score error bounds \eqref{eq:charge}. To preserve the leading coefficient, each node should carry weight at most $\Delta$ on average. Fit normalized replies by weighted least squares on blocks of width $h\asymp\omega^{3/2}$. For typical $y$, $F_x(y)$ is analytic on a disk of radius $\asymp\omega$, so fixed degree gives inverse polynomial accuracy.

In the analysis, subtract the Taylor polynomial of $F_x$ from both data and fit. Write the centered data as the centered fit $P$ plus a residual $u$. The fit uses only node weights. The loss also weights each node by its density ratio $\rho=1+O(h/\omega)$ to the block center. Orthogonality gives
\[
 |\langle P,u\rangle_\rho|=|\langle P,(\rho-1)u\rangle|
 \lesssim (h/\omega)\|P\|_\rho\|u\|_\rho .
\]
Completing the square gives $\|P\|_\rho^2\le(1+O(\omega))\|P+u\|_\rho^2$.

Approximate $\rho$ by an affine $\rho_1$ within $O(\omega)$. For $\rho_1\|P\|^2$ we match trapezoidal moments on $O_{A'}(1)$ random nodes (Lemma~\ref{fit:new}). Balancing the integration error $(\Delta/h)^2$ with $(h/\omega)^2$ gives $h\asymp\sqrt{\Delta\omega}$. Since each node has expected weight at most $\Delta$, the leading term is bounded by $\Delta\sum_k z(x_k)=(\Delta/r)\En^2$.

\lead{Simulating a step} Using \eqref{trans:entropy} would double this cost. At $\eta=1$, multiplying \eqref{eq:flow} by $t$ cancels the linear drift. In time $s=t^2$, $U_s=tY_t$ solves
\[
 \dd U_s=m_{\sqrt s}(U_s/\sqrt s)\,\dd s+\dd \widetilde B_s .
\]
On short fixed steps a direct endpoint comparison costs $O(n^{-40})$ extra KL and keeps the factor $1/2$ in \eqref{trans:fixed}. Since $\dd s/2=t\,\dd t$, we retain coefficient one in \eqref{eq:charge}.

\lead{Starting the path} A Gaussian start can cost $\Theta(\delta^2/L^2)$, above our margin. For $t\in[a,2a]$ we have $x>1$, outside $I$. Run from $a$ to $2a$ and reset $y$ to $(y+\sqrt3G)/2$ with fresh standard Gaussian $G$. Each exact cycle preserves $p_a$ and at least halves distances under shared noise. With one independent fit, $O(L)$ cycles cost $O(Lb)$ in KL (Lemma~\ref{warm:new}).

\lead{Query upper bounds in Theorem~\ref{thm:threshold}} Near the threshold, fixed steps throughout cost $\wt O(d)$ for hidden $I$. Knowing $I$ lets us switch to adaptive steps at $B_0=\sqrt{dL}$ beyond distance $H/4$. This adds $O(db/B_0)=O(\omega\delta^2)$ in KL and limits fixed steps to length $O(H)$, giving $\wt O(\sqrt d+dH)$ calls.

\lead{Query lower bounds in Theorem~\ref{thm:threshold}} For $c_E\delta\le E\le\delta\sqrt{\kappa_d-C_0\omega}$, the inputs at $c_E\delta$ remain admissible, so the bounds in Section~\ref{sec:location} match both costs (Theorem~\ref{thm:sharp}).

\lead{One budget, three outcomes} Fix $\delta$, $H=C_HH_*$ and $b+E^2=(2-L^{-3})\delta^2$. With only a total bound, sampling fails above $(2-\Theta_\delta(L^{-2}))\delta^2$ by \eqref{eq:sharp-total}. Adding $W(I^c)\le b$ makes initialization cheap. Since $\omega,\Delta=o(L^{-3})$, we need $\wt\Theta(d)$ calls for hidden $I$ and $\wt\Theta(\sqrt d)$ for known $I$.

\section{Related work}\label{sec:discussion}

\citet{ccdr} use score evaluations to correct a Gaussian proposal by rejection sampling. Their faster variant requires a bound on the score Jacobian that can grow linearly in $d$ (Proposition~\ref{prop:code}). We test the posterior covariance locally to see whether the velocity changes too fast for a long step. The identity that \citet{benton} use to control discretization error helps us bound how often we split a step (Section~\ref{sec:afford}). On each accepted step, we predict motion along the probability flow \citep{pfode,weihuang} and correct only the residual displacement.

\citet{xp} hide the size of a random list to force a search for a narrow range of informative noise levels. In Section~\ref{sec:search} we spread mass across lists of different sizes. This weakens each list's effect on the score, so the allowed error can mask it even at the right level.

\lead{Concurrent work} Using related techniques, \citet{settling} obtain the same worst-case query exponents as in Result~1 under a uniform bound on the per-level error $z(x)$. With a weighted error budget, we further show that revealing $I$ can cut the query count by a factor of nearly $\sqrt d$ (Result~2). For sufficiently wide intervals, the critical error remains $(\sqrt2+o(1))\delta$ with or without this information (Result~3).

\section{An open question}\label{sec:conclusion}

For a small fixed $E/\delta>0$, widening a hidden interval by a constant factor can raise the optimal cost from nearly $\sqrt d$ to nearly $d$ queries (Theorem~\ref{thm:width}). Can it scale as $d^{\alpha+o(1)}$ at an intermediate width for some fixed $1/2<\alpha<1$?

\clearpage
\hypertarget{disclosure}{}
\section*{AI Disclosure Statement}
We set the research direction and led the development of the core ideas and theoretical results. Generative AI assisted with parts of the derivations, accelerating the research process. We independently rederived the results and thoroughly verified all methods and proofs.

\hypertarget{references}{}
\bibliographystyle{icml2027}
\bibliography{refs}
\flushcolsend
\clearpage
\raggedend
\onecolumn
\appendix
\numberwithin{equation}{section}
\numberwithin{theorem}{section}
\hypertarget{proofguide}{}
\section*{Guide to the proofs}

Results~1 and~2 use two estimates on the same intervals. Lemma~\ref{assembly:schedule} bounds the KL cost of a given allocation of calls. Lemma~\ref{books:common} limits what those calls can reveal. For Result~3 we keep the leading coefficient in the KL bound and construct two targets with identical replies to show why this coefficient is sharp.

\begin{center}
\begin{tabular*}{\linewidth}{@{\extracolsep{\fill}}llll@{}}
\toprule
Result & Statement & Proof & Key steps\\
\midrule
1. Score accuracy & Theorem~\ref{thm:main} & Section~\ref{assembly:main} & Upper bound in~\ref{assembly:single}, lower bounds in~\ref{books:cost}\\
2. Known interval & Theorem~\ref{thm:location} & Section~\ref{sec:extensions} & Allocate calls (Section~\ref{sec:given}, Theorem~\ref{thm:profile})\\
2. Wide hidden interval & Theorem~\ref{thm:width} & Section~\ref{sec:extensions} & Sum over locations (Section~\ref{sec:wide})\\
2. Short hidden interval & Theorem~\ref{thm:width} & Section~\ref{sec:extensions} & Recover scores (Section~\ref{sec:recover}, Lemma~\ref{lem:repair})\\
3. Feasibility & Theorem~\ref{thm:threshold} & Theorem~\ref{thm:sharp} & Sampler in~\ref{sharp:upper}, indistinguishable targets in~\ref{sharp:pair}\\
\bottomrule
\end{tabular*}
\end{center}

\begin{center}
\begin{tabular*}{\linewidth}{@{\extracolsep{\fill}}lcllr@{}}
\toprule
Proof group & App. & Topic & Main reference & Page\\
\midrule
\textbf{Result 1.} Accuracy and cost & \ref{app:sampler} & Sampler for a total error bound & Algorithm~\ref{alg:main} & \pageref{app:sampler}\\
 & \ref{app:grid} & Reconstruction from a few levels & Lemmas~\ref{grid:reconstruction} and~\ref{fit:new} & \pageref{app:grid}\\
 & \ref{app:mesh} & Covariance tests for splitting a step & Lemmas~\ref{mesh:test} and~\ref{mesh:kl} & \pageref{app:mesh}\\
 & \ref{app:local} & Prediction along the probability flow & Theorem~\ref{local:thm} & \pageref{app:local}\\
 & \ref{app:transition} & Sampling the endpoint of a short step & Lemma~\ref{trans:simulation} & \pageref{app:transition}\\
 & \ref{app:pilot} & Score errors at predicted locations & Theorem~\ref{pilot:thm} & \pageref{app:pilot}\\
 & \ref{app:count} & Visit count along the reference path & Theorem~\ref{count:thm} & \pageref{app:count}\\
 & \ref{app:assembly} & Total error and query cost & Lemma~\ref{assembly:schedule} & \pageref{app:assembly}\\
 & \ref{app:books} & Lower bounds and proof of Theorem~\ref{thm:main} & Theorem~\ref{books:theorem}, Lemma~\ref{books:common} & \pageref{app:books}\\
\midrule
\textbf{Result 2.} Error location & \ref{app:lower} & Calls required in each interval & Theorem~\ref{thm:profile} & \pageref{app:lower}\\
 & \ref{app:upper} & Allocation of calls across intervals & Equations~\eqref{eq:prof-physical}--\eqref{eq:prof-hist} & \pageref{app:upper}\\
 & \ref{app:recovery} & Repair across a short hidden interval & Lemma~\ref{lem:repair} & \pageref{app:recovery}\\
 & \ref{app:cases} & Value of location information & Theorems~\ref{thm:location} and~\ref{thm:width} & \pageref{app:cases}\\
\midrule
\textbf{Result 3.} Feasibility & \ref{app:threshold} & Critical score error & Theorem~\ref{thm:sharp} & \pageref{app:threshold}\\
\midrule
\textbf{Extensions and comparisons} & \ref{app:uniform} & Per-level error bounds and finer grids & Corollary~\ref{uniform:cost} & \pageref{app:uniform}\\
 & \ref{app:pool} & Levels fixed across runs & Theorems~\ref{pool:minimum} and~\ref{pool:theorem} & \pageref{app:pool}\\
 & \ref{app:compare} & Earlier bounds on the public grid & Table~\ref{tab:compare}, Proposition~\ref{prop:code} & \pageref{app:compare}\\
\bottomrule
\end{tabular*}
\end{center}

\paragraph{Notation for the sampler.}
Sampling time $t=1/\sqrt v$ increases as the log noise level $x=\log(T/t)$ decreases. Scaling $X+\sqrt v Z\sim q_v$ by $t$ gives $tX+Z\sim p_t$.

\begin{center}
\begin{tabular*}{\linewidth}{@{\extracolsep{\fill}}ll@{}}
\toprule
Symbol & Meaning in the proof of Result~1\\
\midrule
$E,\En,\delta$ & Upper bound on the score error, actual error, square root of the KL tolerance\\
$n,L$ & $d/\delta$ and $\log(d/\delta)$\\
$B,D$ & Budget parameter and its enlargement $D=B L^2$ in the adaptive branch\\
$T,a$ & $1/\gamma$ and $\delta/(2\sqrt d\,L)$\\
$m_t,C_t,c_t$ & Posterior mean, covariance, and its Frobenius norm in the Gaussian channel\\
$W_{\mathcal B}, W_{\rm fit}$ & Random block error bound and its sum over blocks in \eqref{grid:allowance}, distinct from $W(D)$ in \eqref{eq:weight}\\
$I=[t,t+h],r_I$ & Candidate step and its relative length $r_I=h/t$\\
$\tilde t,u$ & Time used by the split test in \eqref{mesh:rot} and fraction of step variance in Section~\ref{trans:coords}\\
$\eta,\tau^2,\rho$ & Diffusion parameter, noise variance on a step, rotation parameter\\
$\E_I$ & Reference expectation with the indicator of visiting and accepting $I$\\
\bottomrule
\end{tabular*}
\end{center}

\paragraph{Notation for location information.}
In Appendices~\ref{app:lower}--\ref{app:threshold}, $I$ denotes an interval of log noise levels of width $H$, with critical scale $H_*=\sqrt{L/d}$ in Theorem~\ref{thm:width}. The weighted squared error on a set $D$ is $W(D)$ in \eqref{eq:weight}. The background allowance is $b=\delta^2/d$. For several intervals $I_i$, $h_i$ and $u_i$ denote their widths and extra squared error allowances.

\clearpage

\section{The sampler for a total error bound}\label{app:sampler}
\subsection{What the query budget buys}\label{sec:sampler}

At a low query rate $B$, we take long steps and inject little noise to keep the random displacement small. As $B$ increases, shorter steps let us inject more noise per unit time. This reduces the KL cost of the score error $\En^2=\sum_k\Delta_k e_k^2$. We use one rate throughout and write $s_k=\scor_{v_k}$.

\begin{theorem}[Error at a given budget]\label{thm:upper}
On the grid of Section~\ref{sec:results}, fix $\sqrt d\le B\le d$. There is a sampler using at most $O(\min\{BL^8,dL^2\})$ score queries on every run, all on at most $O(\sqrt d\,L^{3/2})$ distinct interior levels, such that
\begin{equation}\label{eq:trade}
 \KL(\pi\|S)\le \delta^2/4+C(d/B)\En^2 .
\end{equation}
\end{theorem}

Given $\En\le E$ with $E/\delta$ small, choose $B=\max\{\sqrt d,2Cd(E/\delta)^2\}$ to keep the second term at most $\delta^2/2$. For guarantees uniform over all finite score errors, the factor $d/B$ is sharp up to logarithms, even for squared Hellinger loss $\HH^2(P,S)=\int(\sqrt p-\sqrt s)^2$, with densities relative to any common dominating measure.

\begin{corollary}[Necessary error amplification]\label{cor:stability}
Fix $A'>0$ and $d^{-A'}\le\delta\le0.1$. Suppose a sampler has a query cap $q\ge1$ and satisfies $\KL(\pi\|S)\le\delta^2/4+M\En^2$ for every input with finite score error. Then $M\gtrsim_{A'}\max\{1,d/q\}$. This remains true with $\HH^2(\pi,S)$ in place of forward KL.
\end{corollary}

Thus $q=\widetilde O(\sqrt d)$ forces $M=\widetilde\Omega(\sqrt d)$. We prove Theorem~\ref{thm:upper} in Section~\ref{assembly:single} and Corollary~\ref{cor:stability} in Section~\ref{assembly:stability}.

\subsection{Why the step length depends on the posterior covariance}

Write $m_t$ and $C_t$ for the posterior mean and covariance given $tX+Z$, and $c_t=\|C_t\|_{\F}$. For constant $0<\eta\le1$, the diffusion \eqref{eq:flow} driven by Brownian motion $W$ takes the form
\begin{equation}\label{eq:reference}
 \dd Y_t=\left(m_t+\frac{\eta}{t}\nabla\log p_t\right)(Y_t)\,\dd t
                   +\sqrt{2\eta/t}\,\dd W_t,\qquad Y_a\sim p_a,
\end{equation}
with marginals $p_t$ by Section~\ref{mesh:marginals}. Replacing $m_t$ in \eqref{eq:flow} by a bounded Borel estimate $\wh m_t$ changes the drift by $(1+\eta)(\wh m_t-m_t)$. This difference divided by $\sqrt{2\eta/t}$ is bounded, so Girsanov's theorem applies. For a common start at $p_a$, \eqref{eq:charge} gives the KL from the exact path law to the estimated one as
\begin{equation}\label{eq:ideal}
 \frac{(1+\eta)^2}{4\eta}\int_a^T t\,\E_{p_t}\|\wh m_t-m_t\|^2\,\dd t .
\end{equation}
For the corresponding marginal KL bound, see \citet[Corollary~3.2]{schaeffer}.

Over a step of length $h$, the noise term in \eqref{eq:reference} has expected squared norm $2d\eta\log(1+h/t)$. Bounding $h/t$ controls this displacement, but even the exact velocity can vary rapidly when $\nabla m_t=tC_t$ is large. We can shorten steps where the covariance is large because the total drop in expected posterior variance is bounded. Section~\ref{mesh:marginals} gives
\begin{equation}\label{eq:energy}
 \int_a^T 2t\,\E_{p_t}c_t^2\,\dd t
 =\E_{p_a}\tr C_a-\E_{p_T}\tr C_T\le R^2d ,
\end{equation}
so Cauchy--Schwarz gives $\int_a^T\E_{p_t}c_t\,\dd t\le R\sqrt{(d/2)\log(T/a)}=O(\sqrt{dL})$. This suggests splitting when $h c_t$ is large. Appendix~\ref{app:count} turns the average bound into a high-probability bound on visits along one path.

\subsection{Parameters and implementation}\label{sec:analysis}

Set $D=BL^2$. For $D\le d$, compare Algorithm~\ref{alg:main} with the fixed mesh at $\eta=1$ in Section~\ref{trans:fallback} and choose the smaller cap. For $D>d$, use the fixed mesh. Draw levels once as in Section~\ref{grid:sample}. To evaluate $\wh m_t(y)$ at fixed standardized position $y$, query at $y/t_k$ for each selected $t_k$ in the block containing $t$.

\begin{algorithm}[htbp]
\caption{Adaptive sampling at rate $D$ with the levels chosen for this run}\label{alg:main}
\begin{enumerate}[label=\footnotesize\arabic*.,leftmargin=1.7em,labelsep=0.45em,nosep]
\item Draw $y\sim\N(0,\I)$ independently. Set $\eta=D/d$, $\theta=c_\theta/L$, $\zeta=c_z/(DL)$.
\item Divide $[a,T]$ into $\lceil(T-a)\sqrt d/\theta\rceil$ equal cells. Reserve $\lceil C_{\rm v} D L^2\rceil$ visits with $C_{\rm v}$ sufficiently large.
\item \textbf{while} a cell remains \textbf{do}
\item \hspace*{0.8em}Take the leftmost cell $[t,t+h]$. If no visits remain, return $G/T$ with a fresh $G\sim\N(0,2\I)$.
\item \hspace*{0.8em}\textbf{Split decision.} Spend one visit. If $h/t>\zeta$, split uniformly in the middle third and continue.
\item \hspace*{0.8em}If $h>\theta/d$ and the vote of Section~\ref{mesh:vote} favors splitting, split as above and continue.
\item \hspace*{0.8em}\textbf{Prediction.} Set $\tau^2=2\eta\log(1+h/t)$. Use Section~\ref{pilot:algorithm} to form $v_{\wh m}$ and $z_r=y+\int_t^r v_{\wh m}(q)\,\dd q$.
\item \hspace*{0.8em}\textbf{Endpoint correction.} Draw $\xi$ using $v_{\wh m}$ (Sections~\ref{trans:coords}--\ref{trans:finite}). Set $y\gets z_{t+h}+\tau\xi$ and remove the cell.
\item \textbf{end while}
\item Return $y/T$.
\end{enumerate}
\end{algorithm}

\lead{Order of the constants} First fix $\lambda$ in Appendix~\ref{app:grid} and the moment thresholds in Appendices~\ref{app:local}--\ref{app:pilot}. Take $c_\theta$ small enough for the changes of variables in Appendix~\ref{app:local} and the velocity bound in Section~\ref{trans:clipping}. Then take $c_z$ small enough for the Gaussian perturbation and the remaining clipping error. Lemma~\ref{mesh:test} allows any fixed ratio $c_z/c_\theta$, so choose $b_0$ next. Finally set the visit allowance $C_{\rm v}$ using Theorem~\ref{count:thm}.

\paragraph{Where the logarithms enter.}
Prediction errors accumulate over $O(L)$ rounds and $O(L)$ mesh depths, hence $D=BL^2$ in Lemma~\ref{assembly:schedule}. Each round uses $O(L^2)$ nodes at $O(L)$ calls per node. Including the test and endpoint correction, each visit costs $O(L^4)$ calls. The adaptive branch therefore costs
\[
 \underbrace{O(BL^2)}_{\text{rate}}\ \cdot\
 \underbrace{O(L^2)}_{\text{visits per unit of rate}}\ \cdot\
 \underbrace{O(L^4)}_{\text{calls per visit}}=O(BL^8).
\]
The fixed mesh skips both the test and the prediction, giving the $O(dL^2)$ alternative in Theorem~\ref{thm:upper}.

\section{Reconstructing scores from a few noise levels}\label{app:grid}

We choose the query levels before sampling. To answer a request at a time chosen along the path, we fit $t\mapsto m_t(y)$ on a short block. For most $y$ a polynomial suffices, and the same nodes work for every fit.

\subsection{Selecting levels once for the whole run}\label{grid:sample}

Let $t_k=1/\sqrt{v_k}$, so $x_k=\log(T/t_k)$ and $t_K=a/2$. On a block of width $w$, the Gaussian log likelihood changes by $O(wR\sqrt{dL}+w^2R^2d)$ except with inverse polynomial probability. Keeping this change $O(1/\lambda)$ allows a degree-$O(L)$ approximation (Section~\ref{grid:fit}). Take $\lambda$ to be a large constant. Appendix~\ref{app:pool} allows $\lambda_0\le\lambda\le\log L$. Use blocks $\mathcal B$ of width $w$, degree $m_g$ and $M_g$ bins per block, where
\begin{equation}\label{grid:schedule}
 w_0=\frac{1}{2000 R\lambda\sqrt{dL}},\qquad
 w=\frac{T-a/2}{\lceil(T-a/2)/w_0\rceil},\qquad
 m_g=\lceil20\log_2 n\rceil,\qquad M_g=\lceil80\pi\lambda(m_g+1)\rceil.
\end{equation}
Polynomials can vary rapidly near the endpoints. To place more nodes there, parametrize $\mathcal B=[b,b+w]$ by
\[
 t(\phi)=b+w(1-\cos\phi)/2,\qquad 0\le\phi\le\pi,\qquad s=\pi/M_g.
\]
Divide $[0,\pi]$ into $M_g$ bins of width $s$. Sample strictly inside the interior bins. For evaluation assign shared boundaries to the right and include $T$ in the final bin.

\lead{Sampling probabilities}
Let $S_i$ contain the grid indices strictly inside an interior bin $i$. In \eqref{eq:ideal} the squared mean error has weight $t\,\dd t$. At $t_k=t(\phi_k)$ with $k\in S_i$ the quadrature weight is $\omega_k=s\,t'(\phi_k)t_k$, so normalized score error $z(x_k)$ contributes at most $\alpha_k z(x_k)$, where
\[
 \alpha_k=\omega_k/t_k^2=s\,t'(\phi_k)/t_k,\qquad a_k=1/\alpha_k .
\]
The grid budget assigns weight $r$ to every $z(x_k)$. To equalize the expected weights within each bin, draw $\kappa_i$ with $\Prb\{\kappa_i=k\}\propto a_k$ for $k\in S_i$, independently across bins after the oracle is fixed and before the path starts. The end bins require no calls since the weights at $\phi=0,\pi$ vanish in \eqref{grid:norms}. The number of distinct interior levels is at most
\[
 J_g=(M_g-2)(T-a/2)/w=O(\lambda^2\sqrt d\,L^{3/2}).
\]
To compute the common weight we need the normalizing sum $\sum_{k\in S_i}a_k$. On the log image of bin $i$ write $\psi(x)=t(\phi)/(s\,t'(\phi))$. Then $\psi(x_k)=a_k$ and $\int_i\psi(x)|\dd x|=1$ since $|\dd x|=t'(\phi)\dd\phi/t(\phi)$. Differentiating $t(\phi)/\sin\phi$ shows that $\psi$ has at most one turning point, so its total variation is at most $2\sup\psi\lesssim T M_g^2/w$. Including the two boundary pieces of length at most $\Delta$, we obtain uniformly in $i$
\begin{equation}\label{grid:weightmass}
 \Delta\sum_{k\in S_i}a_k
 =1+O(\Delta M_g^2/w)
 =1+O(\lambda^3 L^{3/2}/\sqrt d)=1+o(1/\lambda).
\end{equation}
Thus every $S_i$ is nonempty for large $d$, and each $k\in S_i$ has expected weight
\begin{equation}\label{grid:draw}
\E[\alpha_k\one_{\{\kappa_i=k\}}]
 =\frac{\alpha_k a_k}{\sum_{j\in S_i}a_j}
 =\frac{1}{\sum_{j\in S_i}a_j}=(1+o(1/\lambda))\Delta .
\end{equation}

When the sampling rate varies, we need to track the error on each block. Write $S_{\mathcal B}=\bigcup_{i\text{ interior in }\mathcal B}S_i$ and define
\begin{equation}\label{grid:allowance}
 W_{\mathcal B}=w n^{-16}+\sum_{i\text{ interior in }\mathcal B}\alpha_{\kappa_i} z(x_{\kappa_i}),
 \qquad W_{\rm fit}=\sum_{\mathcal B}W_{\mathcal B}.
\end{equation}
The term $w n^{-16}$ absorbs the Taylor remainder below. Using \eqref{grid:draw}, $2\Delta\le r$ and $rz(x_k)=\Delta_k e_k^2$ gives
\begin{equation}\label{grid:W}
 \begin{aligned}
 \E W_{\mathcal B}
 &=w n^{-16}+\sum_{i\text{ interior in }\mathcal B}
      \frac{\sum_{k\in S_i}z(x_k)}{\sum_{j\in S_i}a_j}
 \lesssim w n^{-16}+\sum_{k\in S_{\mathcal B}}\Delta_k e_k^2,\\
 \E W_{\rm fit}&=\sum_{\mathcal B}\E W_{\mathcal B}
 \lesssim n^{-16}+\sum_{k=2}^{K-1}\Delta_k e_k^2\le n^{-16}+\En^2 .
 \end{aligned}
\end{equation}
The reconstruction bounds below hold for every draw, including the restricted choices in Appendix~\ref{app:pool}. Convexity of forward KL in the output law lets us average at the end.

\subsection{A weighted polynomial fit to the conditional mean}\label{grid:fit}

For fixed $y$, query level $k$ at $y/t_k$. Let $\Pi$ project onto the ball of radius $R\sqrt d$ about zero. Since $\nabla\log p_t(y)=t m_t(y)-y$,
\[
 U_k(y)=\Pi\left(\frac{y+\sqrt{v_k}\,s_k(y/t_k)}{t_k}\right),\qquad
 t_k^2\,\E_{p_{t_k}}\|U_k-m_{t_k}\|^2\le z(x_k).
\]
For $t\in\mathcal B$, write $J_{\mathcal B}$ for the chosen indices there. Use
\begin{equation}\label{grid:least}
 \wh P_y=\arg\min_{\deg P\le m_g}
 \sum_{k\in J_{\mathcal B}}\omega_k\|P(t_k)-U_k(y)\|^2,\qquad
 \wh m_t(y)=\Pi(\wh P_y(t)).
\end{equation}
There are $M_g-2>m_g$ distinct nodes with positive weights, so the fit is unique and linear in the observations. The projected estimate is jointly Borel and costs $M_g-2$ calls per evaluation.

The path KL requires an integrated error bound. A test or prediction can fall anywhere in a bin, so we also bound the largest mean squared error in each bin.

\begin{lemma}[Integrated and local errors]\label{grid:reconstruction}
Put $g_t=\E_{p_t}\|\wh m_t-m_t\|^2$. For every choice of representatives,
\begin{equation}\label{grid:energy}
 \int_{\mathcal B} t g_t\,\dd t\le
 (1+C/\lambda)\sum_{k\in J_{\mathcal B}}\alpha_k z(x_k)+Cw n^{-16}.
\end{equation}
For each time bin $i$, including the two skipped ones, let $\ell_i$ be its length and $A_i=n^{-16}+\sup_{t\in i}t g_t$. Then
\begin{equation}\label{grid:block}
 \sum_{i\text{ in }\mathcal B}\ell_i A_i\lesssim W_{\mathcal B}.
\end{equation}
\end{lemma}

\begin{proof}
We compare all posteriors to the one at the block center $c$. Let $\E_y$ denote posterior expectation given $Y=cX+Z=y$. At $t=c+u$,
\[
 R_u=\exp\{uX\cdot Z-u^2\|X\|^2/2\},\quad
 D_u=\E_y R_u=p_{c+u}(y)/p_c(y),\quad
 m_{c+u}(y)=\E_y[X R_u]/D_u .
\]
For fixed $y$, both expectations are entire in $u$ since $X$ and $Z=y-cX$ are bounded. On $|u|\le 2w$ the exponent is bounded in modulus by $U=2w|X\cdot Z|+2w^2R^2d$. Let $\mathcal G=\{\E_y e^U\le e^{1/\lambda}\}$. Given $X$, the variable $X\cdot Z$ is Gaussian with variance at most $R^2d$. Its moment bound, conditional Jensen and Markov with $k=121\lambda L$ give
\[
 \begin{aligned}
 \E e^{kU}&\le 2\exp\{2R^2dw^2(k^2+k)\}\le 2e^L,\\
 p_c(\mathcal G^c)&\le e^{-k/\lambda}\E e^{kU}\le 2n^{-120},\\
 p_{c+u}(\mathcal G^c)&\le p_c(\mathcal G^c)^{1/2}(\E_{p_c}D_u^2)^{1/2}=O(n^{-60})
 \qquad (c+u\in\mathcal B),
 \end{aligned}
\]
where $\E_{p_c}D_u^2\le\E e^{2U}=O(1)$.

On $\mathcal G$, $|D_u-1|\le\E_y(e^U-1)\le e^{1/\lambda}-1=O(1/\lambda)$ throughout the disk. Thus $m_{c+u}(y)$ is analytic there with norm $O_R(\sqrt d)$. Since $|t-c|\le w/2$ on the block, Cauchy's estimates bound the error of its degree-$m_g$ Taylor polynomial $P_y$ at $c$ by $C_R\sqrt d\,4^{-m_g}\le n^{-20}$.

\lead{Why one point per interior bin suffices}
For a vector polynomial $V$ of degree at most $m_g$, set $F(\phi)=t'(\phi)t(\phi)\|V(t(\phi))\|^2$. This odd trigonometric polynomial of degree at most $N=2m_g+2$ is nonnegative on $[0,\pi]$ and vanishes at both endpoints. Taking these endpoints in the outer bins and the chosen nodes elsewhere, we obtain
\begin{equation}\label{grid:norms}
 \left|\sum_{k\in J_{\mathcal B}}\omega_k\|V(t_k)\|^2
     -\int_{\mathcal B}t\|V(t)\|^2\dd t\right|
 \le s\int_0^\pi |F'|\dd\phi
 \le 10sN\int_0^\pi F\dd\phi .
\end{equation}
Integrating $F'$ within each bin proves the first inequality even for nodes on interior bin boundaries. For the second, use normalized circle measure and the Fej\'er kernel $F_j=|D_j|^2/j$, $D_j(\phi)=\sum_{\ell=0}^{j-1}e^{\mathrm i\ell\phi}$. Since $2F_{2N}-F_N$ has Fourier coefficients one on $[-N,N]$, convolution gives
\[
 \|F'_j\|_1\le 2\|D_j\|_2\|D'_j\|_2/j\le 2j,\qquad
 \|F'\|_1\le (2\|F'_{2N}\|_1+\|F'_N\|_1)\|F\|_1\le 10N\|F\|_1.
\]
Symmetry halves both integrals and $10sN\le 1/(4\lambda)$ by construction.

\lead{Integrated error}
Fix $y\in\mathcal G$ and put $V=\wh P_y-P_y$. Its nodal values are the weighted orthogonal projection of $(U_k(y)-P_y(t_k))_k$ onto polynomial values. By \eqref{grid:norms} and contractivity,
\[
 \int_{\mathcal B}t\|V(t)\|^2\dd t
 \le (1+C/\lambda)\sum_{k\in J_{\mathcal B}}\omega_k\|U_k(y)-P_y(t_k)\|^2 .
\]
To replace $P_y$ by $m_t(y)$ on both sides, use Young's inequality with factors $1+1/\lambda$ and $1+\lambda$. By \eqref{grid:norms} with $V=1$, $\sum_k\omega_k=O(w)$. Suppressing $y$ and summing over $J_{\mathcal B}$ gives
\[
 \begin{aligned}
 \int_{\mathcal B} t\|\wh m_t-m_t\|^2\dd t
 &\le (1+1/\lambda)\int_{\mathcal B} t\|V(t)\|^2\dd t+O(\lambda w n^{-40})\\
 &\le (1+C/\lambda)\sum_k\omega_k\|U_k-m_{t_k}\|^2+O(\lambda w n^{-40}).
 \end{aligned}
\]
On $\mathcal G$ the ratios $p_t/p_c$ are $1+O(1/\lambda)$ uniformly in $t$. Integrate the last display against $p_c$ and change density on each side. Outside $\mathcal G$ the squared error is at most $4R^2d$ by projection. Thus
\[
 \begin{aligned}
 \int_{\mathcal B}t g_t\,\dd t
 &\le (1+C/\lambda)\sum_k\omega_k\,\E_{p_{t_k}}\|U_k-m_{t_k}\|^2
       +O\big(w(\lambda n^{-40}+d n^{-60})\big)\\
 &\le (1+C/\lambda)\sum_k\alpha_k z(x_k)+Cw n^{-16}.
 \end{aligned}
\]

\lead{Uniform control within each bin}
Let $H(t)=t\|V(t)\|^2$. On an interior bin $t'$ varies by at most a factor of two. Applying \eqref{grid:norms} at a maximizer of $F$ on the closure of each interior bin gives
\[
 \sum_{i\ {\rm interior}}\ell_i\sup_i H
 \le 2s\sum_{i\ {\rm interior}}\sup_i F
 \lesssim\int_{\mathcal B}H(t)\,\dd t .
\]
At the ends $t'$ vanishes, but each end bin has length $O(w/M_g^2)$. Since $H$ is nonnegative of degree at most $2m_g+1$, the Legendre reproducing kernel gives
\[
 \sup_{\mathcal B} H
 \le \frac{1}{w}\sum_{j=0}^{2m_g+1}(2j+1)\int_{\mathcal B}H(t)\,\dd t
 =\frac{(2m_g+2)^2}{w}\int_{\mathcal B}H(t)\,\dd t .
\]
The end bins therefore satisfy the same sum bound. On $\mathcal G$, use $p_t\lesssim p_c$, move the supremum inside the $p_c$ integral as an upper bound and apply the polynomial estimates and Taylor error bound. On $\mathcal G^c$, integrate first and use the uniform bound on $p_t(\mathcal G^c)$ before taking the supremum. This proves \eqref{grid:block}.
\end{proof}

\subsection{Summing the errors of adaptive queries}\label{grid:intervals}

A prediction uses times in $I=[t,t+h]$, whereas a covariance test uses slightly earlier times. For fixed $\lambda$ and adaptive rate $\sqrt d\,L^2\le D\le d$, put $\theta=c_\theta/L$ and $\zeta=c_z/(DL)$. A cell is eligible if $r_I=h/t\le\zeta$ and tested if also $h>\theta/d$. With $b_0$ from Section~\ref{mesh:vote}, let $\widetilde I$ be the image of $I$ under the map $r\mapsto\tilde r$ below. Define
\begin{equation}\label{grid:G}
 \tilde r=\frac{r}{\sqrt{1+b_0^2/(dr^2)}},\qquad
 G_I=t\max_{i\cap I\ne\varnothing} A_i,\qquad
 G_I^{\rm rot}=t\max_{i\cap \widetilde I\ne\varnothing} A_i .
\end{equation}
Use bin closures only for the intersection tests and define $G_I^{\rm rot}$ only on tested cells. For $r\in I$, $g_r\le G_I/t^2$. On a tested cell, $t\sqrt d\ge(c_\theta/c_z)L^2$, so $\tilde r\ge r/2\ge a/2$ and $g_{\tilde r}\le 2G_I^{\rm rot}/t^2$. The rotated interval has length comparable to $h$ since $\dd\tilde r/\dd r=(1+2p)/(1+p)^{3/2}$ with $p=b_0^2/(dr^2)=O(L^{-4})$.

The prediction bound is linear in $r_I$, so we sum it separately at each depth. The split bound is quadratic (Lemma~\ref{mesh:kl}), so we can sum the extra factor $r_I$ geometrically along each branch.

\begin{lemma}[Total error bounds for the candidate intervals]\label{grid:packing}
For any potential mesh of Section~\ref{mesh:geometry} and any choice of representatives,
\begin{equation}\label{grid:pack}
 \sum_{I\ {\rm eligible}} r_I G_I\lesssim L W_{\rm fit},\qquad
 \sum_{I\ {\rm tested}} r_I^2G_I^{\rm rot}\lesssim\zeta W_{\rm fit} .
\end{equation}
The bounds also hold block by block with $W_{\mathcal B}$, restricting each maximum to bins of $\mathcal B$ and taking an empty maximum as zero. For disjoint segments with different rates, use in the second bound the largest $\zeta$ among segments whose tested images meet the block.
\end{lemma}
\begin{proof}
For fixed $\lambda$, $h\le T\zeta=O(1/(\sqrt d L^3))=o(\min_i\ell_i)$ since $\min_i\ell_i\asymp w/M_g^2$. Thus every eligible cell or tested image meeting bin $i$ lies in $3i$, the interval with the same center and three times the length. At each depth the cells have disjoint interiors. Bounding the maxima by sums and using $r_I t=h$, we obtain
\[
 \sum_{I\ {\rm eligible}} r_I G_I
 \le\sum_i A_i \sum_{I\ {\rm eligible}:\, I\cap i\ne\varnothing} h
 \lesssim L\sum_i\ell_i A_i\lesssim L W_{\rm fit}
\]
by the depth bound and \eqref{grid:block}.

Since $r\mapsto\tilde r$ is increasing, the tested images containing almost any given point come from a single chain. The first tested cell has $r_I\le\zeta$, and each child's relative length is at most $2/3$ of its parent's. Using $h\lesssim|\widetilde I|$ gives
\[
 \begin{aligned}
 \sum_{I\ {\rm tested}} r_I^2G_I^{\rm rot}
 &\lesssim \sum_i A_i\int_{3i}
   \sum_{\substack{I\ {\rm tested},\ s\in \widetilde I\\\widetilde I\cap\bar i\ne\varnothing}} r_I\,\dd s\\
 &\le \sum_i 3\ell_i A_i\sum_{j\ge0}(2/3)^j\zeta
 \lesssim \zeta W_{\rm fit} .
 \end{aligned}
\]
For the local bound sum only over bins $i$ of the block. The intersection condition keeps only segments whose tested images reach this block. Since $r\mapsto\tilde r$ is common to all segments, the chain argument still applies with the largest $\zeta_P$ among these segments.
\end{proof}

\subsection{A fit that preserves the leading constant}\label{sec:fit:new}

The fit in Section~\ref{grid:fit} suffices for Result~1. Near the threshold in Result~3, the factor $1+C/\lambda$ in \eqref{grid:energy} would cost too much. We need the coefficient $\Delta/r$ to within a relative error of order $(dL)^{-1/2}$ (Theorem~\ref{thm:sharp}). For the fixed steps in Section~\ref{trans:fallback} we therefore allow more distinct levels and fit $F_x(y)=\sqrt{v(x)}\,\nabla\log q_{v(x)}(y)$ in log noise $x$ at fixed $y$ in the original coordinates.

\begin{lemma}[Integrated error with its leading constant]\label{fit:new}
For $d^{-A'}\le\delta\le 1/10$ on the uniform public grid in $x$, put $\omega=(dL)^{-1/2}$. With one random choice of nodes and weights before sampling, there is a Borel fit using $O_{A'}(1)$ calls per evaluation such that
\begin{equation}\label{eq:new-fit}
 \E\int_0^{X_*}\int\|\wh F_x-F_x\|^2\dd q_{v(x)}\,\dd x
 \le (1+C\omega)\frac{\Delta}{r}\En^2+O(n^{-16}).
\end{equation}
\end{lemma}

\begin{proof}
\lead{Density comparison in log coordinates} The same estimate will also serve in Appendix~\ref{app:recovery}. Center a log interval of length $w_x$ at $x_c$, put $v_c=v(x_c)$ and let $Y=X+\sqrt{v_c}Z$ for $X\sim\nu$ and an independent standard Gaussian $Z$. Write $\E_y$ for posterior expectation given $Y=y$. Comparing Gaussian densities gives, for real $z$,
\begin{align}
 R_z&=\exp\{-dz+(1-e^{-2z})\|Z\|^2/2\},\qquad
 \frac{q_{v(x_c+z)}(y)}{q_{v_c}(y)}=\E_y R_z,\notag\\
 F_{x_c+z}(y)&=-e^{-z}\frac{\E_y[Z R_z]}{\E_y R_z} .\label{grid:analytic}
\end{align}
The numerator and denominator extend holomorphically to complex $z$ since the conditional $Z=(y-X)/\sqrt{v_c}$ has bounded support for fixed $y$.

For $S=\|Z\|^2$, the linear term in the exponent of $R_z$ is $z(S-d)$. On $|z|\le2w_x$ with $w_x\le1/24$, the whole exponent is bounded in modulus by $U=2w_x|S-d|+8w_x^2S$. Take $q\ge1$ with $6qw_x\le1/4$. Since $s_\pm=2q(\pm2w_x+8w_x^2)$ satisfies $|s_\pm|\le 6qw_x$, the centered $\chi^2$ moment bound gives
\[
 \E e^{2qU}
 \le e^{16qdw_x^2}\sum_{\pm}\E e^{s_\pm(S-d)}
 \le e^{16qdw_x^2}\sum_{\pm}e^{2ds_\pm^2}
 \le 2e^{(16q+72q^2)dw_x^2}.
\]
Suppose $(16q+72q^2)dw_x^2\le2L$ and $2q\log M\ge124L$. On the set
$\mathcal G=\{\E_y e^{2U}\le M^2,\ \E_y S\le500(d+L)\}$, conditional Cauchy--Schwarz gives, with $D(z)=\E_yR_z$ and $N(z)=-e^{-z}\E_y[ZR_z]$,
\begin{equation}\label{grid:disk}
 |D-1|\le \E_y(e^U-1)\le M-1,\quad
 \|N\|\le e^{2w_x}M\sqrt{500(d+L)},\quad
 D\ge M^{-1}\quad\text{for real }z.
\end{equation}
For real $z$, Cauchy--Schwarz gives $D\ge1/\E_y e^U$. Conditional Jensen and Markov at the center, followed by a change of density, yield
\[
 \begin{aligned}
 q_{v_c}(\mathcal G^c)
 &\le M^{-2q}\E e^{2qU}+e^{-125(d+L)}\E e^{S/4}
 \le 2n^2M^{-2q}+2^{d/2}e^{-125(d+L)}=O(n^{-120}),\\
 q_{v(x)}(\mathcal G^c)
 &\le q_{v_c}(\mathcal G^c)^{1/2}(\E e^{2U})^{1/2}=O(n^{-58}).
 \end{aligned}
\]

For this fit the three bounds hold with $q=320L$, $M=\sqrt{3/2}$ and $w_x=c_w/\sqrt{dL}$ for sufficiently small $c_w>0$. On $\mathcal G$ we have $|D|\ge2-M$ throughout the disk, so $N/D$ is analytic with norm at most $64\sqrt{d+L}$. On the exceptional set, for any estimate $\wh F_x$ projected to this radius, conditional Jensen on $-Z$ under the law at $x$ gives
\begin{equation}\label{grid:outside}
 \int_{\mathcal G^c}\|\wh F_x-F_x\|^2\dd q_{v(x)}
 \lesssim(d+L)n^{-58}+\sqrt{d(d+2)}\,n^{-29}=O(n^{-23}),
\end{equation}
since $\int\|F_x\|^4\dd q_{v(x)}\le d(d+2)$.

\lead{Choosing the block length}
On a block of length $h$, the trapezoidal rule incurs relative error $O((\Delta/h)^2)$ for the polynomial integrands below. The density ratio varies by $O(h/w_x)$, but orthogonality makes its cost quadratic. Balancing the two errors gives $h\asymp\sqrt{\Delta w_x}\asymp\omega^{3/2}$.

Write $\epsilon=\sqrt\omega$, so $\Delta\asymp\epsilon^4$. Group consecutive cells into $\lceil X_*/\epsilon^3\rceil$ blocks with counts differing by at most one. On a block $B$ of length $h\asymp\epsilon^3$, give $\mu$ mass $\Delta$ at each node, halved at the endpoints. The squared norm of a degree-$m$ polynomial times an affine density uses moments only through degree $2m+1$. For $m=\lceil100(1+A')\rceil$, draw positive weights $\wh\mu$ on at most $2m+2$ nodes satisfying
\[
 \E\wh\mu=\mu,\qquad \int x^j\dd\wh\mu=\int x^j\dd\mu\quad(0\le j\le 2m+1).
\]
Start from $\mu$. While more than $2m+2$ nodes remain, choose a nonzero null vector of the moment matrix on the support using a fixed pivot order. Its entries sum to zero, so it has both signs. Move the weights along this vector to either endpoint allowed by nonnegativity, choosing probabilities that preserve their conditional mean. Each move removes a node and preserves the moments. This measurable procedure gives $\E\wh\mu=\mu$ by iterated expectation.

Fit $A_k=\sqrt{v_k}s_k(y)$ by degree-$m$ least squares in $L^2(\wh\mu)$, then project onto the ball of radius $64\sqrt{d+L}$ to obtain $\wh F_x(y)$. Assign shared boundaries to the right and include $X_*$ in the last block. Moment matching preserves the Gram matrix for $\mu$, which is positive definite for large $d$ since $h/\Delta\to\infty$.

\lead{Integrating the fit}
Fix $y$ in the good set from \eqref{grid:analytic}--\eqref{grid:outside} at the center $c$ of $B$, using the disk of radius $2w_x$ above. Since $h/w_x=O(\epsilon)$, Cauchy's estimates for $\rho(x)=q_{v(x)}(y)/q_{v(c)}(y)$ and $F_x(y)$ give an affine $\rho_1$ and a degree-$m$ polynomial $P_0$ such that uniformly on $B$,
\[
 \rho=1+O(\epsilon),\qquad |\rho-\rho_1|=O(\epsilon^2),\qquad
 \|F_x(y)-P_0(x)\|\le C_m\sqrt{d+L}\,\epsilon^{m+1}\le n^{-20}.
\]
For $\deg P\le m$, the polynomial $\rho_1\|P\|^2$ has degree at most $2m+1$ and $\rho_1\ge1/2$ for large $d$. After rescaling to $[0,1]$, norm equivalence bounds the supremum of its second derivative by $C_m$ times its integral. The trapezoidal rule thus has relative error $O_m((\Delta/h)^2)=O_m(\epsilon^2)$. Using moment matching in the middle step gives
\[
 \int_B\rho\|P\|^2\,\dd x
 \le (1+C_m\epsilon^2)\int\rho_1\|P\|^2\,\dd\mu
 = (1+C_m\epsilon^2)\int\rho_1\|P\|^2\,\dd\wh\mu
 \le (1+C'_m\epsilon^2)\|P\|_\rho^2 ,
\]
where $\|\cdot\|_\rho$ denotes the norm in $L^2(\rho\,\dd\wh\mu)$.

To avoid a first-order loss when changing from $\wh\mu$ to $\rho\,\dd\wh\mu$, keep the residual in the comparison. At the nodes write $A-P_0=P+u$, with $P$ the fitted polynomial minus $P_0$ and $u$ the least-squares residual. Orthogonality under $\wh\mu$ leaves only $\rho-1$ in the cross term, so completing the square gives
\[
 \begin{aligned}
 |\langle P,u\rangle_\rho|
 &=\left|\int(\rho-1)\langle P,u\rangle\,\dd\wh\mu\right|
 \le C\epsilon\|P\|_\rho\|u\|_\rho,\\
 \|A-P_0\|_\rho^2
 &\ge \|P\|_\rho^2-2C\epsilon\|P\|_\rho\|u\|_\rho+\|u\|_\rho^2
 \ge (1-C^2\epsilon^2)\|P\|_\rho^2 .
 \end{aligned}
\]
On $\mathcal G$, projection only reduces the error. Replacing $P_0$ by $F$ on both sides using Young's inequality with factors $1+\epsilon^2$ and $1+\epsilon^{-2}$ gives
\[
 \int_B\rho\|\wh F_x-F_x\|^2\,\dd x
 \le (1+C_m\epsilon^2)\|A-F\|_\rho^2+O(hn^{-30}).
\]
Integrate against the center density, use \eqref{grid:outside} on $\mathcal G^c$, and average over $\wh\mu$. Since $\E\wh\mu=\mu$, the two half weights at a shared endpoint add to $\Delta$. Summing over blocks now gives
\[
 \E\int_0^{X_*}\!\int \|\wh F_x-F_x\|^2\,\dd q_{v(x)}\,\dd x
 \le (1+C_m\epsilon^2)\Delta\sum_k z(x_k)+O(X_*n^{-23}).
\]
This is \eqref{eq:new-fit} since $\epsilon^2=\omega$ and $r\sum_k z(x_k)=\En^2$.
\end{proof}

In particular, with $\Pi$ as in \eqref{grid:least}, the path can use
\begin{equation}\label{grid:sharp-mean}
 \widetilde m_t(y)=\Pi\left(\frac{y+\wh F_{x(t)}(y/t)}{t}\right),\qquad
 \int_{a/2}^T t\,\E_{p_t}\|\widetilde m_t-m_t\|^2\dd t
 \le\int_0^{X_*}\int\|\wh F_x-F_x\|^2\dd q_{v(x)}\,\dd x .
\end{equation}
This follows by nonexpansiveness of projection and $|\dd x|=\dd t/t$ since $Y/t\sim q_{v(x(t))}$ for $Y\sim p_t$.

\section{Choosing step lengths by testing the covariance}\label{app:mesh}

The fit in Appendix~\ref{app:grid} lets us query the mean at any time in a step. To decide whether to take the step, we need two checks. The ratio $h/t$ limits the random displacement. The product $hc_t(y)$, where $c_t(y)=\|C_t(y)\|_{\F}$, measures how sensitive the velocity is to that displacement. We estimate the latter using two fitted means per direction.

\subsection{The flow and the reference diffusion have the same marginals}\label{mesh:marginals}

Write $p_t(y)=\int\varphi_d(y-tx)\,\nu(\dd x)$ for the density of $tX+Z$, with $\varphi_d$ the standard Gaussian density. The posterior has density proportional to $\exp\{ty\cdot x-t^2\|x\|^2/2\}$ relative to $\nu$. Bounded support permits differentiation under the integral, giving
\[
 \nabla\log p_t(y)=-y+t m_t(y),\qquad
 \nabla m_t(y)=t C_t(y),\qquad
 \partial_t p_t=-\nabla\cdot(p_t m_t).
\]
The gradient of $m_s$ is bounded by $TR^2d$, so the flow $\Phi_{t,s}$ of $\dot y=m_s(y)$ exists and is invertible. The continuity equation gives $(\Phi_{t,s})_\#p_t=p_s$.

In the forward equation for \eqref{eq:reference}, the added drift cancels the diffusion since $\nabla\cdot(p_t\nabla\log p_t)=\Delta p_t$. For smooth compactly supported $f$, let $g(t,y)=\E[f(Y_s)\mid Y_t=y]$. With $\eta$ constant, the coefficients on $[a,s]$ are smooth and the diffusion uniformly elliptic. The drift grows at most linearly and has bounded spatial derivatives of positive order. Thus $g$ solves the backward equation, with bounded first two spatial derivatives by differentiation in the initial state. Pairing the two equations and integrating by parts using Gaussian decay gives
\[
 \frac{\dd}{\dd t}\int g(t,y)p_t(y)\,\dd y=0,
 \qquad \E f(Y_s)=\int f(y)p_s(y)\,\dd y\quad(Y_a\sim p_a).
\]
For a piecewise constant schedule, apply the argument on successive segments.

For \eqref{eq:energy}, differentiating the first-moment density and using the continuity equation gives, with $\Dt=\partial_t+m_t\cdot\nabla$,
\[
 \partial_t(p_t m_{t,i})=-\sum_j\partial_j[p_t(C_{t,ij}+m_{t,i}m_{t,j})],
 \qquad p_t\Dt m_{t,i}=-\sum_j\partial_j(p_t C_{t,ij}).
\]
The posterior variance identity and integration by parts now yield
\begin{align*}
 -\frac{\dd}{\dd t}\int p_t\tr C_t
 &=\frac{\dd}{\dd t}\left(\int p_t\|m_t\|^2-\E\|X\|^2\right)
   =2\int p_t m_t\cdot\Dt m_t\\
 &=2\int p_t\tr(C_t\nabla m_t)=2t\int p_t c_t^2 .
\end{align*}
The boundary terms vanish by Gaussian decay and bounded posterior moments. Integrating over $[a,T]$ proves \eqref{eq:energy}.

\subsection{When to split, test or accept a time interval}\label{mesh:geometry}

In the adaptive construction fix $\sqrt d\,L^2\le D\le d$ and set
\[
 \theta=c_\theta/L,\qquad h_{\max}=\theta/\sqrt d,\qquad
 \eta=D/d,\qquad \zeta=c_z/(DL).
\]
Choose $c_\theta,c_z$ as in Section~\ref{sec:analysis}. Divide $[a,T]$ into $\lceil(T-a)/h_{\max}\rceil$ equal root cells of width in $[h_{\max}/2,h_{\max}]$ for large $d$. To describe every cell the sampler might visit, generate a \emph{potential mesh} independently of the path and selected levels.

\begin{enumerate}[nosep]
\item Split $I=[t,t+h]$ if $h/t>\zeta$. Otherwise $I$ is eligible.
\item Accept eligible cells with $h\le\theta/d$. For the rest, decide by the vote in Section~\ref{mesh:vote}.
\item For every cell that must split or needs a vote, draw a fresh uniform split fraction in $[1/3,2/3]$. Include both subtrees even if the vote later accepts the parent.
\end{enumerate}

The sampler processes cells from left to right, drawing splits as needed. Only acceptance advances the state, so the accepted cells partition $[a,T]$ on every uncapped run.

\lead{One reference path for all visits} The uncapped reference starts at $p_a$, uses true means in the vote and pilot, and draws each accepted endpoint from \eqref{eq:reference} independently of the pilot given the start. Equivalently, draw the path independently of the mesh and auxiliary randomness, revealing only its initial state and accepted endpoints. Indeed, for a fixed mesh a visit at $t$ uses only the path through $t$ and past decisions. Given $Y_t$, the Markov property and fresh randomness make the future independent of the visit, vote and pilot, proving equivalence by induction.

Conditioning on a visit can bias the start. With the mesh and levels fixed, retaining the indicator gives
\[
 \E[\one_{\{I\text{ accepted}\}}g(Y_t)]\le\E[\one_{\{I\text{ visited}\}}g(Y_t)]\le\int g(y)\,p_t(y)\,\dd y\qquad(g\ge0).
\]

\begin{lemma}[Size of the mesh]\label{mesh:geom}
The potential mesh has depth $O(L)$ and at most $n^3$ cells. All widths are at least $n^{-3}$. At most $O(DL^2)$ cells must split. On an eligible cell,
\[
 \tau^2=2\eta\log(1+h/t),\qquad d\tau^2\le 2c_z/L,\qquad \tau\ge n^{-3}.
\]
Every tested cell satisfies $t\sqrt d\ge (c_\theta/c_z)L^2$.
\end{lemma}
\begin{proof}
Every cell of width at most $b=\min\{a\zeta,\theta/d\}$ is accepted automatically. Each child occupies between $1/3$ and $2/3$ of its parent. Thus the depth is $O(L)$ and, since $a=\sqrt d/(2nL)$, the minimum leaf width is at least $\min\{h_{\max}/2,b/3\}\gtrsim n^{-3/2}L^{-2}$. Disjointness of the leaves and binary branching give the cell count.

Eligibility persists under subdivision. Stop each branch at its first eligible cell, so the internal nodes are exactly the forced splits. A nonroot leaf whose parent starts at $s$ and has width $l>s\zeta$ has log length at least $l/[3(s+l)]\ge\zeta/6$. Summing over disjoint leaves gives at most $6\log(T/a)/\zeta=O(DL^2)$ forced splits. Finally, $h/T\le\log(1+h/t)\le h/t$ gives the bounds on $\tau$, and a test requires $t\zeta\ge h>\theta/d$.
\end{proof}

\subsection{Two rotations per direction}\label{mesh:vote}

For $V\sim\N(0,\I)$, $\E\|C_t(y)V\|^2=c_t(y)^2$ and $\nabla m_t(y)V=tC_t(y)V$. Short finite differences amplify mean errors. We choose the displacement to limit this amplification while keeping the typical log likelihood change small. Rotation preserves the Gaussian channel law.

On each tested cell take $V$ independent of $(X,Z)$ and set, for a small fixed $b_0>0$,
\begin{equation}\label{mesh:rot}
 \rho=\frac{b_0}{t\sqrt d},\quad
 \tilde t=\frac{t}{\sqrt{1+\rho^2}},\quad
 y_\pm=\frac{y\pm\rho V}{\sqrt{1+\rho^2}},\quad
 l=\frac{t\rho}{1+\rho^2},\quad U=\frac{m_{\tilde t}(y_+)-m_{\tilde t}(y_-)}{2l}.
\end{equation}
For $y=tX+Z$ we have $y_\pm\sim p_{\tilde t}$ since $(Z\pm\rho V)/\sqrt{1+\rho^2}$ are standard Gaussian. Lemma~\ref{mesh:geom} gives $\tilde t\ge t/2$ and $l\asymp d^{-1/2}$. Put $A_0=\theta/h$. Given the direction, a hard cutoff could turn arbitrarily close estimates into opposite votes and make the conditional KL infinite. We use the Lipschitz split probability
\[
 p(U)=0.001+0.998\min\{1,(\|U\|/A_0-1)_+\}.
\]
The reference uses $p(U)$ and the sampler uses $p(\wh U)$ with fitted means in \eqref{mesh:rot}. Split if at least $N_v/24$ of $N_v=\lceil C_{\rm vote}L\rceil$ independent directions vote to split, using fresh coins. Choose $C_{\rm vote}$ so that $2(0.03)^2 C_{\rm vote}\ge100$ for the margin below.

\begin{lemma}[Separation in the reference test]\label{mesh:test}
For every tested cell, with $Y\sim p_t$ and fresh directions and votes, the probability that the reference splits with $c_t(Y)\le A_0/25$ or accepts with $c_t(Y)\ge5A_0$ is $O(n^{-100})$.
\end{lemma}
\begin{proof}
Write $C=C_t(y)$ and $c=\|C\|_\F$. When $C$ has rank one, $\|CV\|$ has the law of $c$ times the absolute value of a standard normal. The vote only needs a constant probability of a large response when $c$ is large.

Fix $y$ and let $P$ denote its posterior. We first show that outside a set of $p_t$-mass $O(n^{-120})$,
\begin{equation}\label{mesh:direction}
 \E_V\|U-CV\|^2\le C_R b_0^2 c^2+n^{-100}
\end{equation}
for sufficiently small fixed $b_0$. Differentiating in $V$ cancels the small denominator in \eqref{mesh:rot} and reduces the problem to comparing covariances. Indeed, $D_VU=(C_{\tilde t}(y_+)+C_{\tilde t}(y_-))/2$. Since $U-CV$ is odd in $V$, the Gaussian Poincar\'e inequality and convexity yield
\[
 \E_V\|U-CV\|^2
 \le \E_V\|D_VU-C\|_\F^2
 \le \tfrac12\sum_{\pm}\E_V\|C_{\tilde t}(y_\pm)-C\|_\F^2 .
\]

For either sign the new posterior has density $f$ with respect to $P$. Comparing the Gaussian likelihoods gives
\[
 f(X)=\frac{\exp(\pm l V\cdot X+q(X))}{Z_V},\qquad
 q(X)=-\frac{\rho^2}{1+\rho^2}
 \left[t(y-tX)\cdot X+\tfrac12t^2\|X\|^2\right].
\]
Here $Z_V$ normalizes $f$. Under $y=tX+Z$, conditional on $X$, $q$ is Gaussian with standard deviation at most $Rb_0^2/(t\sqrt d)=O(b_0^2/L^2)$ and mean of magnitude at most $R^2b_0^2/2$. For $F=\{|q|>K_Rb_0^2\}$ with $K_R$ large, the Gaussian tail bound and Cauchy--Schwarz give
\[
 \E[e^{8|q|}\one_F]\le C e^{-c'L^4},\qquad
 \Prb_{y\sim p_t}\{\E_P[e^{8|q|}\one_F]>n^{-120}\}
 \le C n^{120}e^{-c'L^4}=O(n^{-120}).
\]
Fix a start outside this exceptional set. For fixed $X$, $lV\cdot X$ has standard deviation at most $Rb_0$. On $F^c$ the numerator of $f$ differs from one by $O_R(b_0)$ in $L^8(V)$ since $|e^w-1|\le |w|(1+e^w)$. Everywhere its norm is $O_R(e^{|q|})$. Minkowski's and Jensen's inequalities give
\[
 \|Z_V-1\|_8=O_R(b_0+n^{-120}),\qquad
 Z_V\ge\exp(\pm l V\cdot\E_P X+\E_P q),\qquad \|1/Z_V\|_8=O_R(1).
\]
Thus for fixed $b_0$ and large $d$, H\"older gives $\|f(X)-1\|_4=O_R(b_0)$ on $F^c$ and $\|f(X)\|_4\lesssim_R e^{|q|}$ everywhere.

To retain the factor $c^2$ in \eqref{mesh:direction}, write $C=\E[D_{12}D_{12}^{\top}]/2$ with $D_{ij}=X_i-X_j$ for independent $X_1,\ldots,X_4\sim P$. Put $f_i=f(X_i)$ using the same $V$ for all four draws. Expanding the squared norm gives
\[
 \E_V\|C_{\tilde t}(y_\pm)-C\|_{\F}^2
 =\tfrac14\E_{P^4}\left[(D_{12}\cdot D_{34})^2
             \E_V[(f_1f_2-1)(f_3f_4-1)]\right].
\]
The kernel $(D_{12}\cdot D_{34})^2$ has expectation $4\tr(C^2)=4c^2$. When all four draws avoid $F$, H\"older bounds each factor inside $\E_V$ by $O_R(b_0)$ in $L^2(V)$. Otherwise bound the kernel by $O_R(d^2)$ and the absolute inner expectation by $C_R\prod_i e^{|q(X_i)|}$. By independence,
\[
 \E_V\|C_{\tilde t}(y_\pm)-C\|_{\F}^2
 \lesssim_R b_0^2 c^2 + d^2 \E_P[e^{|q|}\one_F](\E_P e^{|q|})^3
 \lesssim_R b_0^2 c^2 +d^2 n^{-120},
\]
proving \eqref{mesh:direction}.

\lead{From one direction to a decision} For $c\le A_0/25$, Minkowski and \eqref{mesh:direction} give $\E_V\|U\|^2\le 2c^2+O(n^{-100})$ for small $b_0$. For $c\ge5A_0$, Paley--Zygmund with $\E\|CV\|^4\le3c^4$ gives $\Prb(\|CV\|\ge c/\sqrt2)\ge1/12$. Choose $b_0$ so that \eqref{mesh:direction} gives $\Prb(\|U-CV\|>0.3c)\le1/120$. On the intersection of the two favorable events, $\|U\|\ge5(1/\sqrt2-0.3)A_0>2A_0$. Hence
\[
 \begin{aligned}
 c\le A_0/25&\implies \E_V p(U)\le0.001+\E_V\|U\|^2/A_0^2\le0.001+2/625+o(1),\\
 c\ge5A_0&\implies \E_V p(U)\ge0.999(1/12-1/120).
 \end{aligned}
\]
Both margins from $1/24$ exceed $0.03$. Conditional independence of the votes gives Hoeffding's bound $e^{-2N_v(0.03)^2}\le n^{-100}$ in both ranges. Integrate over retained starts and add the exceptional mass.
\end{proof}

\begin{lemma}[Cost of the split decision]\label{mesh:kl}
Fix the selected levels and the potential mesh. On a tested cell $I$ let $K_I^{\rm vote}$ be the conditional KL from the reference decision to the sampler's decision at a common history. Then
\begin{equation}\label{mesh:voteKL}
 \E[\one_{\{I\text{ visited}\}}K_I^{\rm vote}]\lesssim dL^3 r_I^2 G_I^{\rm rot},
 \qquad r_I=h/t ,
\end{equation}
where the expectation uses reference histories and $G_I^{\rm rot}$ is from \eqref{grid:G}.
\end{lemma}
\begin{proof}
Both tests use the same law for the directions. Given a direction, the vote probabilities stay in $[0.001,0.999]$, so the Bernoulli $\chi^2$ bound gives
\[
 \KL\big(\Ber(p(U))\|\Ber(p(\wh U))\big)
 \le \frac{(p(U)-p(\wh U))^2}{p(\wh U)(1-p(\wh U))}
 \lesssim \frac{\|U-\wh U\|^2}{A_0^2}.
\]
Only the fitting errors enter $U-\wh U$. With the visit indicator retained, each rotated observation has sublaw dominated by $p_{\tilde t}$ (Section~\ref{mesh:geometry}). Data processing and \eqref{grid:G} give
\begin{align*}
 \E[\one_{\{I\text{ visited}\}}K_I^{\rm vote}]
 &\lesssim \frac{N_v}{l^2 A_0^2}\sum_{\pm}\E\big[\one_{\{I\text{ visited}\}}\|(\wh m_{\tilde t}-m_{\tilde t})(y_\pm)\|^2\big]\\
 &\lesssim \frac{N_v}{l^2 A_0^2}\frac{G_I^{\rm rot}}{t^2}
 \lesssim dL^3 r_I^2 G_I^{\rm rot},
\end{align*}
since $l^{-2}=O(d)$, $A_0^{-2}=h^2L^2/c_\theta^2$ and $N_v=O(L)$.
\end{proof}

\section{Predicting the probability flow on a short interval}\label{app:local}

An accepted step can still move a long way under the mean velocity. We predict this motion by integrating the posterior mean along successive paths, starting with a straight line. We call this prediction the pilot. Here we analyze its exact Picard iterates. Appendix~\ref{app:pilot} treats the perturbations at the query points.

Fix $I=[t,t+h]\subseteq[a,T]$ with $0<h\le h_{\max}=\theta/\sqrt d$, $\theta=c_\theta/L$ and $L\le d^{1/4}$. With $m^{[0]}(r)=m_t(y)$, define the stage-$j$ path and velocity by
\begin{equation}\label{local:picard}
 x_j(r)=y+\int_0^r m^{[j-1]}(v)\,\dd v,\qquad
 m^{[j]}(r)=m_{t+r}(x_j(r)),\qquad 1\le j\le J=2\lceil 50\log_2 n\rceil .
\end{equation}
Since $\nabla m_t=tC_t$, the global bound $\|C_t\|_{\F}\le R^2d$ cannot ensure contraction over a step of length $h_{\max}$. The test in Appendix~\ref{app:mesh} controls only the \emph{initial} covariance. Put
\[
 A=K_I=(6+R^2)\min\{\theta/h,d\},\qquad
 \mathcal A=\{y:\|y\|\le (TR+2)\sqrt d,\ c_t(y)\le A\}.
\]
We show that for most starts in $\mathcal A$, the covariance remains $O(A)$ along every predicted path. This suffices for contraction since $\sqrt d\lesssim A\lesssim d$ and $hA\le(6+R^2)c_\theta/L$.

\begin{theorem}[Accuracy and distributions of the exact Picard iterates]\label{local:thm}
There is a set $\GG=\GG(t,h)\subseteq\mathcal A$, Borel jointly in $(t,h,y)$, such that $p_t(\mathcal A\setminus\GG)=O(n^{-40})$. Uniformly for $1\le j\le J$ the following conclusions hold.
\begin{enumerate}
\item For $y\in\GG$, $m^{[j]}$ extends holomorphically to a neighborhood of
\[
 \ww=\{r(1+\mathrm i\omega):0\le r\le h,\ |\omega|\le 1\},
 \qquad \sup_{z\in\ww}\|m^{[j]}(z)\|\lesssim\sqrt d .
\]
\item For every $r\in[0,h]$ and Borel $D\subseteq\R^d$,
\begin{equation}\label{local:dom}
 \Prb_{y\sim p_t}\{y\in\GG,\ x_j(r)\in D\}\le 2p_{t+r}(D).
\end{equation}
\item For $y\in\GG$ and $0\le r\le h$,
\[
 c_{t+r}(x_j(r))+c_{t+r}(\Phi_{t,t+r}(y))\lesssim A,\qquad
 \max_{i\in\{J-1,J\}}\sup_{0\le v\le h}\|x_i(v)-\Phi_{t,t+v}(y)\|\le n^{-50}.
\]
\end{enumerate}
\end{theorem}

Part 1 permits accurate quadrature (Section~\ref{local:panels}). Part 2 transfers score error bounds to the nodes. Part 3 controls the displacement in the endpoint correction (Appendix~\ref{app:transition}).

On any eligible cell (Section~\ref{mesh:geometry}) the reference decision satisfies
\begin{equation}\label{local:accept}
 \Prb_{y\sim p_t}\{\text{reference accepts }I,\ y\notin\GG\}=O(n^{-40}).
\end{equation}
Indeed, the norm cutoff excludes mass $e^{-\Omega(d)}=O(n^{-100})$. If $h\le\theta/d$ then $c_t\le R^2d\le A$. Otherwise $c_t>A$ implies $hc_t>5\theta$, so Lemma~\ref{mesh:test} bounds the accepted mass above $A$ by $O(n^{-100})$. Both \eqref{local:dom} and \eqref{local:accept} hold with the visit indicator retained (Section~\ref{mesh:geometry}).

Why exclude any starts from $\mathcal A$? Even with small initial covariance, the complex extension in part 1 can have a pole. For $R=1$, $\gamma=1/4$, $t=1$ and fixed $\delta$, the step $h=c_z/(\sqrt d\,L^3)$ is eligible at rate $D=\sqrt d\,L^2$. Choose a prior on $0$ and the all-ones vector $\mathbf u$ so that at $y=2\mathbf u$ the posterior mass $q$ of $\mathbf u$ satisfies $q/(1-q)=e^{-dh/2}$. Then $c_t(y)=dq(1-q)=o(1)$, so $y\in\mathcal A$. Along $x_1(z)=y+zq\mathbf u$ the log odds are
\[
 \ell(z)=-dh/2+d\big[(1+q)z+(q-1/2)z^2\big].
\]
Since $dh^2+dhq=o(1)$, the small root of $\ell(z)=\mathrm i\pi$ is $h/2+\mathrm i\pi/d+o(1/d)$, in the interior of $\ww$. Here $1+\exp(\ell(z))$ has a simple zero and the numerator of the mean is nonzero. By continuity of the root the pole persists on an open set of starts.

We use the same change of variables at two scales. Move each start by $s$ times a predicted velocity. By injectivity, the density at the image times the Jacobian integrates to at most one over the retained starts. At $s\gg h$ this bounds an exponential moment of the posterior weights, which lets us rule out poles throughout the step. At $s\le h$ a lower bound of $p_t/2$ on the same product gives part 2.

\subsection{An Euler step gives the first exponential moment}\label{local:first}

Fix $y\in\mathcal A$. Let $P$ denote the posterior at $(t,y)$, $m=m_t(y)$, $C=C_t(y)$ and $S=X-m$. Under the move $(t,y)\mapsto(t+s,y+sm)$ the Gaussian exponent changes by $s(b-t\tr C)-s^2V$, where
\[
 b=(y-tX)\cdot S+t\tr C,\qquad V=\|S\|^2/2,\qquad \E_P b=0 .
\]
Since $b$ is centered, an exponential moment bound on its positive tail controls $\E_P|b|$. Taking $s_0=hL^{3/2}$ makes $hL/s_0$ small while keeping the quadratic loss $s_0^2(d+A^2)=O(L)$. The channel is defined even for $t+s_0>T$.

The Euler map $y\mapsto y+s_0m$ is injective since $\nabla m_t=tC_t\succeq0$. Its log Jacobian cancels the trace term. Indeed, applying $\log(1+x)\ge x-x^2/2$ to the eigenvalues of $s_0tC$ and using $V\le 2R^2d$ gives
\begin{align*}
 \log\frac{p_{t+s_0}(y+s_0m)\det(\I+s_0tC)}{p_t(y)}
 &= \log\E_P e^{s_0b-s_0^2 V}-s_0t\tr C+\log\det(\I+s_0tC)\\
 &\ge \log\E_P e^{s_0b}-s_0^2(2R^2d+T^2 A^2/2).
\end{align*}
For small enough $c_\theta$ the loss is at most $L$. Changing variables gives $\int_{\mathcal A}p_t(y)\E_P e^{s_0b}\,\dd y\le n$. By Markov's inequality, removing mass at most $n^{-99}$ leaves a set $\mathcal S_1\subseteq\mathcal A$ on which
\begin{equation}\label{local:base}
 \E_P e^{s_0b}\le n^{100},\qquad
 \E_P|b|=2\E_P b_+\le 2s_0^{-1}\log(1+n^{100})\lesssim L/s_0 .
\end{equation}

\subsection{How posterior moments control the velocity and its derivatives}\label{local:complex}

Use bilinear dot products in analytic expressions and the usual Hermitian norm for bounds. Extend \eqref{local:picard} by
\[
 x_j(z)=y+z\int_0^1m^{[j-1]}(\lambda z)\,\dd\lambda,\quad
 m^{[j]}(z)=
 \frac{\int X\exp(\ell_j(X))\,\dd\nu(X)}{\int\exp(\ell_j(X))\,\dd\nu(X)},\qquad
 \ell_j(X)=(t+z)x_j(z)\cdot X-\tfrac12(t+z)^2\|X\|^2 .
\]
Writing $e_j=x_j(z)-y-zm$, the exponent relative to the starting posterior, up to terms independent of $X$, is
\begin{equation}\label{local:tilt}
 \Psi_j=z b-z^2 V+(t+z)e_j\cdot S .
\end{equation}
Set $\Lambda_j=\exp(\Psi_j)$ and $\E_j f=\E_P(f\Lambda_j)/\E_P\Lambda_j$ whenever defined. Write $\xi_j=m^{[j]}(z)-m$ and $C^{[j]}=\E_j SS^\top-\xi_j\xi_j^\top$. For real $z=r$, $C^{[j]}$ is precisely $C_{t+r}(x_j(r))$.

Large weights can inflate the covariance, and a vanishing denominator can create a pole. We therefore seek two bounds at stage $j$,
\begin{equation}\label{local:stable}
 \big(\E_P|\Lambda_j|^L\big)^{1/L}\le2,\qquad |\E_P\Lambda_j|\ge1/2
 \qquad (z\in\ww).
\end{equation}
Assume \eqref{local:stable} through stage $j$ on a subset of $\mathcal S_1$. We first bound the derivatives needed for a change of variables at stage $j+1$. Section~\ref{local:induction} uses this change of variables to prove \eqref{local:stable} at the new stage.

Each normalized complex posterior has total variation norm at most four. For $0\le F\le C_0d$ and $i\le j$, H\"older gives
\begin{equation}\label{local:holder}
 \E_P(F|\Lambda_i|)\le 2(C_0d)^{1/L}(\E_P F)^{1-1/L}.
\end{equation}
For any real $M\succeq0$ of unit Frobenius norm, $\E_P(S^\top M S)=\tr(MC)\le A$. Taking $F=S^\top M S$ in \eqref{local:holder} and maximizing over $M$ gives $\|\E_P[SS^\top|\Lambda_i|]\|_\F\lesssim A$ since $d^{1/L}\le e$. With independent posterior copies,
\[
 \|\E_P[SS^\top\Lambda_i]\|_\F^2
 \le \E_{P\otimes P}\big[(S\cdot S')^2|\Lambda_i||\Lambda_i'|\big]
 =\|\E_P[SS^\top|\Lambda_i|]\|_\F^2 .
\]
For a unit vector $v$, Cauchy--Schwarz gives $|v^*\xi_i|^2\lesssim\E_P[|v^*S|^2|\Lambda_i|]\lesssim A$. Thus $\|\xi_i\|\lesssim\sqrt A$ and
\begin{equation}\label{local:moments}
 \|C^{[i]}\|_\F\lesssim A,\qquad |\tr C^{[i]}|\lesssim d,\qquad
 \|m^{[i]}(z)\|\lesssim\sqrt d,\qquad |\E_i b|\lesssim L/s_0 .
\end{equation}
The middle bounds follow from bounded support and the total variation estimate. For the last, apply \eqref{local:holder} to $|b|\lesssim d$ and use \eqref{local:base}.

Differentiating the quotient gives $D_y m^{[i]}=(t+z)C^{[i]}D_y x_i$. For $D_i=\sup_{z\in\ww}\|D_yx_i-\I\|_\F$, \eqref{local:picard} and \eqref{local:moments} imply
\[
 D_1\le\sqrt2\,ThA,\qquad D_{i+1}\le C_1hA(1+D_i)\quad(1\le i\le j).
\]
Since $hA=o(1)$, we have $D_i\lesssim hA$ and $\|D_y m^{[i]}\|_\F\lesssim A$ uniformly through stage $j$.

For differentiation, integrate the preceding holomorphic velocity on the convex neighborhood $\ww+\{z:|z|<\epsilon\}$. Bounded support permits differentiation under the integrals. By compactness and \eqref{local:stable}, shrinking $\epsilon$ and the neighborhood of the start keeps the denominator nonzero. In coordinates $(r/h,\omega)\in[0,1]\times[-1,1]$ this gives local continuity in $(t,h,y)$ and smoothness in $y$. Testing uniform bounds on a countable dense subset of this rectangle makes the restrictions jointly Borel.

\subsection{Different starting points have different images}\label{local:injective}

To repeat the Euler argument at stage $j+1$, we need to replace $m$ by an average of predicted velocities. Indeed, for $z=r(1+\mathrm i\omega)$ the real displacement $\Rea(x_{j+1}(z)-y)$ is $r$ times the average of $\Rea[(1+\mathrm i\omega)m^{[j]}(\lambda z)]$ over $\lambda\in[0,1]$. Let $u$ be any average of $m$ and fields $\Rea[(1+\mathrm i\omega)m^{[i]}(z)]$ with $1\le i\le j$, $|\omega|\le1$ and $z\in\ww$, using a probability measure independent of $y$. Then
\[
 \|u-m\|\lesssim\sqrt A,\qquad \|D_yu\|_\F\lesssim A.
\]
Set $s_1=C_{\rm aux}hL$ with $101/C_{\rm aux}<\log 2$ for Section~\ref{local:induction}. We claim that $F_s(y)=y+s u(y)$ is injective on the retained set for $0\le s\le s_1$. The derivative bound alone does not suffice on a disconnected set, so we compare the posteriors at two starts directly.

Suppose $F_s(y)=F_s(y')$ with $s>0$ and denote differences at these two starts by $\partial$. Monotonicity of the initial mean gives
\[
 \|\partial y\|^2+s^2\|\partial m\|^2
 \le\|\partial y+s\partial m\|^2=s^2\|\partial(u-m)\|^2\lesssim s^2 A .
\]
In particular $\|\partial m\|\lesssim\sqrt A$. At stage $i$ and complex time $z$, let $p,p'$ be the normalized posterior densities relative to $\nu$ at $w=x_i(z;y)$ and $w'=x_i(z;y')$. Define
\[
 D=X-X',\qquad U=p(X)p'(X'),\qquad U'=p'(X)p(X').
\]
Integrate against $\nu\otimes\nu$. Exchanging the copies gives $\partial m^{[i]}(z)=\tfrac12\int D(U-U')$. The products share a normalizing denominator and their unnormalized exponents differ by $(t+z)(w-w')\cdot D$. Integrating the exponential between these exponents gives
\[
 |U-U'|\le |t+z|\,|(w-w')\cdot D|\,(|U|+|U'|).
\]
For a complex unit vector $v$, write $D=(X-m)+(m-m')-(X'-m')$. The outer terms have directional second moments $O(A)$ under $|U|$ by \eqref{local:holder}, and the middle term has squared norm $O(A)$ by the collision bound. Exchanging $X$ and $X'$ gives the same bound for $D$ under $|U'|$. Writing $W=|U|+|U'|$ and applying Cauchy--Schwarz gives
\begin{equation}\label{local:pair}
 \|\partial m^{[i]}(z)\|
 \lesssim \sup_{\|v\|=1}
 \left(\int |v^*D|^2 W\right)^{1/2}
 \left(\int |(w-w')\cdot D|^2 W\right)^{1/2}
 \lesssim A\|\partial x_i(z)\| .
\end{equation}
Taking $i=1$ and $z=0$ gives $\|\partial m\|\lesssim A\|\partial y\|$. Substituting into \eqref{local:picard},
\[
 \Delta_x:=\max_{1\le i\le j}\sup_{z\in\ww}\|\partial x_i(z)\|
 \le\|\partial y\|+O(hA)\Delta_x\le 2\|\partial y\|
\]
for small enough $hA$. Averaging \eqref{local:pair} now gives $\|\partial y\|=s\|\partial u\|\lesssim s_1A\|\partial y\|$. Since $s_1A\le C_{\rm aux}(6+R^2)c_\theta$, small enough $c_\theta$ forces $y=y'$.

\subsection{One change of variables gives both moment and density bounds}\label{local:change}

For a velocity $u$ from Section~\ref{local:injective} and $0\le s\le s_1$, put
\[
 b_u=b+t(u-m)\cdot S,\qquad
 W_s=\frac{p_{t+s}(F_s(y))\det(\I+sD_yu)}{p_t(y)}.
\]
For the Euler velocity $m$ the terms linear in $s$ cancel in $\log W_s$. For $u$ their coefficient is $\mathcal R(u)=\tr D_yu-t\tr C-(y-tm)\cdot(u-m)$. Bounding the traces separately could cost order $d$. To retain the cancellation, expand $b$ about $m$ and average under the stage-$i$ posterior to get
\[
 \E_i b=(y-tm)\cdot\xi_i-t\big(\tr C^{[i]}-\tr C+\xi_i\cdot\xi_i\big).
\]
Thus for $u=\Rea[(1+\mathrm i\omega)m^{[i]}(z)]$ the derivative identity yields
\begin{align*}
 \mathcal R(u)=\Rea\big\{(1+\mathrm i\omega)\big[&
 -\E_i b-t\xi_i\cdot\xi_i+z\tr C^{[i]}\\
 &+(t+z)\tr\{C^{[i]}(D_yx_i-\I)\}\big]\big\}.
\end{align*}
By \eqref{local:moments} and the Jacobian bound,
$|\mathcal R(u)|\lesssim L/s_0+A+hd+hA^2$. This extends to averages by affinity.

Expanding the Gaussian densities gives
\[
 \log\frac{p_{t+s}(F_s(y))}{p_t(y)}
 =-st\tr C-s(y-tm)\cdot(u-m)+
 \log\E_P\exp\big(s b_u-s^2\|X-u\|^2/2\big).
\]
For $s\le s_1$, small enough $c_\theta$ gives $\|sD_yu\|_\op\le1/2$. Thus the determinant is positive and $\log\det(\I+sD_yu)=s\tr D_yu+O(s^2A^2)$, using $|\tr M^k|\le\|M\|_\F^2\|M\|_\op^{k-2}$ for $k\ge2$ even for nonsymmetric $M$. Since $\|X-u\|^2=O(d)$,
\begin{equation}\label{local:distortion}
 \log W_s\ge\log\E_P e^{s b_u}
 -O\big(s(L/s_0+A+hd+hA^2)+s^2(d+A^2)\big).
\end{equation}
As $hA,h\sqrt d=O(1/L)$, the loss is $O(\sqrt L)$ at $s=s_1$ and $O(L^{-1/2})$ for $s\le h$.

Partition the current set $\mathcal S$ into countably many Borel pieces in inverse-function neighborhoods. Their images are disjoint by injectivity, so $\int_{\mathcal S}W_s p_t\,\dd y\le1$. At $s=s_1$ this yields the next exponential moment. For $s\le h$, Jensen's inequality and $\E_P b_u=0$ give $W_s\ge1/2$ by \eqref{local:distortion}. Hence for any Borel $D$,
\[
 \int_{\mathcal S\cap F_s^{-1}(D)}p_t(y)\,\dd y
 \le2\int_{\mathcal S\cap F_s^{-1}(D)}p_{t+s}(F_s(y))\det DF_s(y)\,\dd y
 \le2p_{t+s}(D).
\]
For $x_{j+1}(r)$ take $s=r$ and $u=\int_0^1 m^{[j]}(\lambda r)\,\dd\lambda$. For $x_1(r)$ take $u=m$.

\subsection{Propagating the moment bounds through all stages}\label{local:induction}

We now prove \eqref{local:stable} by induction. The Euler estimate starts the moment bound, and \eqref{local:distortion} propagates it. The same normalizer estimate completes both steps.

At stage one $e_1=0$. On $\mathcal S_1$, for $z=r(1+\mathrm i\omega)$, log convexity with $Lr/s_0\le L^{-1/2}$ and \eqref{local:base} give
\[
 \frac1L\log\E_P e^{L\Rea\Psi_1}\le O(h^2d)+100Lh/s_0
 = O(L^{-1/2})<\log 2.
\]

Suppose \eqref{local:stable} holds through stage $j$ on $\mathcal S_j$. For a fixed parameter pair $(r,\omega)$ define
\[
 u_{j+1}(y)=\Rea\left[(1+\mathrm i\omega)\int_0^1m^{[j]}(\lambda z)\,\dd\lambda\right].
\]
Injectivity from Section~\ref{local:injective} and \eqref{local:distortion} at $s=s_1$ give
\[
 \int_{\mathcal S_j}\E_P\exp(s_1 b_{u_{j+1}})\,p_t(y)\,\dd y\le e^{O(\sqrt L)} .
\]
The exceptional starts could depend on $z$. To obtain a single set for the whole wedge, take a grid of mesh at most $n^{-10}$ in $(r/h,\omega)\in[0,1]\times[-1,1]$ with $O(n^{20})$ points. Retain in $\mathcal S_{j+1}$ the starts with $\E_P\exp(s_1 b_{u_{j+1}})\le n^{100}$ at every grid point. Markov's inequality and a union bound remove at most $n^{-80+o(1)}$ mass.

To interpolate, use $x'_j=m^{[j-1]}$ and differentiate the posterior quotient,
\[
 (m^{[j]})'(z)=\Cov_j\big(X,(x_j+(t+z)x'_j)\cdot X-(t+z)\|X\|^2\big).
\]
Since $\|x_j\|,\|x'_j\|\lesssim\sqrt d$ and the absolute posterior mass is bounded, $\|(m^{[j]})'\|\lesssim d^{3/2}$. For either parameter derivative $\partial$ in $(r/h,\omega)$ we therefore have
\[
 \|\partial u_{j+1}\|\lesssim\sqrt d+hd^{3/2},
 \qquad |\partial(s_1 b_{u_{j+1}})|\lesssim s_1(d+hd^2)=O(d)
\]
uniformly on the support. Moving to a nearest grid point changes the exponent by $o(1)$, so
\[
 \sup_{r,\omega}\log\E_P e^{s_1 b_{u_{j+1}}}\le101L
 \qquad\text{on }\mathcal S_{j+1}.
\]

We have $e_{j+1}=z\int_0^1(m^{[j]}(\lambda z)-m)\,\dd\lambda$, so $\|e_{j+1}\|\lesssim h\sqrt A$ and $\Rea e_{j+1}=r(u_{j+1}-m)$. By \eqref{local:tilt},
\[
 \Rea\Psi_{j+1}=r b_{u_{j+1}}+\Rea(-z^2 V+z e_{j+1}\cdot S)
               =r b_{u_{j+1}}+O(h^2d).
\]
Log convexity with $Lr/s_1\le1/C_{\rm aux}$ now gives
\begin{align*}
 \frac1L\log\E_P e^{L\Rea\Psi_{j+1}}
 &\le O(h^2d)+\frac{r}{s_1}\log\E_P e^{s_1 b_{u_{j+1}}}\\
 &\le O(h^2d)+101Lh/s_1\le 101/C_{\rm aux}+o(1)<\log 2 .
\end{align*}

In both steps ($i=1,j+1$) we have $\|e_i\|\lesssim h\sqrt A$. Since $\E_P|w\cdot S|\le\sqrt A\|w\|$ for every complex $w$, \eqref{local:tilt} and \eqref{local:base} give
\[
 \E_P|\Psi_i|\lesssim hL/s_0+h^2d+hA=O(L^{-1/2}),\qquad
 \sup_{X\in\operatorname{supp}\nu}|\Psi_i|=O(d).
\]
Interpolation, $|e^v-1|\le |v|(1+e^{\Rea v})$ and H\"older's inequality yield
\[
 |\E_P\Lambda_i-1|
 \le (1+\|\Lambda_i\|_{L^L(P)})\,\|\Psi_i\|_{L^{L/(L-1)}(P)}
 \le 3(C_2d)^{1/L}(\E_P|\Psi_i|)^{1-1/L}=O(L^{-1/2}).
\]
Hence $|\E_P\Lambda_i|\ge1/2$ for large $d$, completing the induction. On $\GG=\mathcal S_J$ the holomorphic extensions, moment and density bounds hold for every stage. The total mass removed is $O(n^{-99}+Jn^{-80+o(1)})=O(n^{-40})$.

\subsection{The last two iterates approximate the entire flow segment}\label{local:contraction}

Fix $y\in\GG$ and real $r\in[0,h]$. The argument for \eqref{local:pair} applies also to two different real stages at time $t+r$. Their posterior directional second moments are bounded by $O(A)$ about the \emph{same} initial mean $m$, so that
\[
 \|m^{[i]}(r)-m^{[i-1]}(r)\|\lesssim A\|x_i(r)-x_{i-1}(r)\|,\qquad 2\le i\le J.
\]
Let $(\mathcal P x)(r)=y+\int_0^r m_{t+v}(x(v))\,\dd v$. Integrating the last inequality with $C_3hA\le1/2$ gives, for $i=J-1,J$,
\[
 \|\mathcal P x_i-x_i\|_\infty
 \le (C_3hA)^{i-1}\|x_2-x_1\|_\infty
 \lesssim h\sqrt d\,2^{-(i-1)}\le n^{-70}.
\]
The small residual controls the distance to the flow once we prove contraction in a neighborhood of $x_i$. A displacement $\|w\|\le d^{-1/2}$ from $x_i(r)$ tilts the posterior by $\exp((t+r)w\cdot X)$ before normalization, giving density ratio at most $e^{2TR}$. Minimizing the second moment about a scalar predictor in each direction gives
\[
 C_{t+r}(x_i(r)+w)\preceq e^{2TR}C^{[i]}(r),\qquad
 \|C_{t+r}(x_i(r)+w)\|_\F\lesssim A
\]
by eigenvalue monotonicity. Since $\nabla m_{t+r}=(t+r)C_{t+r}$, $\mathcal P$ contracts by at most $1/2$ on the closed uniform ball of radius $d^{-1/2}$ about $x_i$. The residual bound keeps its image in this ball. Its fixed point, the exact flow, lies within $2n^{-70}$ of $x_i$ and inherits the covariance bound. This proves Theorem~\ref{local:thm}.\hfill$\square$

\subsection{Integrating the predicted velocities from finitely many values}\label{local:panels}

Near either endpoint the largest disk centered at $r$ inside $\ww$ shrinks. Dyadic panels keep the ratio of panel width to disk radius fixed up to constants. To limit amplification of data errors, we average in angle with a kernel that reproduces low-degree polynomials.

Set $P_*=\lceil60\log_2 n\rceil$. Take the $P_*$ panels $[h2^{-p-1},h2^{-p}]$, $1\le p\le P_*$, and their reflections about $h/2$. On a panel $P=[b,b+\ell]$ write $r(\phi)=b+\ell(1-\cos\phi)/2$. Take the $2J$ nodes $r(\phi_i)$ with $\phi_i=2\pi(i+1/2)/(4J)$, $0\le i<2J$. Extend the formula for $\phi_i$ to $i<4J$ and reflect the data by $a_{4J-1-i}=a_i$ for $0\le i<2J$. On this panel define
\[
 F_k(\phi)=\frac1k\left|\sum_{j=0}^{k-1}e^{\mathrm i j\phi}\right|^2,\qquad
 T_k a(\phi)=\frac1{4J}\sum_{i=0}^{4J-1}F_k(\phi-\phi_i)a_i,\qquad
 (\mathcal I a)(r(\phi))=(2T_{2J}-T_J)a(\phi).
\]
This even trigonometric polynomial in $\phi$ is a polynomial in $\cos\phi$ and hence in $r$. Use the right panel at shared boundaries and the nearest panel value on each omitted end interval. For integration, let $\mathcal I^0 a$ agree with $\mathcal I a$ on the panels and vanish on the omitted intervals. With $r_i$ the $4P_*J$ distinct nodes in increasing order, define
\begin{equation}\label{local:rows}
 \sum_i Q_{ki} a_i=\int_0^{r_k}(\mathcal I^0 a)(r)\,\dd r .
\end{equation}

\begin{lemma}[Panel estimates]\label{local:panel}
For arbitrary vector data the absolute row sums of $\mathcal I$ and $Q$ are at most $3$ and $3h$, respectively. On each panel,
\begin{equation}\label{local:square}
 \frac1{|P|}\int_P\|(\mathcal I a)(r)\|^2\dd r
 \le\frac{9\pi}{2}\,\frac1{2J}\sum_{r_i\in P}\|a_i\|^2 .
\end{equation}
For $y\in\GG$, $1\le j\le J$ and $a_i=m^{[j]}(r_i)$,
\[
 \left\|\sum_iQ_{ki}a_i-\int_0^{r_k}m^{[j]}(r)\,\dd r\right\|\le n^{-50},
 \qquad \|\mathcal I a-m^{[j]}\|_\infty\le n^{-50}.
\]
At $j=J$, the same reconstruction approximates the true flow velocity $r\mapsto m_{t+r}(\Phi_{t,t+r}(y))$ uniformly to error $O(n^{-50})$.
\end{lemma}

\begin{proof}
For $k\in\{J,2J\}$ the weights of $T_k$ are nonnegative and sum to one, since the $4J$-point rule integrates the frequencies of $F_k$ exactly. This gives the row bounds. Put $b_i=\|a_i\|^2$. By Cauchy--Schwarz, $\|(\mathcal I a)(r(\phi))\|^2\le3(2T_{2J}+T_J)b(\phi)$. Evenness and $\int_0^{2\pi}F_k(\phi)\,\dd\phi=2\pi$ then give
\[
 \frac1\ell\int_P\|\mathcal I a\|^2\dd r
 \le\frac32\int_0^\pi (2T_{2J}+T_J)b(\phi)\,\dd\phi
 =\frac{9\pi}{2}\,\frac1{2J}\sum_{r_i\in P}\|a_i\|^2,
\]
where we used $\dd r/\ell=\tfrac12\sin\phi\,\dd\phi$.

For polynomials of degree at most $J$, the product with the shifted kernel has angular degree at most $3J-1<4J$. The discrete average thus equals convolution. Since $F_k$ has Fourier coefficients $(1-|l|/k)_+$, $2F_{2J}-F_J$ has multiplier one at $|l|\le J$. Hence $\mathcal I$ reproduces these polynomials.

The midpoint of a left panel is $3\ell/2$, at distance $3\ell/(2\sqrt2)>\ell$ from each sloping side of $\ww$. The reflected midpoint has at least this clearance and is $3\ell/2$ from the right edge. By Theorem~\ref{local:thm}, Cauchy's formula on the disk of radius $\ell$ gives degree-$J$ Taylor error $O(\sqrt d\,2^{-J})$ on the panel. Reproduction and the row bound give the same order for the fit. Using the derivative estimate in Section~\ref{local:induction} on the omitted ends, we obtain
\begin{align*}
 \max_k\left\|\sum_i Q_{ki}a_i-\int_0^{r_k}m^{[j]}(r)\,\dd r\right\|
 &\lesssim h\sqrt d\,(2^{-J}+2^{-P_*}),\\
 \|\mathcal I a-m^{[j]}\|_\infty
 &\lesssim \sqrt d\,2^{-J}+hd^{3/2}2^{-P_*}.
\end{align*}
Both bounds are $o(n^{-50})$. At stage $J$ the covariance bound near $x_J$ and the $2n^{-70}$ path bound add at most $O(A n^{-70})$ to the velocity error.
\end{proof}

\section{Sampling the endpoint of a short diffusion step}\label{app:transition}

The path in Appendix~\ref{app:local} follows the mean velocity. To sample the diffusion we also need the random deviation from this path. On typical accepted steps the deviation has small drift after rescaling. We clip this drift so that a bounded number of evaluations suffices to correct a Brownian endpoint proposal. We then bound the cost of clipping along the reference path.

\subsection{Subtracting the predicted path and rescaling the noise}\label{trans:coords}
Fix $I=[t,s]\subseteq[a,T]$ of length $h=s-t$ with $0<\eta\le1$ and $h/t=o(1)$. Given $Y_t=y$ and the recorded pilot, the reference follows \eqref{eq:flow}. Here $r$ denotes absolute time, so the offset in Section~\ref{sec:profile} is $r-t$. Use the fraction $u$ of accumulated variance as a clock. With $\lambda=\log(s/t)$ and $\tau^2=2\eta\lambda$, time $r=t e^{\lambda u}$ corresponds to variance $u\tau^2$ per coordinate. For a bounded measurable velocity $v$ fixed by the history, put
\[
 z_r^v=y+\int_t^r v(q)\dd q,\qquad w_v(u)=(Y_r-z_r^v)/\tau,\qquad 0\le u\le1 .
\]
Since $\dd r=\lambda r\,\dd u$, the displacement $w_v$ starts at zero and has unit diffusion coefficient and drift
\begin{equation}\label{trans:drift}
 B_u^v(w)=\frac{\lambda}{\tau}
       \big\{r[(1+\eta)m_r(x)-v(r)]-\eta x\big\},
 \qquad x=z_r^v+\tau w .
\end{equation}
Write $\wh B^v$ for \eqref{trans:drift} with $m$ replaced by $\wh m$, and let $\PiB$ project onto the ball of radius $\beta=1/(128\sqrt L)$. The pilot in Appendix~\ref{app:pilot} supplies a piecewise polynomial $v=v_{\wh m}$, so evaluating $v$ and $z^v$ requires no further calls. Algorithm~\ref{alg:main} updates $y$ to $z_s^v+\tau\xi$, where $\xi$ simulates the endpoint with drift $\PiB\wh B^v$.

\subsection{A finite rejection sampler for bounded measurable drift}\label{trans:finite}

In the parametrix expansion around Brownian motion \citep{bally,htt}, each drift evaluation pairs with the next independent Gaussian increment. The products can have either sign. We sample one correction and clip its factors to keep the proposal weight in $[1/2,3/2]$. The upper bound permits rejection sampling and the lower bound controls forward KL.

\begin{lemma}[Forward KL error of the rejection sampler]\label{trans:simulation}
Let $b_u(x)$ be jointly Borel on $[0,1]\times\R^d$ with $\|b_u(x)\|\le\beta$. Let $Q$ be the time-one law of $\dd Z_u=b_u(Z_u)\dd u+\dd W_u$ from zero. There is a sampler with output law $J_0$ using at most $k_*N_*$ evaluations of $b$ on every run, where $k_*=\lceil24L\rceil$ and $N_*=\lceil200L\rceil$. For every probability measure $P$ on $\R^d$,
\begin{equation}\label{trans:entropy}
 \KL(P\|J_0)\le 2\KL(P\|Q)+O(n^{-40}).
\end{equation}
The remainder is uniform over the drift and the dimension.
\end{lemma}

\begin{proof}
Let $\mathsf P_\ell$ denote convolution with $\N(0,\ell\I)$. For a Borel test $f$ with $|f|\le1$ and $0<v\le1$, we start from
\begin{equation}\label{trans:duhamel}
 \E f(Z_v)=\mathsf P_v f(0)+
 \int_0^v\E\big[b_u(Z_u)\cdot\nabla\mathsf P_{v-u} f(Z_u)\big]\dd u .
\end{equation}
To allow discontinuous $f$, apply It\^o's formula to $\mathsf P_{v-u}f(Z_u)$ up to $u=v-\epsilon$. Under Brownian law,
$\mathsf P_\epsilon f(W_{v-\epsilon})=\E[f(W_v)\mid\mathcal F_{v-\epsilon}]\to f(W_v)$
almost surely by martingale convergence and continuity of $W$. The bounded drift gives an equivalent path law by Girsanov, so bounded convergence applies there too. Differentiating the Gaussian density gives the integrable bound $\|\nabla\mathsf P_\ell f\|_\infty\le\ell^{-1/2}$.

More generally, for bounded Borel $g$ and $G\sim\N(0,\I)$,
\[
 b_u(x)\cdot\nabla\mathsf P_\ell g(x)
 =\ell^{-1/2}\E\big[g(x+\sqrt\ell\,G)\langle b_u(x),G\rangle\big].
\]
For fixed $u,\ell>0$ the right side is a bounded Borel test in $x$. Applying \eqref{trans:duhamel} to this test inserts an earlier drift evaluation. For $0<u_1<\dots<u_k<u_{k+1}=1$ set $\ell_i=u_{i+1}-u_i$, $G_i=(W_{u_{i+1}}-W_{u_i})/\sqrt{\ell_i}$. The order-$k$ correction to $\E f(W_1)$ is
\begin{equation}\label{trans:series}
 \int_{0<u_1<\cdots<u_k<1}
 \E\left[f(W_1)\prod_{i=1}^k
           \langle b_{u_i}(W_{u_i}),G_i\rangle\right]
 \prod_{i=1}^k\ell_i^{-1/2}\,\dd u_1\cdots\dd u_k .
\end{equation}
The Dirichlet integral gives total time weight $A_k=\pi^{k/2}/\Gamma(1+k/2)$. Extending the gap domain to $[0,1]^k$ gives $A_k\le2^k$. After $k_*$ corrections the remainder is \eqref{trans:series} at order $k_*+1$ with the diffusion law at $u_1$ and independent Brownian increments thereafter. In either case, given the path through $u_i$, the $i$th factor is centered Gaussian with standard deviation at most $\beta$. Conditioning backwards bounds the expected absolute product by $\beta^k$, justifying the integrations and bounding the remainder by $(2\beta)^{k_*+1}$.

\lead{Sampling one correction}
Choose order $k$ with probability $2^{-k}$ for $1\le k\le k_*$ and assign the remaining mass $2^{-k_*}$ to zero. For $k>0$ draw $(u_1,\ell_1,\ldots,\ell_k)\sim\operatorname{Dirichlet}(1,1/2,\ldots,1/2)$ and generate the Brownian positions in order. This time density absorbs the singular factors in \eqref{trans:series}. To offset the resulting weight $2^kA_k\le4^k$, clip each factor to $[-1/8,1/8]$ using the map $c$ and set
\[
 H=1+2^k A_k\prod_{i=1}^k c\big(\langle b_{u_i}(W_{u_i}),G_i\rangle\big).
\]
For $k=0$ draw $W_1$ directly and put $H=1$. Accept $W_1$ with probability $2H/3$. On rejection repeat independently, returning a fresh $\N(0,\I)$ draw if all $N_*$ trials fail.

For $k>0$, $|H-1|\le2^{-k}$ and the last clipped factor has mean zero given the times and path through $u_k$. Thus $\E[H\mid k]=1$ and the success probability is $2/3$ at every order. Without clipping, $\E[Hf(W_1)]$ would equal the truncated expansion. For centered Gaussian $V$ of standard deviation at most $\beta$,
$\E[|V|\ind_{\{|V|>1/8\}}]\le\beta e^{-1/(128\beta^2)}$.
Replacing one factor at a time and conditioning backwards bounds the clipping error. Including truncation and exhaustion gives
\[
 \TV(Q,J_0)\le (2\beta)^{k_*+1}
    +\sum_{k=1}^{k_*} A_k k\beta^k e^{-1/(128\beta^2)}
    +3^{-N_*}=O(n^{-80}).
\]
Here $2\beta\le1/64$, $1/(128\beta^2)=128L$ and $\min\{24\log64,200\log3\}>80$.

\lead{From total variation to forward KL}
Let $j,q$ be the densities of $J_0,Q$ relative to $\Gamma_0=\N(0,\I)$. The accepted proposal has density $\E[H\mid W_1]$, and exhaustion mixes it with $1$, so $1/2\le j\le3/2$. Write $D(b)$ for the Girsanov density on Brownian paths. By conditional Jensen,
\[
 \int q^3\dd\Gamma_0\le \E[D(b)^3]
 =\E\!\left[D(3b)\exp\left(3\int_0^1\|b_u(W_u)\|^2\dd u\right)\right]\le e^{3\beta^2}.
\]
Interpolating between $L^1$ and $L^3$ under $\Gamma_0$ gives
\[
 \chi^2(Q\|J_0)\le2\|q-j\|_2^2
 \le2\|q-j\|_1^{1/2}\|q-j\|_3^{3/2}=O(n^{-40}).
\]
For bounded measurable $g$, the entropy inequality for $P,Q$ and Cauchy--Schwarz give
\begin{align*}
 \E_P g-\log\E_{J_0}e^g
 &\le2\KL(P\|Q)+\log\frac{(\E_Q e^{g/2})^2}{\E_{J_0}e^g}\\
 &\le2\KL(P\|Q)+\log(1+\chi^2(Q\|J_0)).
\end{align*}
Taking the supremum over $g$ proves \eqref{trans:entropy}.
\end{proof}

\subsection{Separating the three sources of endpoint error}\label{trans:physical}
Let $\E_y$ denote expectation over the reference diffusion on $I$ from $y$ with the incoming history and pilot locations fixed. Define the conditional clipping cost
\begin{equation}\label{trans:residual}
 \mathcal R_I(v)=\E_y\int_0^1
       \big\|B_u^v(w_v(u))-\PiB B_u^v(w_v(u))\big\|^2\dd u .
\end{equation}
The recorded locations fix the inputs to the pilot. Replacing $\wh m$ by $m$ at these \emph{same} locations gives a velocity $v_m$ whose clipping cost we can bound. The two remaining errors come from estimating the velocity there and the drift along the true diffusion.

\begin{proposition}[Conditional KL of one endpoint]\label{trans:bound}
Let $P_I$ be the conditional law of $Y_s$ and $\wh P_I$ the implemented physical endpoint law on $I$. For every starting point and recorded pilot,
\begin{align}
 \KL(P_I\|\wh P_I)
 &\lesssim \mathcal R_I(v_m)+\frac h{\tau^2}\int_t^s\|v_m(r)-v_{\wh m}(r)\|^2\dd r
 \notag\\[-2pt]
 &\hspace{1.2em}+\frac{1}{\eta}\E_y\int_t^s r\|m_r(Y_r)-\wh m_r(Y_r)\|^2\dd r+n^{-40}.
 \label{trans:conditional}
\end{align}
\end{proposition}

\begin{proof}
For fixed $y,v$, the field $B_u^v(w)+\eta\lambda w$ is bounded. Since $\eta\lambda=o(1)$, Novikov's condition follows from
$\E\exp(c\int_0^1\|W_u\|^2\dd u)\le\int_0^1\E e^{c\|W_u\|^2}\dd u<\infty$ for $c<1/2$.
The projected fields are bounded Borel. For any two such path laws from zero, subtracting their Girsanov log densities relative to Brownian law gives
\[
 \KL(\mathbb P_{b_1}\|\mathbb P_{b_2})
 =\frac12\E_{b_1}\int_0^1\|b_1(u,Z_u)-b_2(u,Z_u)\|^2\dd u .
\]
Linear growth gives finite second moments, so the stochastic integral under $\mathbb P_{b_1}$ has mean zero.

Use $v=v_{\wh m}$ for both diffusions so that the standardized coordinates agree. Projection is nonexpansive, hence
\[
 \|B^v-\PiB\wh B^v\|\le \|B^v-\PiB B^v\|+\|B^v-\wh B^v\|.
\]
The first squared term integrates to $\mathcal R_I(v)$. For the second, put $\varepsilon_r=m_r(Y_r)-\wh m_r(Y_r)$. Since $z_r^v+\tau w_v(u)=Y_r$ and $\dd r=\lambda r\dd u$,
\begin{align*}
 \E_y\int_0^1 \|B_u^v(w_v(u))-\wh B_u^v(w_v(u))\|^2\dd u
 &=\frac{\lambda^2(1+\eta)^2}{\tau^2}\E_y\int_0^1r^2\|\varepsilon_r\|^2\dd u\\
 &=\frac{(1+\eta)^2}{2\eta}\E_y\int_t^s r\|\varepsilon_r\|^2\dd r .
\end{align*}
To compare clipping costs, evaluate both true drifts along the same physical path. Then
$B_u^v(w_v)-B_u^{v_m}(w_{v_m})=(\lambda r/\tau)(v_m(r)-v(r))$.
The distance to the projection ball is 1-Lipschitz, so
\[
 \mathcal R_I(v)
 \le 2\mathcal R_I(v_m)+\frac{2\lambda}{\tau^2}\int_t^s r\|v_m(r)-v(r)\|^2\dd r
 \le 2\mathcal R_I(v_m)+\frac{4h}{\tau^2}\int_t^s\|v_m(r)-v(r)\|^2\dd r
\]
since $\lambda r\le2h$.
Finally pass to endpoints by data processing, use Lemma~\ref{trans:simulation} with $b=\PiB\wh B^v$, and apply the common output map $w\mapsto z_s^v+\tau w$.
\end{proof}

Appendix~\ref{app:assembly} sums the two integrals in \eqref{trans:conditional} using mean square stability of the pilot and disjointness of accepted cells, respectively. It remains to control $\mathcal R_I(v_m)$.

\subsection{How a Gaussian perturbation changes the posterior mean}
The pilot perturbs its query locations (Appendix~\ref{app:pilot}), and the diffusion fluctuates around the true flow (Section~\ref{trans:clipping}). In both cases we need the change in $m_r$ under a Gaussian displacement plus a small shift. A Lipschitz bound costs a factor $\|G\|$, typically of order $\sqrt d$. For fixed $x$ and standard Gaussian $G$, $\E\|C_r(x)G\|^2=c_r(x)^2$, but along the segment to $x+\sigma_0G$ the covariance itself depends on $G$.

\begin{lemma}[Covariance and mean along a Gaussian displacement]\label{trans:direction}
Let $r\in[a,T]$, $K_I\ge1$ and $d\tau^2\le 2c_z/L$ for sufficiently small $c_z$. Suppose that $x$ has subprobability law dominated by $2p_r$ and $c_r(x)\lesssim K_I$ on this law. Given independent $G\sim\N(0,\I)$ and fixed $0\le\sigma_0\le\sqrt2\tau$, outside joint mass $O(n^{-400})$ we have, simultaneously for every $\|b\|\le\sqrt2\tau$,
\[
 c_r(x+\sigma_0G+b)\lesssim K_I,\qquad
 \|m_r(x+\sigma_0G+b)-m_r(x)\|\lesssim K_I(\sigma_0\sqrt L+\|b\|).
\]
\end{lemma}

\begin{proof}
Let $P$ be the posterior at $x$ and $S=X-m_r(x)$. At $x_\alpha=x+\alpha\sigma_0G$ the posterior tilts $P$ by $\exp(\alpha r\sigma_0 G\cdot S)$, with normalizer at least one by Jensen. For $p=1000L$, $\|S\|\le2R\sqrt d$ and $d\sigma_0^2\le4c_z/L$ give
\[
 \E_G\E_P e^{pT\sigma_0|G\cdot S|}
 \le 2\exp(2p^2T^2\sigma_0^2R^2 d)\le 2e^L
\]
for small enough $c_z$. By Markov's inequality at $2^p$, outside probability $O(n^{-400})$ all density ratios for $0\le\alpha\le1$ have $L^p(P)$ norm at most two. Fix $M\succeq0$ of unit Frobenius norm and put $F=S^\top M S\le4R^2d$. Centering at the tilted mean can only decrease the tilted expectation of this quadratic form. Thus, by \eqref{local:holder} with exponent $p$,
\[
 \tr(M C_r(x_\alpha))\le 2(4R^2d)^{1/p}(\E_P F)^{1-1/p}
 \lesssim c_r(x)^{1-1/p}\lesssim K_I .
\]
Taking the supremum over $M$ gives $c_r(x_\alpha)\lesssim K_I$.

To bound $\|C_r(x_\alpha)G\|$, we condition on $x_\alpha$ so the matrix is fixed. First work under the full law $x=rX+Z$ with $X,Z,G$ independent and $Z$ standard Gaussian. Since $x_\alpha-rX=Z+\alpha\sigma_0G$, conditional on $X,x_\alpha$ we have
\[
 G\sim\N\left(\frac{\alpha \sigma_0(x_\alpha-rX)}{1+\alpha^2 \sigma_0^2},
                      \frac{\I}{1+\alpha^2 \sigma_0^2}\right).
\]
Put $C=C_r(x_\alpha)$, $c=\|C\|_\F$ and $\bar G=\E[G\mid X,x_\alpha]$. Set the ratios below to zero when $c=0$. For $c>0$ let $\lambda_i$ be the eigenvalues of $C$ and $g_i$ independent standard normals. Conditional on $X,x_\alpha$, Minkowski's inequality gives
\[
 \left\| \frac{\|C(G-\bar G)\|^2}{c^2}\right\|_{L^{p/2}}
 \le\sum_i\frac{\lambda_i^2}{c^2}\|g_i^2\|_{L^{p/2}}\lesssim p .
\]
Since $\|C\|_{\op}\le c$ and $x_\alpha-rX\sim\N(0,(1+\alpha^2\sigma_0^2)\I)$ under the full law,
\[
 \left\|\frac{\|CG\|}{c}\right\|_{L^p}
 \lesssim \sqrt p+\sigma_0(\sqrt d+\sqrt p)\lesssim\sqrt L .
\]
Minkowski gives the same bound after integration over $\alpha\in[0,1]$. Thus the integral is $O(\sqrt L)$ outside mass at most $e^{-p}$ under the full law and $2e^{-p}$ under the original submeasure. On the covariance event, integrating $\nabla m_r=rC_r$ gives the mean estimate for $b=0$.

For every further displacement of length at most $\sqrt2\tau$, bounded support limits the posterior density ratio relative to the endpoint to $\exp(2TR\sqrt{2d}\,\tau)=O(1)$. The same centering argument controls the covariance throughout the added segment, so integrating the derivative costs $O(K_I\|b\|)$.
\end{proof}

\subsection{Bounding the cost of clipping the true drift}\label{trans:clipping}

The shift $b$ in Lemma~\ref{trans:direction} now includes both the pilot error and the accumulated drift. The latter depends on the Brownian path. To keep $b$ within the lemma's range, we stop when the drift displaces the standardized path by $1/2$.

Fix the selected levels and the potential mesh. The schedules in Appendix~\ref{app:count} have at most $n^3$ potential cells and $\tau\ge n^{-3}$ on eligible cells, as in Lemma~\ref{mesh:geom}. Let $\E_I$ integrate the reference history through the pilot with the indicators of visiting and accepting $I$. The start then has sublaw dominated by $p_t$, hence the reference path has sublaw dominated by $p_r$ at each $r\in I$. Theorem~\ref{pilot:thm} in Appendix~\ref{app:pilot} derives the hypothesis on $v_m$ using only Lemma~\ref{trans:direction} from this appendix.

\begin{proposition}[Total clipping error over accepted cells]\label{trans:clip}
In each adaptive segment take $\sqrt d L^2\le D\le d$, $\eta=D/d$ and the cell bounds $h\le\theta/\sqrt d$, $h/t\le c_z/(DL)$, with $K_I=(6+R^2)\min\{\theta/h,d\}$. Suppose $\|v_m\|_\infty\lesssim\sqrt d$ on all histories. For $x_r=\Phi_{t,r}(y)$ suppose that
\begin{equation}\label{trans:pilot}
 \sup_{r\in I} c_r(x_r)\le C_1 K_I,\qquad
 \frac h\tau \sup_{r\in I}\|v_m(r)-m_r(x_r)\|
 \le\frac{C_1 c_\theta+o(1)}{\sqrt L}
\end{equation}
outside $\E_I$-mass $O(n^{-40})$ per eligible cell, where $C_1$ is independent of $c_\theta,c_z$. For sufficiently small $c_\theta,c_z$ we have $\sum_I \E_I\mathcal R_I(v_m)\lesssim n^{-13}$.
\end{proposition}

\begin{proof}
Fix an eligible cell and extend its accepted reference submeasure by the true conditional future. Write $\mu$ for this joint submeasure and $A$ for the good histories in \eqref{trans:pilot}. With $w=w_{v_m}$ and $B=B^{v_m}$, the true path in \eqref{trans:drift} satisfies
\[
 w(u)=W_u+\int_0^u B_v(w(v))\dd v,
 \qquad \sigma=1\wedge\inf\{u:\|w(u)-W_u\|\ge1/2\},
\]
where $W$ is Brownian motion independent of the incoming history and pilot. At $r=t e^{\lambda u}$ the drift is evaluated at $Y_r$. Since $\lambda r/\tau\lesssim1/\sqrt\eta$ and $\eta\lambda/\tau=\tau/2$,
\[
 D_u:=\|B_u(w(u))\|\lesssim\sqrt{d/\eta}+\tau\|Y_r\|,
 \qquad \int D_u^4\dd\mu\lesssim n^8 .
\]
The last bound uses marginal domination by $p_r$ and $\eta^{-1}\le\sqrt d$.

\lead{Before the first exit} Fix $0<u\le1$. On $A\cap\{u\le\sigma\}$ we have
\[
 Y_r=x_r+\tau W_u+b,\qquad
 b=z_r^{v_m}-x_r+\tau(w(u)-W_u),\qquad
 \|b\|\le C\tau/\sqrt L+\tau/2\le\tau .
\]
The first term in the bound on $\|b\|$ follows by integrating \eqref{trans:pilot}. On $A$, which depends only on the history through the pilot, $x_r$ is independent of $W$. Its sublaw is dominated by $p_r$ since the flow transports $p_t$ to $p_r$. Restricting to $\{u\le\sigma\}$ could destroy independence. Apply Lemma~\ref{trans:direction} first with $G=W_u/\sqrt u$ and $\sigma_0=\tau\sqrt u$, then use uniformity in $b$ on $\{u\le\sigma\}$ (a countable dense set suffices by continuity). Thus on $A\cap\{u\le\sigma\}$,
$\|m_r(Y_r)-m_r(x_r)\|\lesssim K_I\tau\sqrt L$
outside mass $O(n^{-400})$. Also $\|Y_r\|\lesssim\sqrt d$ outside mass $O(e^{-cd})=O(n^{-400})$ by marginal domination and $L\le d^{1/4}$. Since $\lambda r\le2h$, \eqref{trans:drift} gives
\begin{align*}
 D_u
 &\le \frac{2h}{\tau}\big(C K_I\tau\sqrt L+\|v_m(r)-m_r(x_r)\|\big)
    +\frac{\tau}{2}\|r m_r(Y_r)-Y_r\|\\
 &\le\frac{C'(c_\theta+\sqrt{c_z})+o(1)}{\sqrt L}
\end{align*}
outside these exceptions, since $hK_I\le(6+R^2)c_\theta/L$ and $d\tau^2\le2c_z/L$. By \eqref{trans:pilot} and Lemma~\ref{trans:direction}, $C'$ is uniform for small $c_\theta,c_z$. Choosing $c_\theta$, then $c_z$, so $C'(c_\theta+\sqrt{c_z})<1/256$ gives $D_u<\beta$ for large $d$.

\lead{Exit probability} The exceptional set may depend on $u$. Cauchy--Schwarz at each fixed $u$ followed by Tonelli gives
\[
 \int_A\int_0^\sigma D_u^2\ind_{\{D_u>\beta\}}\dd u\,\dd\mu
 \lesssim n^4(n^{-400})^{1/2}\le n^{-40}.
\]
On $\{\sigma<1\}$,
\[
 \tfrac12\le\int_0^\sigma D_u\dd u\le\beta+\left(\int_0^\sigma D_u^2\ind_{\{D_u>\beta\}}\dd u\right)^{1/2},
 \qquad\text{so}\qquad \mu(A\cap\{\sigma<1\})=O(n^{-40}).
\]
On $A\cap\{\sigma=1\}$ the stopped integral already bounds the full clipping cost. The remaining mass contributes $O(n^4(n^{-40})^{1/2})=O(n^{-16})$ by the fourth moment bound. Summing over at most $n^3$ potential cells proves the claim.
\end{proof}

\subsection{A fixed mesh that preserves the error coefficient}\label{trans:fallback}

For Result~3 we need to preserve the leading coefficient from Section~\ref{sec:fit:new} when simulating endpoints. The factor two in \eqref{trans:entropy} is too large. On a fixed mesh we can bound both standardized drifts by $\beta$ and compare endpoint densities directly. At $\eta=1$, multiplying $Y_t$ by $t$ cancels the drift term $-Y_t/t$. In time $s=t^2$, $U_s=tY_t$ solves
\[
 \dd U_s=M_s(U_s)\dd s+\dd W_s,\qquad M_s(u)=m_{\sqrt s}(u/\sqrt s).
\]
The posterior defining $M_s(u)$ is proportional to $\exp(\langle X,u\rangle-s\|X\|^2/2)\dd\nu(X)$. Thus $\|M_s\|\le R\sqrt d$ and $\nabla M_s$ is a posterior covariance with operator norm at most $R^2d$.

For any Borel estimate $\widetilde M$ bounded in norm by $R\sqrt d$, take a step of length $h\le\beta^2/(R^2d)$ from $U_s=u$. Then $\sqrt h\,\widetilde M_{s+hv}(u+\sqrt h\,w)$ and the corresponding true drift are bounded by $\beta$ for $v\in[0,1]$. Write $P,Q$ for the laws of $(U_{s+h}-u)/\sqrt h$ under $M,\widetilde M$, respectively, and $J_0$ for the simulated law from Lemma~\ref{trans:simulation} in the same coordinates. Then
\begin{equation}\label{trans:fixed}
 \KL(P\|J_0)\le \frac12\E\left[\int_s^{s+h}
 \|M_v(U_v)-\widetilde M_v(U_v)\|^2\dd v\,\bigg|\,U_s=u\right]+O(n^{-40}).
\end{equation}
To keep the factor $1/2$, compare the endpoint densities $p,q,j$ of $P,Q,J_0$ relative to $\Gamma_0=\N(0,\I)$ in standardized coordinates. The proof of Lemma~\ref{trans:simulation} gives $j\ge1/2$, $\|q-j\|_1=O(n^{-80})$, and $\|p\|_2=O(1)$ by the Brownian likelihood moment bound for the true drift. Since $(\log_+ z)^2\le(z-1)_+$,
\[
 \KL(P\|J_0)-\KL(P\|Q)
 =\int p\log(q/j)\dd\Gamma_0\le\|p\|_2\sqrt{2\|q-j\|_1}=O(n^{-40}).
\]
Girsanov's formula and data processing now give \eqref{trans:fixed} since KL is invariant under the common rescaling. On a physical interval $[t_0,t_1]$, use $N_0=\lceil(t_1^2-t_0^2)R^2d/\beta^2\rceil$ equal steps in $s$. Each takes $O(L^2)$ evaluations. For $\widetilde M_s(u)=\widetilde m_{\sqrt s}(u/\sqrt s)$ at $s>0$, the substitution $\dd s=2t\dd t$ gives coefficient one on $t\|m_t-\widetilde m_t\|^2\dd t$.

\lead{One budget for an entire fixed segment}
Since most trials draw small orders $k$, we give the $N_0$ steps a shared allowance of
\begin{equation}\label{trans:pool}
 \left\lceil\frac{N_0\log 8+80L}{\log(6/5)}\right\rceil
 \quad\text{evaluations of }\widetilde M.
\end{equation}
Draw the order before evaluating the drift. If it exceeds the remaining allowance, end the segment with an independent Gaussian state. A small probability of exceeding the cap could still erase a rare output event. To control forward KL we show that the cap preserves at least a fraction $1-n^{-80}$ of the probability of \emph{every} output event.

Given the start, let $C$ count evaluations in one step without the shared limit, $W$ be its standardized output and $\lambda_c=\log(6/5)$. Since we place the omitted tail at zero and reject with probability $1/3$ at every order,
\[
 \E e^{\lambda_c k}\le\sum_{k\ge1}(3/5)^k=3/2,\qquad
 \E[e^{\lambda_c k}\ind_{\{\mathrm{reject}\}}]\le1/2 .
\]
The proposal law is $\Gamma_0$ at every order. Summing over rejections and including the fresh draw on exhaustion, for Borel $A$ we obtain
\[
 \E[e^{\lambda_c C}\ind_{\{W\in A\}}]\le\left(\tfrac32\sum_{j=0}^{N_*-1}2^{-j}+2^{-N_*}\right)\Gamma_0(A)
 \le4\Gamma_0(A)\le8J_0(A).
\]
This domination persists in physical coordinates. Conditional on the estimated field, composing the weighted kernels costs a factor of at most eight per step. For the total cost $C_{\rm tot}$, the allowance $B_{\rm fix}$ in \eqref{trans:pool} and any event $A$ of the uncapped output,
\[
 \Prb(A,C_{\rm tot}>B_{\rm fix})
 \le e^{-\lambda_c B_{\rm fix}}\E[e^{\lambda_c C_{\rm tot}}\ind_A]
 \le e^{-\lambda_c B_{\rm fix}}8^{N_0}\Prb(A)
 \le n^{-80}\Prb(A).
\]
The cap therefore adds at most $-\log(1-n^{-80})$ to forward KL. On $[a,T]$ the allowance is $O(dL)$, giving $O(dL^2)$ calls at $O(L)$ per mean evaluation.

\filbreak
\section{Controlling score errors at predicted locations}\label{app:pilot}

Section~\ref{trans:physical} compared endpoints given the query locations. We now bound the KL cost of generating the locations themselves. Even a small shift can move a query to a point of arbitrarily large score error. Independent perturbations would make us pay for the same shift at every node. With one Brownian path per stage, after the first node we pay only for \emph{changes} in the shift (Section~\ref{sec:local}).

\subsection{Generating the pilot and choosing what to record}\label{pilot:algorithm}
Fix an eligible adaptive cell $I=[t,s]$ with $y=Y_t$, $h=s-t$, $r_I=h/t\le c_z/(DL)$ and $\sqrt d L^2\le D\le d$. Recall $\eta=D/d$, $\tau^2=2\eta\log(s/t)$ and $K_I=(6+R^2)\min\{\theta/h,d\}$, where $\theta=c_\theta/L$.
Use the nodes $0<r_1<\dots<r_{N_{\rm p}}<h$, $N_{\rm p}=4P_*J$, and rows $Q_{ki}$ of Section~\ref{local:panels}. Brownian noise is small near zero, so we add a common Gaussian offset. At each stage draw a fresh standard Gaussian $Z_j$ and independent standard Brownian motion $W_j$ in $\R^d$. For a field $M$ set
\begin{equation}\label{pilot:rule}
 \begin{aligned}
 \mu^M_{1,k} &= y+r_k M_t(y),\\
 U_{j,k} &= \mu^M_{j,k}+\tau\big(Z_j+W_j(r_k/h)\big) &&(1\le j\le J),\\
 \mu^M_{j+1,k} &=y+\sum_i Q_{ki} M_{t+r_i}(U_{j,i}) &&(1\le j<J).
 \end{aligned}
\end{equation}
Write $\mathsf U_I^M(y)$ for the law of the array $U$. Given this array, reconstruct
\[
 v_M(t+r)=\big(\mathcal I[(M_{t+r_i}(U_{J,i}))_i]\big)(r),
 \qquad 0\le r\le h .
\]
As in Section~\ref{local:panels}, the omitted end pieces use zero for $Q_{ki}$ and the nearest panel value for $v_M$. With $M=\wh m$ this costs $1+4P_*J^2$ mean evaluations, or $O(L^4)$ score calls.

Given $y$, the reference draws $U$ with $M=m$ independently of the future diffusion. We record only $U$, since recording the Gaussian draws would reveal the centers and could make the histories mutually singular.

At stage $j$ condition on the same earlier arrays, so the fields use identical inputs. The center difference $q_i=\mu^m_{j,i}-\mu^{\wh m}_{j,i}$ equals $q(r_i)$, where $q=q^{(j)}$ is given by
\[
 q(r)=
 \begin{cases}
 r(m_t(y)-\wh m_t(y)), & j=1,\\
 \int_0^r(\mathcal I^0 e)(v)\,\dd v,\quad e_i=(m_{t+r_i}-\wh m_{t+r_i})(U_{j-1,i}), & j>1 .
 \end{cases}
\]
The first position and successive increments determine the array. Differencing cancels $Z_j$, giving conditionally independent Gaussians with respective variances $\tau^2(1+r_1/h)$ and $\tau^2(r_i-r_{i-1})/h$ per coordinate. The conditional KL from reference to sampler is
\begin{equation}\label{pilot:joint}
 \frac{h}{2\tau^2}\left(
 \frac{\|q_1\|^2}{h+r_1}+\sum_{i=2}^{N_{\rm p}}
 \frac{\|q_i-q_{i-1}\|^2}{r_i-r_{i-1}}\right)
 \le \frac h{2\tau^2}\int_0^h\|q'(r)\|^2\dd r ,
\end{equation}
by $q(0)=0$ and Cauchy--Schwarz on disjoint intervals.

\subsection{Accuracy of the reference prediction and KL cost of the queries}\label{pilot:accuracy}

Fix the mesh and levels. As in Section~\ref{trans:clipping}, $\E_I$ retains the visit and acceptance indicators under the uncapped reference. To bound clipping we need an accurate reference velocity with high probability. To bound KL we must also account for errors on the exceptional histories.

\begin{theorem}[Pilot accuracy and cost]\label{pilot:thm}
For every array, $\|v_m\|_\infty,\|v_{\wh m}\|_\infty\le3R\sqrt d$. Write $x(r)=\Phi_{t,t+r}(y)$. For each eligible cell, outside a set of $\E_I$-mass $O(n^{-40})$, we have
\begin{equation}\label{pilot:good}
 \sup_{0\le r\le h}c_{t+r}(x(r))\le C_1 K_I,\qquad
 \frac h\tau\sup_{0\le r\le h}\|v_m(t+r)-m_{t+r}(x(r))\|
 \le\frac{C_1c_\theta+o(1)}{\sqrt L}.
\end{equation}
Here $C_1=C_1(R,T)$ and the event depends only on the start and reference pilot. Averaging over histories gives
\begin{equation}\label{pilot:charges}
 \begin{aligned}
 \E_I\KL\big(\mathsf U_I^m(y)\,\|\,\mathsf U_I^{\wh m}(y)\big)
 &\lesssim L\eta^{-1}r_I G_I,\\
 \frac h{\tau^2}\E_I\int_t^s\|v_m(r)-v_{\wh m}(r)\|^2\dd r
 &\lesssim \eta^{-1}r_I G_I .
 \end{aligned}
\end{equation}
\end{theorem}

\begin{proof}
The uniform bounds follow from Lemma~\ref{local:panel} and the mean bound $R\sqrt d$. Lemma~\ref{mesh:geom} and the definition of $K_I$ give
\begin{equation}\label{pilot:scales}
 hK_I\le (6+R^2)c_\theta/L,\qquad
 \tau^2\asymp\eta h/t,\qquad d\tau^2\le2c_z/L,\qquad
 \tau\ge n^{-3}.
\end{equation}

\lead{Accuracy on the reference path}
Restrict to the starts $\GG$ of Theorem~\ref{local:thm}, losing $O(n^{-40})$ accepted mass by \eqref{local:accept}. At each stage $j$ and node $r_i$ put $x=x_j(r_i)$, $u=t+r_i$ and $\sigma_i=\tau\sqrt{1+r_i/h}$. By Theorem~\ref{local:thm}, $x$ has sublaw dominated by $2p_u$ and $c_u(x)\lesssim K_I$. Write the innovation at this node as $\sigma_i G_{j,i}$. Marginally $G_{j,i}$ is standard Gaussian and independent of the start. Lemma~\ref{trans:direction} gives, simultaneously for $\|b\|\le\tau$,
\begin{equation}\label{pilot:perturb}
 \|m_u(x+\sigma_i G_{j,i}+b)-m_u(x)\|\lesssim K_I\tau\sqrt L
\end{equation}
outside additional mass $O(n^{-400})$ per node. A union bound covers all $O(L^3)$ pairs $(j,i)$ despite the shared noise.

At the first stage $\mu^m_{1,k}=x_1(r_k)$. Suppose the stage-$j$ centers lie within $\tau$ of the exact iterates, so \eqref{pilot:perturb} applies with $b=\mu^m_{j,i}-x_j(r_i)$. By the row and quadrature bounds of Lemma~\ref{local:panel},
\begin{align*}
 \max_k\|\mu^m_{j+1,k}-x_{j+1}(r_k)\|
 &\le 3h\max_i\|m_{t+r_i}(U_{j,i})-m_{t+r_i}(x_j(r_i))\|+n^{-50}\\
 &\le C hK_I\tau\sqrt L+n^{-50}\le(C'c_\theta+o(1))\tau/\sqrt L\le\tau .
\end{align*}
For the final velocity, Lemma~\ref{local:panel} gives absolute row sums at most three and hence uniform error at most $C K_I\tau\sqrt L+O(n^{-50})$ relative to the flow velocity. Multiplying by $h/\tau$ proves \eqref{pilot:good}.

\lead{Transferring the marginal score guarantee}
For $u\in I$ put $\mathcal L_u(x)=\|\wh m_u(x)-m_u(x)\|^2$. By \eqref{grid:G}, $M_I=G_I/t^2$ is at least $n^{-16}/T$ and bounds $\E_{p_u}\mathcal L_u$ throughout the cell. We claim that every reference query satisfies
\begin{equation}\label{pilot:transfer}
 \E_I\mathcal L_{t+r_i}(U_{j,i})\lesssim M_I .
\end{equation}
For the shared initial evaluation the corresponding bound follows from domination by $p_t$.

We first remove the shift due to earlier stages, then the fresh Gaussian perturbation. For standard Gaussian $Z$, fixed $b$ and Borel $0\le f\le4R^2d$, H\"older's inequality for the Gaussian likelihood gives
\begin{equation}\label{pilot:shift}
 \E f(Z+b)\le e^{(L-1)\|b\|^2/2}(4R^2d)^{1/L}(\E f(Z))^{1-1/L}
 \le C e^{L\|b\|^2/2}\big(\E f(Z)+n^{-80}\big).
\end{equation}
For the last step, distinguish $\E f(Z)\le n^{-80}$ from $\E f(Z)>n^{-80}$.

Fix $u=t+r_i$ and $x=x_j(r_i)$. Let $F_j$ require $y\in\GG$ and \eqref{pilot:perturb} at every stage before $j$. The start and earlier arrays determine $F_j$ since subtracting the centers in \eqref{pilot:rule} recovers the earlier perturbations. Conditional on this past, $G_{j,i}$ is still standard Gaussian. On $F_j$ the shift $(\mu^m_{j,i}-x)/\sigma_i$ has norm $O(L^{-1/2})$. Apply \eqref{pilot:shift} to $f(z)=\mathcal L_u(x+\sigma_i z)$, drop the restrictions on earlier stages and use \eqref{local:dom} on $\GG$. With independent $X,Z,G$, where $Z,G$ are standard Gaussian, this gives
\[
 \E_I[\ind_{F_j}\mathcal L_u(U_{j,i})]\lesssim
 \E\mathcal L_u(uX+Z+\sigma_i G)+O(n^{-80}).
\]
Apply \eqref{pilot:shift} again, now to $Z$ conditional on $X,G$. By \eqref{pilot:scales},
\begin{align*}
 \E\mathcal L_u(uX+Z+\sigma_i G)
 &\lesssim \E_G e^{L\sigma_i^2\|G\|^2/2}
      \big(\E_{p_u}\mathcal L_u+n^{-80}\big)\\
 &\le (1-L\sigma_i^2)^{-d/2}(M_I+n^{-80})\lesssim M_I .
\end{align*}
The remaining histories contribute at most $4R^2d\,\E_I\ind_{F_j^c}=O(dn^{-40})=o(M_I)$, proving \eqref{pilot:transfer}.

\lead{Cost of one stage} For the field differences $e_i$ on any reference array, \eqref{local:square} and \eqref{pilot:transfer} give on each panel $P$
\[
 \E_I\int_P\|\mathcal I e\|^2\dd r
 \lesssim |P|\,\frac1{2J}\sum_{r_i\in P}\E_I\|e_i\|^2\lesssim |P| M_I .
\]
On the omitted ends $\mathcal I^0 e$ vanishes. For $\mathcal I e$ the nearest panel value has expected squared norm $O(M_I)$ by weighted Cauchy--Schwarz and the absolute row bound. For $j>1$, $\partial_r q^{(j)}$ uses the preceding array. For $j=1$ it uses the initial evaluation. Only the last array enters the velocity. Summing over panels within each stage gives
\[
 \max_{1\le j\le J}\E_I\int_0^h\|\partial_r q^{(j)}(r)\|^2\dd r\lesssim h M_I,\qquad
 \E_I\int_t^s\|v_m(r)-v_{\wh m}(r)\|^2\dd r\lesssim h M_I .
\]
After multiplication by $h/\tau^2$ both bounds are $O(h^2M_I/\tau^2)=O(r_I G_I/\eta)$. The chain rule sums the expected KL in \eqref{pilot:joint} over $J=O(L)$ stages. This gives the extra factor $L$ in the first line of \eqref{pilot:charges} only.
\end{proof}

\section{Bounding the number of visits on the reference path}\label{app:count}

Each split adds two visits. Geometry bounds the forced splits, but a single peak of $c_t(Y_t)$ can trigger further splits at several depths. We first bound the area under $c_t(Y_t)$ along one path. We then use the random split locations to count how often a cell can start near a peak. Counting even unvisited cells avoids conditioning on earlier votes.

\lead{Schedule} Algorithm~\ref{alg:main} uses one rate. To spend more calls where the score error can be larger, as in Section~\ref{sec:location}, we allow the rate to vary by segment. Partition $[0,\bar X]$, $\bar X=\log(T/a)$, into deterministic segments $P$ of log length $|P|\ge c/\sqrt d$ for fixed $c>0$. Traverse the corresponding physical intervals $\mathcal T_P$ of length $\ell_P$ in increasing time, passing the state from one to the next. For each segment choose in advance either
\begin{itemize}[nosep]
\item the adaptive rule in Section~\ref{mesh:geometry} with $\sqrt d L^2\le D_P\le d$, $\eta_P=D_P/d$, $\zeta_P=c_z/(D_PL)$ and $\lceil\ell_P\sqrt d/\theta\rceil$ equal roots, or
\item the fixed steps of Section~\ref{trans:fallback} with $D_P=d$ and $\eta_P=1$.
\end{itemize}
Forced splits depend on log length. Physical length enters when a gradient bound cancels the factor $1/t$ in the noise variance rate (Section~\ref{count:transfer}). Set
\begin{equation}\label{count:rates}
 D_*=\max\left\{\sqrt d L^2,\ \sum_P\ell_P D_P,\ L^{-1}\sum_P|P|D_P\right\}.
\end{equation}
For Algorithm~\ref{alg:main}, there is one segment with $\ell_P=T-a$ and $|P|=\log(T/a)=O(L)$. Thus $D_*\asymp D$, and choosing $C_{\rm v}$ large enough covers the visit bound below. The reference starts at $Y_a\sim p_a$ and solves
\begin{equation}\label{count:sde}
 \dd Y_t=\left[m_t(Y_t)+\frac{\eta(t)}t\nabla\log p_t(Y_t)\right]\dd t
         +\sqrt{2\eta(t)/t}\,\dd W_t,\qquad \eta(t)=\eta_P\quad(x(t)\in P).
\end{equation}
Boundary values of $\eta$ do not affect the law. By Sections~\ref{mesh:marginals} and~\ref{mesh:geometry}, $Y_t\sim p_t$ throughout, and we may draw the path independently of the potential mesh and reveal it at accepted endpoints.

\begin{theorem}[Reference visits under a deterministic schedule]\label{count:thm}
The uncapped reference makes at most $C_0 D_* L^2$ adaptive visits except with probability $O(n^{-30})$. The number of fixed steps is deterministically $O(D_*L)$.
\end{theorem}

Since $\bar X=O(L)$ and $\sum_P\ell_P\le T$, there are $O(\sqrt d L)$ segments and adaptive roots. Each root has width at least $\min\{\theta/(2\sqrt d),ca/\sqrt d\}$ by $\ell_P\ge a|P|$. As in Lemma~\ref{mesh:geom}, the minimum cell width is $\gtrsim n^{-3/2}L^{-2}$, the depth is $O(L)$ and there are at most $n^3$ potential cells. Truncating each branch at its first eligible cell leaves just the forced splits, with nonroot leaves of log length at least $\zeta_P/6$. Each fixed segment has length at most $2T\ell_P$ in squared time. Thus Section~\ref{trans:fallback} and \eqref{count:rates} give
\[
 \#\{\text{forced splits}\}\le 6\sum_P |P|D_PL/c_z=O(D_*L^2),\qquad
 \#\{\text{fixed steps}\}\lesssim\sum_{P\ {\rm fixed}}(1+dL\ell_P)=O(D_*L).
\]

For the hidden sign in Section~\ref{sec:profile} with $R=1$, the peak of $\E c_t(Y_t)$ has height of order $d$ and area only of order $\sqrt d$. Indeed, at $u=t\sqrt d$ the sufficient statistic has density $\varphi(s)e^{-u^2/2}\cosh(us)$ and the posterior sign variance is $\sech^2(us)$. Thus $\E c_t(Y_t)=d e^{-u^2/2}\E[\sech(uG)]$ for $G\sim\N(0,1)$ with density $\varphi$. To count splits triggered by votes, we need a bound along a single path for an arbitrary prior.

\subsection{Accumulating covariance along the deterministic flow}\label{count:potential}

Markov's inequality applied to the mean bound from \eqref{eq:energy} would cost a factor $n^{30}$. For higher moments, start with the deterministic flow $\dot\xi_t=m_t(\xi_t)$, $\xi_a\sim p_a$. Its endpoint determines the trajectory, so with $\Dt=\partial_t+m_t\cdot\nabla$ we can define
\[
 U(a,y)=0,\qquad \Dt U=c_t,\qquad
 U(t,\xi_t)=\int_a^t c_r(\xi_r)\,\dd r .
\]
Both $\xi_t$ and $Y_t$ have law $p_t$, so $U(t,\xi_t)$ and $U(t,Y_t)$ agree in law. The latter still integrates along the deterministic trajectory ending at $Y_t$. Section~\ref{count:transfer} uses $\nabla U$ to compare it with the integral along the diffusion.

Since $c_t\le\tr C_t\le R^2d$, we have $0\le U\le TR^2d$. For a point mass $c_t=U=0$, so assume $\nu$ has at least two support points. Every posterior is equivalent to $\nu$, hence $c_t>0$. Smoothness of the mixture and flow now gives local smoothness of $U$.

To estimate how the integral varies with its endpoint, suppress $(t,y)$ and write $\E_y$ for posterior expectation. Put $S=X-m$ and $F=S^\top C S/c$. Then $0\le F\le4R^2 d$ and $\E_y F=\tr(C^2)/c=c$. Differentiating the posterior in direction $v$ gives
\[
 \partial_v C=t\E_y[SS^\top(v\cdot S)],\qquad
 \partial_v c=t\E_y[F(v\cdot S)] .
\]
For $G=\nabla U$, differentiation of $\Dt U=c$ gives $\Dt G=\nabla c-t C G$. Thus
\begin{align*}
 \Dt\|G\|^2
 &=2t\E_y[F(G\cdot S)]-2tG^\top C G\\
 &\le t\E_y F^2-tG^\top C G
 \le 4R^2tdc-tG^\top C G .
\end{align*}
Integration from $a$ and the bound $\|C\|_{\op}\le c$ give, along every characteristic,
\begin{equation}\label{count:grad}
 \|G\|^2\le 4R^2td\,U,\qquad
 \int_a^T G^\top C G\,\frac{\dd t}{t}
 \le 4R^2d\int_a^T Uc\,\dd t=2R^2d\,U(T,\xi_T)^2 .
\end{equation}

Weighting \eqref{eq:energy} will introduce a cross term involving $Cm$. To control it, let $\mathcal L_t=\Delta+\nabla\log p_t\cdot\nabla$ and write $Z=y-tX$ under the posterior. Then
\begin{equation}\label{count:material}
 \Dt m=t C m+\E_y[S(X\cdot Z)]=-\mathcal L_t m/t .
\end{equation}
The first equality follows by differentiating the posterior in $t$ and using $\nabla m=tC$. For the second, Section~\ref{mesh:marginals} gives
\[
 p_t\Dt m_i=-\sum_j\partial_j(p_t C_{ij})
           =-t^{-1}\nabla\cdot(p_t\nabla m_i).
\]
The first identity in \eqref{count:material} and Young's inequality give
\[
 \Dt\|m\|^2=2t m^\top C m+2\E_y[(m\cdot S)(X\cdot Z)]
 \ge t m^\top C m-\E_y[(X\cdot Z)^2]/t .
\]

\subsection{A tail bound for the accumulated covariance at the endpoint}\label{count:moment}

To control the upper tail we give more weight to paths on which $U$ is already large. Write $\E_{\rm f}$ for expectation over the flow, $\ell=\log(T/a)=O(L)$, and for an even integer $k\in[L,L+2]$ set
\[
 f=1+U/\sqrt d,\qquad \omega=f^k,\qquad M_k=\E_{\rm f} f_T^k ,
\]
where the subscript $T$ denotes evaluation at $(T,\xi_T)$. Since $\Dt f=c/\sqrt d$,
\[
 \int_a^T\sqrt\omega\,c\,\dd t=\sqrt d\,\frac{f_T^{1+k/2}-1}{1+k/2}.
\]
By Cauchy--Schwarz with $\int_a^T\dd t/t=\ell$, it suffices to bound the integral of $t\omega c^2$ in expectation.

As in \eqref{eq:energy}, differentiate along the flow and integrate by parts in space. By \eqref{count:material} and $\nabla m=tC$,
\begin{align*}
 \frac{\dd}{\dd t}\E_{\rm f}[\omega\|m\|^2]
 &=\E_{\rm f}[(\Dt\omega)\|m\|^2]-\frac2t\sum_i\int\omega m_i\mathcal L_t m_i\,p_t\\
 &=\E_{\rm f}[(\Dt\omega)\|m\|^2]+2t\E_{\rm f}[\omega c^2]+2\E_{\rm f}[\nabla\omega^\top C m].
\end{align*}
Spatial cutoffs, Gaussian tails and \eqref{count:grad} justify integration by parts. For the cross term we use Cauchy--Schwarz in the quadratic form of $C$. Monotonicity of $f$ and \eqref{count:grad} give
\[
 \int_a^T\frac{\nabla\omega^\top C\nabla\omega}{t\omega}\,\dd t
 \le \frac{k^2}{d} f_T^{k-2}\int_a^T G^\top C G\,\frac{\dd t}{t}
 \le 2R^2 k^2 d\,\omega_T .
\]
For the other factor, multiply the lower bound on $\Dt\|m\|^2$ by $\omega$. Since $\Dt\omega\ge0$ and $\xi_t\sim p_t$,
\begin{equation}\label{count:weighted}
 \E_{\rm f}\int_a^T t\omega\,m^\top C m\,\dd t
 \le R^2d M_k+\int_a^T\E[\omega(t,tX+Z)(X\cdot Z)^2]\,\frac{\dd t}t
 \lesssim dL^3M_k .
\end{equation}
Indeed, at fixed $t$ let $x=\omega(t,tX+Z)$ and $y=(X\cdot Z)^2/(4R^2d)$. Then $\log x\le k\log(1+TR^2\sqrt d)=O(L^2)$, $\E x\le M_k$ and $\E[e^y\mid X]\le\sqrt2$, so $\E[xy]\le\E[x\log x+e^y]\lesssim L^2 M_k$.

Combining these bounds by Cauchy--Schwarz,
\begin{align*}
 \int_a^T\E_{\rm f}|\nabla\omega^\top C m|\,\dd t
 &\le
 \left(\E_{\rm f}\int_a^T\frac{\nabla\omega^\top C\nabla\omega}{t\omega}\,\dd t\right)^{1/2}
 \left(\E_{\rm f}\int_a^T t\omega\,m^\top C m\,\dd t\right)^{1/2}\\
 &\lesssim k d L^{3/2} M_k .
\end{align*}
Integrate the weighted identity using $\Dt\omega\ge0$ and $\|m\|^2\le R^2d$, then apply Cauchy--Schwarz to $\int_a^T\sqrt\omega\,c\,\dd t$. This gives
\begin{align*}
 \int_a^T t\,\E_{\rm f}[\omega c^2]\,\dd t
 &\lesssim d(1+kL^{3/2}) M_k,\\
 \E_{\rm f} f_T^{k+2}
 &\lesssim 1+\frac{\ell(k+2)^2}{d}\int_a^T t\,\E_{\rm f}[\omega c^2]\,\dd t
 \lesssim L(k+2)^2(1+kL^{3/2})M_k .
\end{align*}
Since $k\asymp L$ and $M_k\le\|f_T\|_{k+2}^k$, we obtain $\|f_T\|_{k+2}^2\lesssim L^{11/2}$. Both processes end with law $p_T$, so Markov's inequality gives
\begin{equation}\label{count:endpoint}
 \Prb\{U(T,Y_T)>\sqrt d L^3\}
 \le (C_2 L^{-1/4})^{k+2}=O(n^{-32}).
\end{equation}

\subsection{Transferring the bound to the integral along the diffusion}\label{count:transfer}

Equation~\eqref{count:endpoint} controls the integral along the flow ending at $Y_T$. We need the integral along $Y_t$ itself. Averaging the forward and backward It\^o formulas cancels the second derivatives, leaving the material derivative along the random path.

We apply this argument to $V=\sqrt{1+U}$ so that the factor $U$ in \eqref{count:grad} drops out of the martingale bound. Indeed,
\[
 \|\nabla V\|^2\le R^2td,\qquad \Dt V=c/(2V)\ge0.
\]
On a segment with $\eta=\eta_P$, the forward generator of \eqref{count:sde} is $A_t=m_t\cdot\nabla+(\eta/t)\mathcal L_t$. The reverse generator at the original time $t$ is
\begin{equation}\label{count:reverse}
 \bar A_t=-m_t\cdot\nabla+(\eta/t)\mathcal L_t.
\end{equation}
Indeed, take $a<t<s\le T$ in one segment and smooth compactly supported $\varphi,u$. As in Section~\ref{mesh:marginals}, $b_t(y)=\E[\varphi(Y_s)\mid Y_t=y]$ solves $\partial_t b_t=-A_t b_t$, so
\[
 \frac{\dd}{\dd t}\E[u(Y_t)\varphi(Y_s)]
 =\int p_t\big[A_t(u b_t)-u A_t b_t\big]
 =-\int p_t b_t\,\bar A_t u .
\]
The last equality uses $\int p_t\nabla u\cdot\nabla b_t=-\int p_t b_t\mathcal L_t u$. Integrating from $r$ to $s$ and varying $\varphi$ gives an identity conditional on $Y_s$. By the Markov property it extends to the entire future,
\[
 \E\left[u(Y_r)-u(Y_s)-\int_r^s\bar A_tu(Y_t)\,\dd t
           \,\middle|\,\sigma(Y_v:s\le v\le T)\right]=0 .
\]
Continuity of $Y$ and boundedness of $\bar A_tu$ extend the identity to the segment endpoints. Successive conditioning gives \eqref{count:reverse} across segments.

Applying the identity to $u^2$ gives reverse quadratic variation rate $(2\eta/t)\|\nabla u\|^2$. Taking coordinate functions with smooth cutoffs shows that the reversed path is a continuous semimartingale up to exit from each compact ball. With this localization, the two It\^o formulas for the same increment of $V$ on $[a,r]$ have drift integrands $\Dt V\pm(\eta(t)/t)\mathcal L_t V$. Averaging gives, for $a\le r\le T$,
\[
 V(r,Y_r)-1=I_r+\tfrac12\big(M^+_{r-a}-M^-_{T-a}+M^-_{T-r}\big),
 \qquad I_r=\int_a^r\frac{c_t(Y_t)}{2V(t,Y_t)}\,\dd t .
\]
Here $M^+,M^-$ are continuous martingales starting at zero in their respective filtrations. Each has total bracket bounded by
\[
 \int_a^T\frac{2\eta(t)}t\|\nabla V(t,Y_t)\|^2\dd t
 \le 2R^2 d\int_a^T\eta(t)\dd t\le2R^2 D_* .
\]
Continuity on $[a,T]$ removes the localization, and bounded brackets ensure square integrability. The exponential martingale inequality and \eqref{count:endpoint} give, except with probability $O(n^{-32})$,
\[
 \sup |M^\pm|\lesssim\sqrt{D_* L},\qquad
 V(T,Y_T)\le1+d^{1/4}L^{3/2}\lesssim\sqrt{D_* L}.
\]
At $r=T$ the increment identity bounds $I_T$. Substituting $I_r\le I_T$ back into that identity gives
\[
 I_T+\sup_r V(r,Y_r)\lesssim\sqrt{D_* L},\qquad
 \int_a^T c_t(Y_t)\,\dd t\le 2 I_T\sup_r V(r,Y_r)\lesssim D_* L .
\]
Consequently
\begin{equation}\label{count:path}
 \Prb\left\{\int_a^T c_t(Y_t)\,\dd t>C_3 D_* L\right\}=O(n^{-32}).
\end{equation}

\subsection{Random split locations turn the path integral into a visit bound}\label{count:splits}

\begin{proof}[Proof of Theorem~\ref{count:thm}]
First fix the potential mesh and give every possible test fresh directions and coins, even on unvisited cells. Each start $Y_t$ still has law $p_t$. By Lemma~\ref{mesh:test} and a union bound over at most $n^3$ cells, except with probability $O(n^{-97})$ every split triggered by a vote at $r$ on a cell of width $h$ satisfies
\begin{equation}\label{count:criterion}
 h c_r(Y_r)\ge\theta/25 .
\end{equation}

For the count we reverse the conditioning. Fix only the path, so the mesh retains its original law. Count all potential cells satisfying \eqref{count:criterion} before intersecting with the vote event. Let $m_*=O(L)$ bound the depth plus one deterministically. Each root start occurs at most $m_*$ times, for $O(\sqrt d L^2)$ occurrences in all. Every other left endpoint is a split point $Z_J$ of some parent $J$. It starts the right child of $J$ and persists only along a chain of left children, so it accounts for at most
\[
 H_J=\sum_{j=0}^{m_*-1}
 \one\{(2/3)^j |J|c_{Z_J}(Y_{Z_J})\ge\theta/25\}
\]
occurrences satisfying \eqref{count:criterion}, with $|J|$ denoting physical length.

Reveal potential splits in breadth-first order, padding with zeros to $n^3$ trials. Given earlier splits, $J$ is determined and $Z_J$ has conditional density at most $3/|J|$. Thus the conditional mean $\mu_J$ of $H_J$ satisfies
\[
 \mu_J\le\sum_{j=0}^{m_*-1}\int_J \frac{3}{|J|}
  \one\{|J|\ge (3/2)^j\theta/(25c_r(Y_r))\}\,\dd r ,
\]
with infinite threshold at zero covariance. Summing over parent depths first saves a factor of $L$. For almost every $r$, the parents containing $r$ form a chain. At fixed $j$, the qualifying reciprocal lengths increase by at least a factor of $3/2$ per generation, so their sum is at most three times the last term. On every realized tree,
\begin{align*}
 \sum_J\mu_J
 &\le 3\sum_{j\ge0}\int_a^T
 \sum_{\substack{J\ni r\\ |J|^{-1}\le 25(2/3)^jc_r(Y_r)/\theta}}\frac{1}{|J|}\,\dd r\\
 &\le \frac{225}{\theta}\sum_{j\ge0}(2/3)^j\int_a^T c_r(Y_r)\,\dd r .
\end{align*}
By \eqref{count:path} the sum is $O(D_*L^2)$ except on a set of paths of probability $O(n^{-32})$. Applying $e^x\le1+(e-1)x$ to $x=H_J/m_*\in[0,1]$ and conditioning successively gives
\[
 \E\left[\exp\left\{\frac1{m_*}\sum_J(H_J-(e-1)\mu_J)\right\}\ \middle|\ (Y_t)_{a\le t\le T}\right]\le1 .
\]
Thus $\sum_J H_J\le(e-1)\sum_J\mu_J+32m_*L$ except with conditional probability at most $n^{-32}$. A union bound with the vote and path estimates gives $O(D_*L^2)$ splits in total, including forced splits. Each adds two visits to the root count.
\end{proof}

\section{From the error of each query to the total sampling cost}\label{app:assembly}

\subsection{One comparison for any schedule}\label{assembly:budget}

The visit bound in Appendix~\ref{app:count} controls the query count. To control the KL error we add the costs of the tests, predictions and endpoint corrections from Appendices~\ref{app:mesh}, \ref{app:pilot} and~\ref{app:transition}. A step can use scores from a neighboring block where the sampling rate differs. We charge each block once at the largest multiplier among steps that can reach it.

Under the schedule of Appendix~\ref{app:count}, start from an independently generated law $S_a$ and use one set of representatives from Section~\ref{grid:sample} across all adaptive segments. On the fixed segments, with physical union $\mathcal T_f$, use any Borel estimate $\widetilde m$ bounded by $R\sqrt d$ and costing $O(L)$ queries per evaluation. Draw its randomness jointly with the representatives, independently of the mesh and initial state.

An adaptive segment $P$ reaches a block $\mathcal B$ if the block can occur in \eqref{grid:G} for an eligible cell of $P$, including rotated images for tested cells. We include boundary contacts and consider all possible subdivisions. The weights
\[
 \lambda_{\mathcal B}=\max_{P\text{ reaching }\mathcal B}\frac{dL^2}{D_P}
 \qquad (\max\varnothing=0)
\]
are therefore deterministic. By \eqref{grid:W}, only oracle errors within a block enter its expected error bound.

\begin{lemma}[One path with several query rates]\label{assembly:schedule}
After initialization the sampler has a deterministic cap $O(D_*L^6)$. If the entire schedule is one fixed segment, the cap drops to $O(dL^2)$. The output law $S$ satisfies
\begin{align}
 \KL(\pi\|S)\le {}& \KL(p_a\|S_a)
 +\E\int_{\mathcal T_f} t\,\E_{p_t}\|m_t-\widetilde m_t\|^2\dd t\notag\\
 &+C\sum_{\mathcal B}\lambda_{\mathcal B}\E W_{\mathcal B}+O(n^{-12}).
 \label{assembly:charge}
\end{align}
The outer expectations average over the draws used to reconstruct the fields. Only the adaptive estimates enter the sum over blocks.
\end{lemma}

\begin{proof}
Apply the KL chain rule from the uncapped reference to the uncapped sampler, averaging conditional costs under the reference. Record the common reconstruction and potential mesh draws, initial state, split decisions, pilot locations and physical endpoints. Each process uses its own fields at the recorded locations. Integrate out test directions, pilot noise and rejection trials. Given the start of an accepted step, the reference reveals the next endpoint of \eqref{count:sde} independently of the pilot. These transitions are Borel kernels on histories of bounded length, padded with fixed symbols as needed.

The common draws contribute zero and the initial state contributes $\KL(p_a\|S_a)$. For fixed steps, $\dd(t^2)/2=t\,\dd t$ in \eqref{trans:fixed} gives the integral in \eqref{assembly:charge} up to the simulation remainder.

\lead{Split decision and prediction} Keep the visit indicator for tests and both visit and acceptance indicators for predictions. We include the final velocity error of \eqref{trans:conditional} here. The last column multiplies $W_{\mathcal B}$ up to constants. Take its maximum over segments reaching the block.
\[
\begin{array}{lll}
\text{Source}&\text{Charge on }I\subset\mathcal T_P&\text{Block coefficient}\\ \hline
\text{Split decision, Lemma~\ref{mesh:kl}}& dL^3 r_I^2 G_I^{\rm rot} & dL^3\zeta_P\\
\text{Prediction locations, Theorem~\ref{pilot:thm}}& L\eta_P^{-1} r_I G_I & L^2/\eta_P\\
\text{Final velocity, Theorem~\ref{pilot:thm}}& \eta_P^{-1} r_I G_I & L/\eta_P
\end{array}
\]
The factor $L$ in the middle row counts the stages in \eqref{pilot:charges}. Both prediction rows cost a further $O(L)$ for depth. For tests the extra $r_I$ gives a geometric sum along each rotated chain (Lemma~\ref{grid:packing}).

\lead{Endpoint correction} Fix the reconstruction and mesh. Write $g(r,y)=r\|m_r(y)-\wh m_r(y)\|^2$ and let $A_I$ be the event that the reference visits and accepts cell $I$. Given the starting state, the future path is independent of $A_I$ and the pilot. We can therefore evaluate the remaining drift integrals in \eqref{trans:conditional} on the same path. On each adaptive segment $P$,
\[
 \sum_{I\subseteq\mathcal T_P}\E\left[\one_{A_I}\int_I g(r,Y_r)\,\dd r\right]
 =\E\int_{\mathcal T_P}g(r,Y_r)\,\dd r
 =\int_{\mathcal T_P}\E_{p_r}g(r,Y_r)\,\dd r .
\]
The accepted cells partition the segment on each path, and the reference path is independent of the mesh and reconstruction. By \eqref{grid:energy}, each block thus contributes at most $C W_{\mathcal B}$ times the largest $\eta_P^{-1}=d/D_P$ among adaptive segments meeting it.

The segments have disjoint interiors and share the rotation map. Since
\[
 dL^3\zeta_P=c_z\frac{dL^2}{D_P},\qquad
 \frac{L}{\eta_P}\le\frac{L^2}{\eta_P}=\frac{dL^2}{D_P},
\]
each coefficient is at most $C\lambda_{\mathcal B}$. The total clipping cost is $O(n^{-13})$ by Proposition~\ref{trans:clip} and \eqref{trans:conditional}. The simulation remainder is smaller since there are at most $n^3$ cells and $O(D_*L)$ fixed steps. Averaging proves \eqref{assembly:charge} before capping.

\lead{Enforcing the cap} Reserve each visit's full cost in advance so that stopping depends only on the recorded history. Allow
\[
 q_{\rm vis}=M_g\left(2N_v+1+4P_*J^2+k_*N_*\right)=O(L^4)
\]
score calls per adaptive visit for the two means per direction, initial prediction, $J$ rounds of $4P_*J$ nodes and rejection trials (Lemma~\ref{trans:simulation}). With $\lceil C_0D_*L^2\rceil$ visits and $O(D_*L)$ fixed steps at $O(L^3)$ calls each, the total is $O(D_*L^6)$. We use the shared allowance \eqref{trans:pool} only when the entire schedule is one fixed segment. It costs $O(dL)$ drift evaluations and adds $O(n^{-80})$ to KL. Otherwise fixed steps use their individual limits, so only adaptive visits can exhaust the budget.

For the remaining case of adaptive visits, why does a tail bound under the reference suffice? From each uncapped run keep the overrun flag and, on success, the terminal state. Write $P_0,Q_0$ for the laws of this record under the reference and sampler. By data processing, $\KL(P_0\|Q_0)$ is bounded by the uncapped history cost above.

On overrun the reference draws from its conditional terminal law $p_{\rm over}$, preserving its marginal $p_T$. The sampler draws independently from $\Gamma_2=\N(0,2\I)$. This gives exactly its capped law before rescaling, since the two versions agree until the first unaffordable reservation. Writing $p$ for the reference overrun probability, the chain rule and data processing give
\[
 \KL(\pi\|S)\le\KL(P_0\|Q_0)+p\,\KL(p_{\rm over}\|\Gamma_2).
\]
Theorem~\ref{count:thm} gives $p=O(n^{-30})$. For $p>0$, completing the square in each Gaussian component gives
\[
 \frac{\dd p_{\rm over}}{\dd\Gamma_2}\le\frac1p\frac{\dd p_T}{\dd\Gamma_2}
 \le\frac{2^{d/2}}{p}\exp(T^2R^2d/2).
\]
Consequently,
\[
 p\,\KL(p_{\rm over}\|\Gamma_2)\le
 p\left(\log(1/p)+\tfrac d2\log 2+\tfrac12 T^2R^2d\right)=O(n^{-29}),
\]
with zero additional cost for $p=0$.
\end{proof}

\subsection{Choosing between the adaptive and fixed meshes}\label{assembly:single}

\begin{proof}[Proof of Theorem~\ref{thm:upper}]
Start from $S_a=\N(0,\I)$ and use the same fit $\wh m$ on either mesh. By Lemma~\ref{assembly:schedule}, the fixed mesh costs $O(dL^2)$ calls and, for $D=BL^2\le d$, Algorithm~\ref{alg:main} costs $O(DL^6)=O(BL^8)$. Choose the smaller cap. If $D>d$, the fixed mesh suffices since $dL^2<BL^4$. The adaptive weights satisfy $\lambda_{\mathcal B}\le d/B$, and \eqref{grid:energy} bounds the fixed integral in \eqref{assembly:charge} by $C\E W_{\rm fit}$. Since $d/B\ge1$, convexity and \eqref{grid:W} give
\begin{align*}
 \KL(\pi\|S)
 &\le \KL(p_a\|S_a)+C(d/B)\E W_{\rm fit}+O(n^{-12})\\
 &\le \frac{a^2R^2d}{2}+C'(d/B)\En^2+O(n^{-12})\\
 &\le \delta^2/4+C'(d/B)\En^2,
\end{align*}
where $a^2R^2d/2=R^2\delta^2/(8L^2)$ and $\delta=d/n$. This proves \eqref{eq:trade} with $O(\sqrt d\,L^{3/2})$ interior levels per run.
\end{proof}

\filbreak
\section{Lower bounds and proof of Theorem~\ref{thm:main}}\label{app:books}

Section~\ref{sec:search} kept the draws of the random lists that met a single grid budget. Here we construct a smooth field for every draw, with an error bound at every variance. This lets us use the same tests for arbitrary grids, for queries at any variance and for the interval budgets of Result~2. We call each list a codebook. Moving its transition forces visits to different levels \citep{xp}. Mixing sizes forces more calls even at the right levels.

\begin{theorem}[Cost on the product reference]\label{books:theorem}
Let $R>2\gamma>0$ be fixed and put $r_0=R/3$. For $X$ uniform on $\{-1,1\}^d$ and independent $Z\sim\N(0,\I)$, let
\[
 Q=\law(r_0X+\gamma Z).
\]
Fix $A,A'>0$, $d^{-A'}\le\delta\le 1/10$ and $d^{-A}\le E\le\delta$. Consider a sampler whose output law $S$ satisfies $\HH(\pi,S)\le\delta$ uniformly under $\En\le E$, with $\HH$ as in Corollary~\ref{cor:stability}. Allow any deterministic grid of $K\ge2$ variances with $v_1=\gamma^2$ and $1<v_{k+1}/v_k\le2$. Both the queries and the sum defining $\En^2$ use $2\le k<K$ under interior access and $1\le k\le K$ under full access. Set $\Delta_k=v_{k+1}-v_k$, extending the last ratio once for full access.

Run the sampler with promise $E$ on the exact scores of $r_0X+\sqrt v Z$ at each available total variance $v$. Write $\E_Q$ for expectation on this run. Let $N$ count the calls and $M$ the distinct levels. For sufficiently large $d$,
\begin{equation}\label{books:bounds}
 \E_Q N\gtrsim_A \sqrt{d/\log d}+dE^2/\delta^2,
 \qquad
 \E_Q N\le d^2\quad\Longrightarrow\quad \E_Q M\gtrsim_A\sqrt{d/\log d}.
\end{equation}
In particular, these bounds hold for $\KL(\pi\|S)\le\delta^2$. If only $\TV(\pi,S)\le\delta$ is required, the same bounds hold with $dE^2/\delta$ in place of $dE^2/\delta^2$.

The same bounds, with $E$ replaced by $\eps$ and $d^{-A}\le\eps\le\delta$, hold with access to every added noise level $\sigma>0$ under the promise
\begin{equation}\label{books:uniform}
 \sup_{\sigma>0}\sigma\|s_{\gamma^2+\sigma^2}-\nabla\log q_{\gamma^2+\sigma^2}\|_{L^2(q_{\gamma^2+\sigma^2})}\le\eps .
\end{equation}
Here $q_v=\nu*\N(0,v\I)$ for the given latent law $\nu$, and $s_v$ denotes the supplied field at total variance $v$. In both models the hard fields can be chosen jointly smooth in position and variance, with spatial Lipschitz constant at most $1/v+5R^2d/v^2$. At each level the field is the score of a smooth positive density. These densities need not be smoothings of a single law.
\end{theorem}

\subsection{One test for both costs}\label{books:event}
We assign mass $\alpha_i$ to codebooks with transitions in $I_i$. An output must detect the change with probability of order $\sum_i\alpha_i$. How often can a query do so if we spend $u_i$ to mask the change in $I_i$?

\begin{lemma}[A common reference]\label{books:common}
Fix $d\le p\le d^{O(1)}$ and take $d$ sufficiently large. For a sufficiently large constant $C$, take disjoint intervals $I_i\subset[0,1]$ of widths $h_i\ge C\sqrt{(\log p)/d}$, masses $\alpha_i>0$ with $\alpha=\sum_i\alpha_i\le1/2$, and allowances $u_i\ge0$. Write
\[
      U_i=\kappa d h_i u_i/\alpha_i^2,\qquad
      \rho(v)=\frac{\gamma^2}{\gamma^2+v}
\]
for a sufficiently small constant $\kappa>0$. There is a random alternative $P_{\Ccal}$ in the same model as $Q$, a test set $A_{\Ccal}$ and a field with the regularity of Theorem~\ref{books:theorem} such that, for every realization,
\[
 P_{\Ccal}(A_{\Ccal})\ge (1-o(1))\alpha,\qquad
 z(x)\le p^{-2}\rho(v)+\sum_i (u_i/h_i)\1_{I_i}(x),\qquad v=\gamma^2e^{2x}.
\]
Here $z(x)=v e_v^2$ with $e_v$ the $L^2$ score error under the alternative. Over the draw of $\Ccal$, each fixed $y$ belongs to $A_{\Ccal}$ with probability at most $p^{-40}$. For each fixed query $(v,y)$, $v>0$, the probability over $\Ccal$ of a reply different from the exact reference reply is at most
\[
   C' p^{-40}+\sum_i\1_{I_i}(x)\min\{1,C'/U_i\},
\]
with the minimum set to one when $U_i=0$.
\end{lemma}
For $u_i=0$ the first query in $I_i$ may reveal the change. For large $U_i$ even a query there is unlikely to help. We first derive both bounds from the lemma. Sections~\ref{books:plant}--\ref{books:smooth} construct the alternative and its oracle.

\paragraph{What a successful sample must reveal.}
Use the same random tape, independent of $\Ccal$, for the reference and the alternative. Let $Y_Q,Y_{\Ccal}$ be the outputs, $S_{\Ccal}$ the law of $Y_{\Ccal}$ given $\Ccal$, and $\mathcal D$ the event that a reply differs. The outputs agree off $\mathcal D$, and $Y_Q$ is independent of $\Ccal$. Hence
\[
 \Prob(\mathcal D)
 \ge \Prob\{Y_{\Ccal}\in A_{\Ccal}\}-\Prob\{Y_Q\in A_{\Ccal}\}
 \ge \E_{\Ccal} S_{\Ccal}(A_{\Ccal})-p^{-40}.
\]
Apply the reverse triangle inequality to the square roots of the densities on $A_{\Ccal}$, using $\HH\le\sqrt{\KL}$ for KL loss. For TV use the definition directly.
\[
 \begin{aligned}
 \sqrt{S_{\Ccal}(A_{\Ccal})}&\ge\sqrt{P_{\Ccal}(A_{\Ccal})}-\delta
 \ge (1-o(1))\sqrt\alpha-\delta &&\text{(Hellinger or KL)},\\
 S_{\Ccal}(A_{\Ccal})&\ge P_{\Ccal}(A_{\Ccal})-\delta
 \ge (1-o(1))\alpha-\delta &&\text{(TV)}.
 \end{aligned}
\]
Choose $\alpha=9\delta^2$ in the first case and $\alpha=4\delta$ in the second. In both cases $\Prob(\mathcal D)\gtrsim\alpha$ for $p\ge d/\delta$. The same conclusion holds for $\alpha=1/2$ under either loss.

\paragraph{Counting visits, including repeated calls.}\label{books:levels}
Conditioning on past agreement could bias the codebooks. Fix the tape and run the sampler to completion on the reference scores. Its queries are independent of $\Ccal$ and agree with those on the alternative through the first differing reply. Let $N(I)$ count reference calls in $I$. A union bound on this fixed sequence, averaged over the tape, gives
\begin{equation}\label{books:union}
 \Prob(\mathcal D)\le C'p^{-40}\E_Q N+
 \sum_i\min\{1,C'/U_i\}\E_Q N(I_i).
\end{equation}
For distinct levels we count each visited interval once. Suppose the promise allows $p^{-2}\rho(v)$ alone. Pack $\asymp\sqrt{d/\log p}$ disjoint intervals of minimum width and apply the lemma to each $I$ separately with mass $1/2$ and zero allowance. Disagreement requires a visit to $I$ or a differing reply outside it, so
\begin{equation}\label{books:window}
 1\lesssim \Prob_Q\{N(I)>0\}+p^{-40}\E_Q N .
\end{equation}
For $\E_QN\le d^2$ the second term is $o(1)$. Since the public information is the same for every test, summing under the common reference law gives
\[
 \E_Q M\ge\sum_I\Prob_Q\{N(I)>0\}\gtrsim\sqrt{d/\log p}.
\]

\subsection{Proof of Theorem~\ref{books:theorem}}\label{books:cost}
Use the zero-allowance tests for distinct levels. To count calls take $I=[0,1]$, $u=E^2/(4e^2)$ and $\alpha$ as above for the given loss. For both tests set $p=d/E\ge d/\delta$, so $\log p=O_A(\log d)$. For $v\ge\gamma^2$,
\begin{equation}\label{books:oracle}
 v e_v^2=z(x)\le p^{-2}\rho(v)+u\1_{[0,1]}(x)
 \le \frac{\gamma^2 E^2}{2v},
\end{equation}
since $v\le e^2\gamma^2$ on $[0,1]$. This implies $\sigma e_{\gamma^2+\sigma^2}\le E$ for all $\sigma>0$, proving admissibility in \eqref{books:uniform} with $E=\eps$. On any allowed grid the ratio bound, including the extended last ratio, gives
\[
 \sum_k\Delta_k e_{v_k}^2
 \le \frac{\gamma^2 E^2}{2}\sum_k \frac{\Delta_k}{v_k^2}
 =\frac{\gamma^2 E^2}{2}\sum_k\frac{v_{k+1}}{v_k}
      (v_k^{-1}-v_{k+1}^{-1})
 \le\frac{\gamma^2 E^2}{v_1}=E^2 .
\]
Assume $\E_QN\le d^2$, since otherwise the call bound is immediate. Equation~\eqref{books:window} then gives the level bound. For the single interval, $1/U=\alpha^2/(\kappa d u)$, so \eqref{books:union} on the same run gives
\[
 \alpha\lesssim\Prob(\mathcal D)
 \lesssim p^{-40}\E_QN +\frac{\alpha^2}{dE^2}\E_QN .
\]
The first term is $o(\alpha)$, so $\E_QN\gtrsim dE^2/\alpha$. Combining with $M\le N$ proves both claims. \hfill$\square$

\subsection{Placing a detectable change in the target distribution}\label{books:plant}

To prove Lemma~\ref{books:common}, we construct the test at the target noise level, then mask the planted words in the oracle replies. Finally we enforce the error budget at every variance for every draw of the lists.

Each of the $N$ words in a list contributes its likelihood ratio divided by $N$ to the density ratio. The transition occurs where the generating word's typical log likelihood ratio crosses $\log N$.

Write $L_p=\log p$. Throughout this construction, $q_v$ denotes the reference density of $Y=r_0 X+\sqrt v G$ for uniform signs $X$ and independent $G\sim\N(0,\I)$. Write $f_{w,v}$ for the density given $X=w$. Put
\[
 Z_w=f_{w,v}/q_v,\qquad \ell_w=\log Z_w,\qquad
 \mathcal I(x)=d^{-1}\E\ell_X(Y),\qquad s=r_0/\sqrt v,\quad v=v(x).
\]
Given any $X$, $\ell_X(Y)$ is a sum of $d$ independent copies of $\ell=s^2+sG_1-\log\cosh(s^2+sG_1)$. Since $\ell\le\log 2$ and $\E e^{-\ell}=1$, we have $\E e^{|\ell|}\le3$ uniformly in $v$. Taylor expansion gives $\E e^{\theta(\ell-\E\ell)}\le e^{C\theta^2}$ for $|\theta|\le1/2$. Thus even conditionally on $X$, Chernoff's bound gives
\begin{equation}\label{eq:info-tail}
 \Prob_{\rm joint}\big\{|\ell_X(Y)-d\mathcal I(x)|>t\big\}
 \le 2\exp\{-c\min(t^2/d,t)\}.
\end{equation}
The slope of $\mathcal I$ converts these fluctuations to a width in $x$. Put $A=s^2+sG_1$ and let $\mu_1=\tanh(r_0Y_1/v)$ be the posterior mean of one sign. Symmetry and conditioning give
$\E\tanh A=\E[X_1\mu_1]=\E\mu_1^2=\E\tanh^2 A$.
Since $\dd s/\dd x=-s$, Gaussian integration by parts yields
\[
 \begin{aligned}
 -\mathcal I'(x)&=\E[(2s^2+sG_1)(1-\tanh A)]\\
 &=2s^2\E[1-\tanh A]-s^2\E\sech^2 A
 =s^2\E\sech^2 A>0 .
 \end{aligned}
\]
As a KL divergence per sign, $\mathcal I$ is nonnegative on $\R$. Strict decrease gives $\mathcal I>0$, so both $\mathcal I$ and $-\mathcal I'$ have positive minima on $[0,1]$.

\paragraph{Choosing the codebook sizes.}
For each $I_i$ take the sizes $N_j=2^j$ with $\xi_j$ in its middle third, where $\log N_j=d\mathcal I(\xi_j)$. The slope bounds give $\asymp dh_i$ sizes. If $u_i=0$, keep only one since the first query in $I_i$ may already reveal the change. Write $m_i$ for the number retained. All $N_j$ are distinct and at least $e^{cd}$.

Draw the words $X_l$ independently and uniformly from the sign cube. Write $\Ccal$ for the collection and $j(l)$ for the list containing slot $l$. Split $\alpha_i$ evenly among its lists and each list's mass evenly among its slots. Keeping mass $1-\alpha$ on the uniform prior gives the alternative density $q_vD$, where
\[
 a_j=\alpha_i/m_i\quad(\xi_j\in I_i),\qquad
 b_l=a_{j(l)}/N_{j(l)},\qquad D=1-\alpha+\sum_l b_l Z_{X_l}.
\]

At the target level $x=0$, set $N_{\max}=\max_j N_j$ and
\[
 A_{\Ccal}=\{y:\max_l\ell_{X_l}(y)>\ell_*\},\qquad
 \ell_*=\tfrac12(d\mathcal I(0)+\log N_{\max}).
\]
Since each transition is at least $h_{\min}/3$ from zero, where $h_{\min}=\min_i h_i$, the slope bound gives $d\mathcal I(0)-\ell_*=\ell_*-\log N_{\max}\ge cdh_{\min}$. By \eqref{eq:info-tail} each planted component passes with probability $1-o(1)$ for every $\Ccal$. Conversely, $\E_{\Ccal} Z_{X_l}(y)=1$ at each fixed $y$, so
\[
 \Prob_{\Ccal}(y\in A_{\Ccal})\le e^{-\ell_*}\sum_j N_j
 \le 2N_{\max}e^{-\ell_*}\le 2e^{-cdh_{\min}}\le p^{-40}.
\]

\subsection{Making the oracle agree with the reference at a fixed query}

Canceling $\nabla\log D$ exactly can be costly where one word dominates. As in Section~\ref{sec:search}, cap each word's contribution before computing the correction. Write $B$ for the capped ratio $D_c$. Different intervals can have different budgets, so we allow a separate cutoff for each list.

Put $R_j(w)=Z_w(y)/N_j$ and $\zeta_l=R_{j(l)}(X_l)$. Truncate $\zeta_l$ smoothly at a list-specific cutoff $t_j\in[1,T_p]$, where $T_p=p^{40}$ makes the exception probability negligible. Use $A_t(r)=\int_0^r\chi(z/t)\dd z$ with $\chi$ smooth, nonincreasing, one through $1$, zero from $2$ onwards and $|\chi'|\le2$. For the reference posterior given $Y=y$ write $\mu=\E_* X$. Set
\[
 \begin{aligned}
 B&=1-\alpha+\sum_l a_{j(l)}A_{t_{j(l)}}(\zeta_l),&
 G_B&=\int q_vD\,\frac{\norm V^2}{B^2}\dd y,\\
 V&=\sum_l a_{j(l)}\zeta_l\chi(\zeta_l/t_{j(l)})(X_l-\mu).
 \end{aligned}
\]
Reply with $\nabla\log(q_vD/B)$. The true score is $\nabla\log(q_vD)$, so $\nabla B=(r_0/v)V$ gives normalized squared error $s^2G_B$. When every $\zeta_l\le t_{j(l)}$, $B$ agrees with $D$ in value and gradient and the reply equals the reference score.

At fixed $(v,y)$, Markov's inequality gives $1/t$ per list. To avoid paying for every list, express all the probabilities using the same uniform word $X$ and sum the geometric series.
\begin{equation}\label{eq:code-disagree}
 \begin{aligned}
 \Prob_{\Ccal}\{\max_l\zeta_l>t\}
 &\le\sum_j N_j\Prob_X\{Z_X(y)>tN_j\}\\
 &=\E_X\sum_{j:N_j<Z_X(y)/t}N_j
 \le 2\E_X Z_X(y)/t=2/t .
 \end{aligned}
\end{equation}

Far from transitions take every cutoff equal to $T_p$, giving $B_\infty$, and put $\tau=1/T_p$. Near a transition in $I_i$ with $u_i>0$ we have $m_i\asymp dh_i$, so Lemma~\ref{lem:double} suggests balancing
\[
 d(\alpha_i/m_i)^2t\asymp u_i/h_i
 \qquad\Longrightarrow\qquad t\asymp dh_i u_i/\alpha_i^2.
\]
This gives $U_i$ in Lemma~\ref{books:common}. For $U_i\ge1$ form $B_i$ by lowering the cutoffs for lists in $I_i$ to $\min(U_i,T_p)$. For $U_i<1$ take $B_i=1$ and $V=0$, so we return the true alternative score and $G_{B_i}=0$.

\begin{lemma}[Cost of matching the reference replies]\label{lem:code-moments}
Call a codebook distant from $x$ if $|x-\xi_j|\ge h_{\min}/12$.
If all codebooks are distant, $\E_{\Ccal}G_{B_\infty}\lesssim d\tau$.
For $x\in I_i$,
$\E_{\Ccal}G_{B_i}\lesssim\kappa u_i/h_i+d\tau$.
For each fixed $x$ and either choice of potential,
$\operatorname{Var}_{\Ccal}G_B\le e^{-\Omega(d)}$.
\end{lemma}

\begin{proof}
The case $B_i=1$ is immediate. Otherwise write $V=\sum_l V_l$ by slot. At fixed $y$, the $V_l$ are independent, but $D/B^2$ depends on them all. For $M_j=\E_*[R_j(X)\1_{\{R_j(X)\le2t_j\}}]$ we claim
\begin{equation}\label{eq:code-tilt}
 \E_{\Ccal}\!\left[D\frac{\norm V^2}{B^2}\right]
 \lesssim \norm{\E_{\Ccal}V}^2+d\sum_j a_j^2 M_j .
\end{equation}
Tilting the uniform law by $Z_X(y)=N_jR_j(X)$ gives the posterior. Thus $N_j\E_X[R_j(X)^2\1_{\{R_j(X)\le2t_j\}}]=M_j$ and
\[
 \E_{\Ccal}\norm V^2-\norm{\E_{\Ccal}V}^2
 \le\sum_l\E_{\Ccal}\norm{V_l}^2\le 4d\sum_j a_j^2 M_j.
\]
Only slots with vanishing derivative can make $D/B$ large. Indeed, $A_t(r)\ge r/2$ for $r\le2t$, so
\[
 D\le2B+\sum_l b_l Z_{X_l}\1_{\{\zeta_l>2t_{j(l)}\}} .
\]
On the $l$th tail event $V_l=0$. Replace $V$ by $V-V_l$ there before dropping the indicator. Now $Z_{X_l}$ is independent of the remaining sum and has mean one. With $B\ge1/2$ this gives
\[
 \begin{aligned}
 \E_{\Ccal}\!\left[D\frac{\norm V^2}{B^2}\right]
 &\le 4\E_{\Ccal}\norm V^2+4\sum_l b_l\,\E_{\Ccal}\!\left[Z_{X_l}\norm{V-V_l}^2\right]\\
 &=4\E_{\Ccal}\norm V^2+4\sum_l b_l\,\E_{\Ccal}\norm{V-V_l}^2\\
 &\lesssim \E_{\Ccal}\norm V^2+\sum_l\E_{\Ccal}\norm{V_l}^2 ,
 \end{aligned}
\]
where the last step uses $\sum_l b_l=\alpha\le1$. This proves \eqref{eq:code-tilt}.

\paragraph{Distant codebooks.}
For a distant list, moving $h_{\min}/12$ from $\xi_j$ toward $x$ stays in $[0,1]$. The slope bound there and monotonicity beyond give $|d\mathcal I(x)-\log N_j|\gtrsim dh_{\min}$. Since $\log R_j(X)=\ell_X-\log N_j$ and $\log(2T_p)=o(dh_{\min})$, \eqref{eq:info-tail} gives
\[
 \begin{aligned}
 \Prob_{\rm joint}(R_j(X)>\tau)&\le\tau^4 &&\text{if }x>\xi_j,\\
 \Prob_{\rm joint}(R_j(X)\le2T_p)&\le\tau^4 &&\text{if }x<\xi_j.
 \end{aligned}
\]
Indeed, $2e^{-c' dh_{\min}^2}\le p^{-160}$ for large $C$. Thus $\int q_v M_j\dd y\le\tau+2T_p\tau^4\lesssim\tau$. Centering under the posterior gives
\[
 \sum_{l:j(l)=j}\E_{\Ccal} V_l
 =a_j\E_*[(X-\mu)\{\chi(R_j(X)/t_j)-\1_{\{x>\xi_j\}}\}].
\]
The braces vanish off the corresponding tail. Jensen's inequality bounds the integrated squared norm by $4a_j^2d\tau^4$. Since $\sum_j a_j\le1$, the triangle inequality in $L^2(q_v)$ bounds the total contribution of distant lists to the integral on the right of \eqref{eq:code-tilt} by $O(d\tau)$.

\paragraph{Codebooks in $I_i$.}
For $x\in I_i$ all lists in other intervals are distant. Suppose $U_i\ge1$ and put $a=\alpha_i/m_i$, $t=\min(U_i,T_p)$. Doubling gives
\[
 \sum_{j:\xi_j\in I_i} M_j
 \le\E_*\sum_{N_j\ge Z_X(y)/(2t)}\frac{Z_X(y)}{N_j}\le 4t .
\]
As in Lemma~\ref{lem:double}, the local mean is $a\Cov_*(X,g(\ell_X))$ with $g(z)=\sum_{j:\xi_j\in I_i}\chi(e^z/(N_jt))$. At most one summand has nonzero derivative at any point, so $g$ is $4$-Lipschitz. Cauchy--Schwarz in each unit direction gives
\[
 \norm{\Cov_*(X,g(\ell_X))}^2
 \le\|\Cov_*(X)\|_{\op}\Var_*g(\ell_X)
 \le16\Var_*\ell_X\le16d ,
\]
using the product posterior. Combining the local and distant estimates in \eqref{eq:code-tilt}, with $m_i\asymp dh_i$ and $1\le t\le U_i$, yields
\[
 \E_{\Ccal}G_{B_i}\lesssim a^2d(1+t)+d\tau
 \lesssim\frac{\alpha_i^2 U_i}{dh_i^2}+d\tau
 =\kappa u_i/h_i+d\tau .
\]

\paragraph{Concentration.}
The slot masses satisfy $S_2=\sum_l b_l^2=\sum_j a_j^2/N_j\le e^{-cd}$. Use superscript $(l)$ for replacement of $X_l$ in list $j$ by an independent copy. To bound the effect on the other components, put $w_l=A_{t_j}(\zeta_l)$ and $W_l=\int q_v(D-b_lZ_{X_l})w_l\dd y$. We claim
\[
 |G_B-G_B^{(l)}|\lesssim d\big[b_l+a_j(W_l+W_l^{(l)})\big].
\]
Indeed $rA_t'(r)\le A_t(r)$ implies $\norm V\le2\sqrt d B$. On this convex region with $B\ge1/2$, the derivatives of $\norm V^2/B^2$ in $V$ and $B$ have norms $O(\sqrt d)$ and $O(d)$, respectively. Since
\[
 \max\left\{\frac{\norm{V-V^{(l)}}}{2\sqrt d},\,|B-B^{(l)}|\right\}
 \le a_j(w_l+w_l^{(l)}),
\]
integrating against the unchanged density gives the $W_l$ terms. Each removed term costs at most $4db_l$.

Given $X_l$, the integrals $\int f_{X_k,v}w_l\dd y$ for $k\ne l$ are independent, lie in $[0,2t_j]$ and have mean $\bar w_l=\int q_vw_l\dd y\le1/N_j$ since $w_l\le Z_{X_l}/N_j$. Their second moments are at most $2t_j\bar w_l$. Hence
\[
 \E[W_l^2\mid X_l]\le (1-b_l)^2\bar w_l^2+2t_j\bar w_l S_2
 \le N_j^{-2}+2t_jS_2/N_j .
\]
Summing over the $N_j$ slots of each list in the Efron--Stein inequality gives
\[
 \begin{aligned}
 \operatorname{Var}_{\Ccal}G_B
 &\le\tfrac12\sum_l\E(G_B-G_B^{(l)})^2\\
 &\lesssim d^2\left[S_2+\sum_j a_j^2N_j\big(N_j^{-2}+2t_jS_2/N_j\big)\right]
 \lesssim d^2S_2\Big(1+\sum_j a_j^2t_j\Big)=e^{-\Omega(d)},
 \end{aligned}
\]
since $t_j\le T_p$ is at most polynomial in $d$.
\end{proof}

\subsection{One admissible oracle at every variance}\label{books:smooth}

The average cost in Lemma~\ref{lem:code-moments} sufficed on the public grid in Section~\ref{sec:search}. Here we scale down the correction at each variance where it costs too much. Since \eqref{books:union} counts queries on the reference run, we only need to show that scaling is rare at each fixed variance.

To interpolate between $B_\infty$ and $B_i$, take smooth $\phi_i,\psi_i$ valued in $[0,1]$. Let $\phi_i$ equal one on the middle half of $I_i$ with support in the middle three fifths, and $\psi_i$ equal one on that support and vanish outside the interior of $I_i$. Put
\[
 W=\Big(1-\sum_i\phi_i\Big)\log B_\infty+\sum_i\phi_i\log B_i,
 \qquad b_x=p^{-2}\rho(v)+\sum_i(u_i/h_i)\psi_i(x).
\]
Wherever $B_\infty$ has positive weight, $x$ is at least $h_i/12$ from the middle third of each $I_i$, so every list is distant.

Let $F=v\int q_vD\norm{\nabla_y W}^2\dd y$ be the cost of the full correction. Use the field $\nabla_y\log(q_vD e^{-\lambda W})$ with $\lambda=\chi(2F/b_x)$. This multiplier is constant in $y$, equals one for $F\le b_x/2$ and vanishes for $F\ge b_x$, so the normalized squared error is $\lambda^2F\le b_x$. By convexity,
\[
 F\le s^2\Big[\Big(1-\sum_i\phi_i\Big)G_{B_\infty}
                           +\sum_i\phi_iG_{B_i}\Big].
\]
Fix $s^2\le13L_p$. At most two weights are positive. By Chebyshev's inequality and Lemma~\ref{lem:code-moments}, each active $G_B$ is at most its mean plus $p^{-4}$ except with probability $e^{-\Omega(d)}$. Uniformly in this range,
\[
 \frac{s^2(d\tau+p^{-4})}{p^{-2}\rho(v)}
 =\big(s^2+(r_0/\gamma)^2\big)(dp^{-38}+p^{-2})=o(1).
\]
Where $\phi_i>0$ we also have $s^2=O(1)$ and $\psi_i=1$. Choosing $\kappa$ small in Lemma~\ref{lem:code-moments} therefore gives $F\le b_x/2$ and $\lambda=1$ off the exceptional event.

\paragraph{Very small variances.}
For $s^2\ge12L_p$, the observation almost determines every sign. Let $m$ be the alternative posterior sign mean. By symmetry $\mu$ has identical risk at every sign vector and minimizes average risk under the uniform prior. Hence returning the reference score costs
\[
 \begin{aligned}
 s^2\E_{\rm alt}\norm{m-\mu}^2
 &\le s^2\E_{\rm alt}\norm{X-\mu}^2
 =s^2\E_{\rm joint}\norm{X-\mu}^2\\
 &\le s^2\E_{\rm joint}\norm{X-\operatorname{sign}(Y)}^2
 \le 4ds^2e^{-s^2/2}\le p^{-2}/2\le p^{-2}\rho(v).
 \end{aligned}
\]
The sign error per coordinate is at most $e^{-s^2/2}$ and $\rho(v)\ge1/2$ for large $d$. Blend smoothly into the reference score over $12L_p\le s^2\le13L_p$ and use it alone thereafter. Convexity preserves the bound.

\paragraph{Regularity of the replies.}
On compact variance intervals, $Z_w\le2^d$, $B\ge1/2$ and Gaussian tails justify differentiation under the integral for $F$, so the field is jointly smooth. Before blending, $W\ge-\log 2$ gives $q_vD e^{-\lambda W}\le 2q_vD$. By H\"older its weighted geometric mean with $q_v$ is integrable. Normalizing at each level preserves the score.

For $\nabla_{\!*}=(v/r_0)\nabla_y$ we have $\norm{\nabla_{\!*}\log R_j(w)}\le2\sqrt d$ and $\norm{\nabla_{\!*}^2\log R_j(w)}_{\rm op}\le1$. Since $A_t''$ vanishes off $[t,2t]$, where $|A_t''|\le2/t$ and $A_t\ge t$, we have $|r^2A_t''|\le8A_t$. With $rA_t'\le A_t$, the chain rule gives
\[
 \begin{aligned}
 \norm{\nabla_{\!*}^2 B}_{\rm op}&\le\big[8(4d)+(4d+1)\big]B=(36d+1)B,\\
 \norm{\nabla_{\!*}^2\log B}_{\rm op}
 &\le\frac{\norm{\nabla_{\!*}^2 B}_{\rm op}}{B}
 +\frac{\norm{\nabla_{\!*} B}^2}{B^2}\le36d+1+4d\le41d .
 \end{aligned}
\]
The Hessian of $\log(q_vD)$ is $-I_d/v$ plus $(r_0/v)^2$ times a posterior covariance of signs with operator norm at most $d$. The spatial Lipschitz constant is therefore at most $1/v+42(r_0/v)^2d\le 1/v+5R^2d/v^2$.

\paragraph{What a query can reveal.}
For $s^2>13L_p$ the reply equals the reference score. Otherwise $\lambda=1$ except with probability $e^{-\Omega(d)}$. When $\lambda=1$ and all active potentials agree with $D$ in value and gradient, the reply still equals the reference score after blending. By \eqref{eq:code-disagree} the probability of exceeding $T_p$ is at most $2/T_p$. For $\phi_i(x)>0$ a reduced cutoff adds at most $2/U_i$ if $1\le U_i<T_p$. Use the trivial bound for $U_i<1$. Thus at every fixed $(v,y)$,
\begin{equation}\label{eq:code-reply}
 \Prob_{\Ccal}\{\scor_v(y)\ne\nabla\log q_v(y)\}
 \le C'p^{-40}+\sum_i\1_{I_i}(x)\min\{1,C'/U_i\}.
\end{equation}
Here the minimum is one when $U_i=0$. This completes the proof of
Lemma~\ref{books:common}. \hfill$\square$

\subsection{Matching the bounds for Theorem~\ref{thm:main}}\label{assembly:main}

\begin{proof}
Take $2Cc_E^2\le1$ with $C$ from Theorem~\ref{thm:upper}. Then $B=\max\{\sqrt d,2Cd(E/\delta)^2\}\le d$ and \eqref{eq:trade} gives $\KL(\pi\|S)\le3\delta^2/4$. Conversely, the geometric grid satisfies the adjacent ratio condition in Theorem~\ref{books:theorem}. Since $\HH^2\le\KL$, that theorem gives both expected lower bounds on the same exact input. A cap dominates the expected count.

The same bounds hold for Hellinger distance and for access and error budgets restricted to interior levels. The sampler uses only interior levels, and the hard fields satisfy the full promise.
\end{proof}

\subsection{Why the multiplier cannot be smaller (Corollary~\ref{cor:stability})}\label{assembly:stability}

\lead{Identifiability}
Take point masses at $\pm\mu u$ for a unit vector $u$, where $\mu=\gamma\min\{E,1\}/\sqrt2$. At each variance $v$ supply the score of $\N(0,v\I)$. These inputs have the same replies and $e_k=\mu/v_k$. For either target, adjacent variance ratios at most two imply
\[
 \En^2=\mu^2\sum_k\Delta_k/v_k^2
 \le 2\mu^2\sum_k(1/v_k-1/v_{k+1})
 \le 2\mu^2/\gamma^2\le E^2 .
\]
The TV separation of the two targets is $2\Phi_{\rm G}(\mu/\gamma)-1\ge 0.4\min\{E,1\}$, with $\Phi_{\rm G}$ the standard normal cdf. The inequality follows from concavity on the positive half-line and the value at $E=1$. By the triangle inequality and $\TV\le\HH\le\sqrt{\KL}$, on one of the two inputs the common output has squared Hellinger distance at least $0.04\min\{E^2,1\}$. In particular $E\le5\delta$ is necessary for uniform success at $\delta\le0.1$. Theorem~\ref{thm:upper} gives sufficiency for $E\le c_E\delta$.

\begin{proof}[Proof of Corollary~\ref{cor:stability}]
The pair with $E=10\delta\le1$ gives $M\ge0.04-1/400$. If $M\ge d$ the claim follows. Otherwise set $F=\max\{1,M\}$ and $E=\delta/(2\sqrt F)$ so that $ME^2\le\delta^2/4$. Then $E\ge d^{-A'-1}$ for large $d$. The asserted guarantee yields $\HH^2(\pi,S)\le\delta^2/2$ for all fields with $\En\le E$. Theorem~\ref{books:theorem} gives $q\gtrsim_{A'}d/F$. Since $F\lesssim M$, the result follows.
\end{proof}

\section{How many queries must each interval receive?}\label{app:lower}

In Section~\ref{sec:location} the sampler knew either one interval or just its width. More generally it may know several candidate intervals and how much error each can carry. On the exact input of Appendix~\ref{app:books}, the same distribution of queries must suffice for every allowed allocation of error. We derive the cheapest way to meet this constraint. Appendix~\ref{app:upper} implements it.

\subsection{The query complexity of an error profile}\label{sec:profiles}

Let $I_1,\ldots,I_J\subset[0,1]$ be public disjoint intervals of widths $h_i\ge C\ellstar$. The sampler knows a nonempty family $\U$ of profiles, each assigning extra allowances $u_i\ge0$ to $I_i$ with $\sum_i u_i\le c_0\delta^2$ for sufficiently small $c_0$. The actual profile is hidden. For one unknown location, for instance, $\U=\{E^2\mathbf e_i:1\le i\le J\}$. On the grid we require, for some $u\in\U$,
\[
 W\big((\textstyle\bigcup_i I_i)^c\big)
      +\sum_i (W(I_i)-u_i)_+\le b .
\]
With access to every variance the corresponding promise is $z(x)\le n^{-2}+\sum_i (u_i/h_i)\1_{I_i}(x)$ for all $x$.

\begin{theorem}[Several possible error profiles]\label{thm:profile}
In either model the minimax number of calls is
\[
 \wt\Theta\!\left(\sqrt d+\frac{d}{\delta^2}\Phi(\U)\right),
\]
where the quantity controlling the extra calls is
\[
 \Phi(\U)=\max_{u\in\hull(\U)}
        \left(\sum_i\sqrt{h_i u_i}\right)^2 .
\]
Here $\hull(\U)$ is the closed convex hull of $\U$.
\end{theorem}

\paragraph{The common allocation.}
Ignoring the baseline and logarithms, rate $B_i$ on $I_i$ costs $h_iB_i$ calls and contributes $du_i/B_i$ to the error bound. A single allocation must work for all $u\in\U$. With $y_i=\delta^2 B_i/d$, we claim
\begin{equation}\label{eq:prof-allocation}
 \inf_{y_i>0}\left\{\sum_i h_i y_i \ \bigg|\
            \sup_{u\in\U}\sum_i\frac{u_i}{y_i}\le 1\right\}
       =\Phi(\U).
\end{equation}
For fixed $y$ the constraint extends by linearity and continuity to the closed convex hull. Write $F(u)=\sum_i\sqrt{h_i u_i}$. For every $u$ in this hull and feasible $y$, Cauchy--Schwarz gives
\[
 F(u)^2
 \le\left(\sum_i h_i y_i\right)\left(\sum_i u_i/y_i\right)\le\sum_i h_i y_i .
\]
Let $u^*$ maximize $F$ on the compact hull. Omit identically zero coordinates. If any remaining $u_i^*$ vanished, mixing in a profile positive there with weight $s$ would gain order $\sqrt s$ at a loss of only $O(s)$ elsewhere. Thus every retained $u_i^*>0$. At the maximum the derivative toward any $u$ in the hull is nonpositive,
\[
 0\ge 2\langle\nabla F(u^*),u-u^*\rangle
   =\sum_i\sqrt{h_i/u_i^*}\,u_i-F(u^*).
\]
Thus $y_i^*=F(u^*)\sqrt{u_i^*/h_i}$ is feasible on the retained coordinates and costs $F(u^*)^2$. For omitted coordinates take $y_i\downarrow0$ in \eqref{eq:prof-allocation} and set $y_i^*=0$ below. This also covers the all-zero family.

\subsection{One query requirement for every possible profile}

Even if the sampler searches adaptively, its queries on the reference input have the same law for every $u$. Let $N$ count all calls and $N(I_i)$ those in $I_i$. Assume $\E_Q N\le d^2$, since $\Phi(\U)\le\sup_{u\in\U}\sum_i u_i$. We show that $\nu_i=1+\E_Q N(I_i)$ satisfy
\begin{equation}\label{eq:constraint}
  \sum_i\frac{h_i u_i}{\nu_i}\lesssim\frac{\delta^2}{d}
  \qquad\text{for every }u\in\U .
\end{equation}
With $B_i=\nu_i/h_i$ this is the constraint in \eqref{eq:prof-allocation} up to constants. Adding one keeps every rate positive, even for an interval the sampler never visits. We use \emph{expected} counts so we can choose the masses in Lemma~\ref{books:common} before the sampler draws its random tape. Using the realized counts could violate the independence required by \eqref{books:union}.

\subsection{Choosing the masses and counting the queries}

Apply Lemma~\ref{books:common} with $p=n$. The floor $n^{-2}\rho(v)$ fits both promises since $rK n^{-2}=o(b)$. The zero-allowance tests in \eqref{books:window} therefore give $\E_Q N\gtrsim\sqrt{d/L}$ for every $\U$.

For profile $u$, use allowances $u_i$ with access to all variances and $u_i/4$ on the grid. The extra grid error on $I_i$ is at most $r(1+h_i/\Delta)u_i/(4h_i)\le u_i$ since $r/\Delta\to2$ and $\Delta=o(h_i)$ uniformly. The factor four affects only the constant in \eqref{eq:constraint}.

Suppose $S_u=\sum_i h_i u_i/\nu_i>0$, since \eqref{eq:constraint} holds trivially otherwise. Split $\alpha=9\delta^2$ among intervals with $u_i>0$. Their contribution to \eqref{books:union} is $O(\sum_{i:u_i>0}\nu_i\alpha_i^2/(d h_i u_i))$. Cauchy--Schwarz gives the split minimizing this upper bound,
\[
 \alpha^2\le S_u\sum_{i:u_i>0}\frac{\nu_i\alpha_i^2}{h_i u_i},
 \qquad\text{with equality for}\quad
 \alpha_i=\frac{\alpha h_i u_i}{\nu_i S_u}.
\]
For equal $h_i u_i$ this places more mass where the sampler makes fewer calls in expectation. With the masses fixed, draw the codebooks independently of the reference queries as required by \eqref{books:union}. By Section~\ref{books:event},
\[
 \delta^2\lesssim\Prob(\mathcal D)
 \lesssim d^2n^{-40}+\sum_{i:u_i>0}\frac{\nu_i\alpha_i^2}{d h_i u_i}
 =d^2n^{-40}+\frac{\alpha^2}{d S_u}.
\]
Since $d^2n^{-40}=o(\delta^2)$, we get $S_u\lesssim\delta^2/d$ as claimed in \eqref{eq:constraint}. With just one positive $u_i$, keeping $\E_Q N(I_i)$ in place of $\nu_i$ in the union bound gives $\E_Q N(I_i)\gtrsim d h_i u_i/\delta^2$ directly.

In either model, \eqref{eq:constraint} makes $y_i=C_*\delta^2\nu_i/(d h_i)$ feasible for large enough $C_*$. By \eqref{eq:prof-allocation} and disjointness,
\[
 \Phi(\U)\le\sum_i h_i y_i
 =\frac{C_*\delta^2}{d}\sum_i\nu_i
 \le\frac{C_*\delta^2}{d}(J+\E_Q N)
 \lesssim\frac{\delta^2}{d}\E_Q N,
\]
where $J\le 1/(C\ellstar)=O(\E_Q N)$ by the baseline bound. Thus $\E_Q N\gtrsim\sqrt{d/L}+d\Phi(\U)/\delta^2$.

\newpage
\section{How to spend more calls on selected intervals}\label{app:upper}

The allocation $y^*$ in Section~\ref{sec:profiles} tells us how many calls each interval needs. To turn it into a schedule, we must also cover steps outside $I_i$ that use a score from inside it.

\subsection{Turning the allocation into sampling rates}

To leave room in the KL budget, multiply $dy_i^*/\delta^2$ by a large constant $M$ and clip to the range of Theorem~\ref{thm:upper}. Set
\[
 B_0=\sqrt d,\qquad B_i=\min\{d,\max\{B_0,Md y_i^*/\delta^2\}\},
 \qquad \mathcal R=\sqrt d+d\Phi(\U)/\delta^2 .
\]
Since $\sum_i h_i\le1$ and $b=\delta^2/d$, feasibility of $y^*$ gives
\begin{equation}\label{eq:prof-physical}
 \begin{aligned}
 B_0+\sum_i h_i B_i
 &\le 2\sqrt d+\frac{Md}{\delta^2}\sum_i h_i y_i^*\lesssim_M\mathcal R,\\
 \frac{db}{B_0}+\sum_i\frac{d u_i}{B_i}
 &\le \frac{\delta^2}{\sqrt d}
 +\frac{\delta^2}{M}\sum_{i:y_i^*>0}\frac{u_i}{y_i^*}+\sum_{i:B_i=d}u_i
 \le \frac{\delta^2}{\sqrt d}+\frac{\delta^2}{M}+\sum_i u_i .
 \end{aligned}
\end{equation}
The last sum covers intervals where clipping reduces the rate to $d$. If $y_i^*=0$, every profile has $u_i=0$.

\subsection{Applying the schedule bound to a profile}

For $h_{\min}=\min_i h_i$, divide $[0,\bar X]$ into $\lceil 8\bar X/h_{\min}\rceil$ equal segments of length between $h_{\min}/9$ and $h_{\min}/8$. Give each segment the largest nearby rate by setting
\[
 B_P^+=\max\big(\{B_0\}\cup\{B_i:\operatorname{dist}(P,I_i)\le h_{\min}/4\}\big),
 \qquad D_P=\min\{d,L^2B_P^+\}.
\]
Use adaptive steps for $D_P<d$ and fixed steps otherwise. Each end extends by at most $h_{\min}/4+h_{\min}/8$. Thus the log length stays $O(h_i)$, as does the physical length since $|\dd t/\dd x|\le T$. The baseline covers log length $O(L)$ and physical length at most $T$. By \eqref{count:rates} and \eqref{eq:prof-physical},
\begin{equation}\label{eq:prof-total}
 D_*\lesssim L^2\left(B_0+\sum_i h_i B_i\right)\lesssim_M L^2\mathcal R .
\end{equation}
Start from a standard Gaussian and use one fit $\wh m$. If the log image of $\mathcal B$ meets $\overline I_i$, then $t\ge T/e-w$ on the block, so its log width is $O(w)=o(h_{\min})$. A rotation into $\mathcal B$ starts at a larger $t$ and shifts the log level by $\tfrac12\log(1+b_0^2/(dt^2))=O(1/d)$. Every adaptive segment reaching $\mathcal B$ is within $h_{\min}/4$ of $I_i$. Hence $\lambda_{\mathcal B}\le d/B_i$ there and $\lambda_{\mathcal B}\le d/B_0$ globally.

A block can meet several intervals, but each selected level belongs to just one $S_{\mathcal B}$ in \eqref{grid:W}. By \eqref{grid:energy} the fixed steps add at most $C\E W_{\rm fit}$. Thus up to constants the combined multiplier for a level in $I_i$ is at most $1+\lambda_{\mathcal B}\le2d/B_i$. Charge up to $u_i$ there at this rate and the remaining error, at most $b$, at $2d/B_0$. Lemma~\ref{assembly:schedule} gives
\begin{equation}\label{eq:prof-hist}
 \KL(\pi\|S)\lesssim \delta^2/L^2+db/B_0+\sum_i d u_i/B_i+O(n^{-12}).
\end{equation}
By \eqref{eq:prof-physical} this is at most $\delta^2$ for $M$ large, $c_0$ sufficiently small and $d$ sufficiently large. The cap is $O(L^8\mathcal R)$ by \eqref{eq:prof-total}.

\subsection{Completing the proof of Theorem~\ref{thm:profile}}

The cap above matches the lower bound in Appendix~\ref{app:lower} on the grid. With access to all variances, restrict the oracle to the grid. The floor contributes $rKn^{-2}=O(Ln^{-2})=o(b)$, and $h_i\ge C\ellstar\gg\Delta$ gives
\[
 r\,\#\{k:x_k\in I_i\}\frac{u_i}{h_i}
 \le r(1+h_i/\Delta)\frac{u_i}{h_i}\le C_1u_i .
\]
Thus the same schedule with $C_1\U$ and sufficiently small $c_0$ matches Appendix~\ref{app:lower}, since $\Phi(C_1\U)=C_1\Phi(\U)$.

\filbreak
\section{Reconstructing scores across an unknown interval}\label{app:recovery}
The lower bound in Theorem~\ref{thm:profile} requires widths of at least $C\ellstar$. For sufficiently short intervals in Result~2 we can reconstruct scores without locating the gap. At $B=\sqrt d$, Theorem~\ref{thm:upper} tolerates squared error of order $\delta^2/\sqrt d$, so reconstruction can amplify the background error $b=\delta^2/d$ by a factor of $o(\sqrt d)$.

\begin{lemma}[Recovery across an unknown interval]\label{lem:repair}
Suppose $W(I^c)\le b$ for an unknown interval $I$ of length at most $c\ellstar$, with $c=c(A')>0$ sufficiently small. A single random draw of levels determines Borel fields on the full grid with expected total weighted squared error $o(\delta^2/\sqrt d)$. Evaluating any one of these fields at a point takes $O_{A'}(L)$ original calls.
\end{lemma}

We fit the normalized score across a block after deleting a short run of levels. The winning fit and a fit that deletes every affected level still share many reliable observations. These suffice to control the score throughout the gap.

\subsection{Two polynomials approximate the numerator and denominator}
We need blocks wide enough that $I$ covers only a small fraction of each one it meets. On blocks this wide, \eqref{grid:disk} no longer rules out complex zeros of the denominator in \eqref{grid:analytic}. We approximate numerator and denominator separately and divide only at real points.

For an amplification bound $O_{A'}(L n^{12\epsilon})$, take $\epsilon=1/[100(1+A')]$, so $n^{12\epsilon}\le d^{0.12}$ by $\delta\ge d^{-A'}$. Set $p=400/\epsilon$, $w_0=\ellstar/(1000p)$ and partition $[0,X_*]$ into $\lceil X_*/w_0\rceil$ equal blocks of width $w\in[w_0/2,w_0]$.

At the block center $x_c$, use the analytic estimates \eqref{grid:analytic}--\eqref{grid:disk} with width $w_x=w$, moment order $q=p/2$ and envelope $n^\epsilon$. The required inequalities hold since $6qw=o(1)$, $(16q+72q^2)dw^2\le 0.001L$ and $2q\log(n^\epsilon)=400L$. The resulting good set $G$ has probability $1-O(n^{-58})$ at every real level in the block. With $z=x-x_c$ and $v_c=v(x_c)$,
\begin{equation}\label{eq:ratio}
 q_{v(x)}(y)/q_{v_c}(y)=D(z),\qquad F_x(y)=N(z)/D(z).
\end{equation}

On $G$, we have $|D|\le n^\epsilon$ and $\norm N\le C\sqrt{d+L}\,n^\epsilon$ throughout the disk, with $D\ge n^{-\epsilon}$ on the real interval. In the variable $\xi=(x-x_c)/w$ let $(P_0,Q_0)$ be the degree $m=\lceil16L\rceil$ Taylor approximations of $(N,D)$. Since the disk has radius $2$ and $|\xi|\le1/2$ on the block, Cauchy's estimate bounds the sum of the uniform errors by $C\sqrt{d+L}\,n^\epsilon4^{-m}\le n^{-20}$ and the sum of squared coefficient norms by $O((d+L)n^{2\epsilon})$. In particular
\begin{equation}\label{eq:witness}
 \tfrac12 n^{-\epsilon}\le Q_0(\xi)\le 2 n^\epsilon,\qquad
 \norm{P_0(\xi)-Q_0(\xi)F_x(y)}\le n^{-18}.
\end{equation}

\subsection{Fitting the score without knowing which observations to discard}
Let $\vartheta=(\epsilon/500)^2$. Divide each block into $M=\lceil100(m+1)/\vartheta\rceil$ equal bins and draw one grid level uniformly from each bin's interior, possible since $w/M\gg\Delta$. Reuse these draws for every fit. With $c=\vartheta/(8000p)$ we have $H\le\vartheta w_0/8\le\vartheta w/4$, so at most $MH/w+2\le k:=\lfloor\vartheta M\rfloor$ consecutive bins per block meet $I$.

For a request $(x,y)$ use the block containing $x$, breaking ties deterministically. At its sampled levels $x'_j$ record $O_j=\sqrt{v(x'_j)}\scor_{v(x'_j)}(y)$ and set $\xi_j=(x'_j-x_c)/w$. Let $D'$ range over the index sets left by deleting $k$ consecutive bins. As in \eqref{eq:witness}, clearing the denominator makes the residual linear in the coefficients. Minimize over $D'$ and $P,Q$
\begin{equation}\label{eq:fit}
 M^{-1}\sum_{j\in D'}\norm{P(\xi_j)-Q(\xi_j)O_j}^2+
 n^{-60}\norm{(P,Q)}_{\rm coef}^2 .
\end{equation}
Here $P$ is vector valued and $Q$ scalar, both of degree at most $m$. To exclude the zero fit and control division, impose $\tfrac12 n^{-\epsilon}\le Q\le 2n^\epsilon$ at all sampled nodes and at $\xi=(x-x_c)/w$. For each requested grid level and deletion, the coefficient penalty gives a coercive, strictly convex objective on a fixed nonempty polyhedron. The unique minimizer varies continuously with the observations by compactness of local sublevel sets. Choosing the first minimizing deletion therefore gives a Borel rule. Project $P(\xi)/Q(\xi)$ onto the radius-$n$ ball and divide by $\sqrt{v(x)}$. All deletions use the same $M$ replies.

\begin{figure}[tb]
\centering
\begin{tikzpicture}[x=1pt,y=1pt,every node/.style={inner sep=0pt,font=\small}]
\definecolor{scoreblue}{HTML}{155783}
\definecolor{coral}{HTML}{AA450D}
\path[use as bounding box] (0,0) rectangle (411,85);
\foreach \yy/\name in {75/{Affected nodes},55/{Nodes discarded by the fit},35/{Common retained nodes}}{
 \node[anchor=east] at (108,\yy) {\name};
 \draw[black!35,line width=.4pt] (119,\yy)--(409,\yy);}
\fill[coral!11] (230,68) rectangle (278,82);
\fill[coral!11] (246,48) rectangle (294,62);
\foreach \i in {0,...,17}{
 \pgfmathsetmacro{\xx}{126+16*\i}
 \foreach \yy/\start in {75/7,55/8}{
  \pgfmathtruncatemacro{\drop}{(\i>=\start)&&(\i<\start+3)}
  \ifnum\drop=1
    \draw[coral,line width=.88pt] (\xx-2.4,\yy-2.4)--(\xx+2.4,\yy+2.4) (\xx-2.4,\yy+2.4)--(\xx+2.4,\yy-2.4);
  \else
    \fill[black!80] (\xx,\yy) circle (1.85pt);
  \fi}
 \pgfmathtruncatemacro{\both}{(\i<7)||(\i>10)}
 \ifnum\both=1
   \fill[scoreblue] (\xx,35) circle (2.1pt);
 \else
   \draw[black!52,fill=white,line width=.6pt] (\xx,35) circle (2pt);
 \fi}
\draw[coral,line width=.9pt] (254,35) circle (3.8pt);
\draw[coral,line width=.6pt,-{Stealth[length=3pt]}] (254,14)--(254,29);
\node[text=coral] at (254,7) {Requested level};
\end{tikzpicture}
\caption{The fit may discard a different run from the one containing the corrupted scores. The dark nodes in the bottom row survive both deletions. They control the fitted ratio even at the circled level, which neither fit uses.}
\label{fig:recovery}
\end{figure}
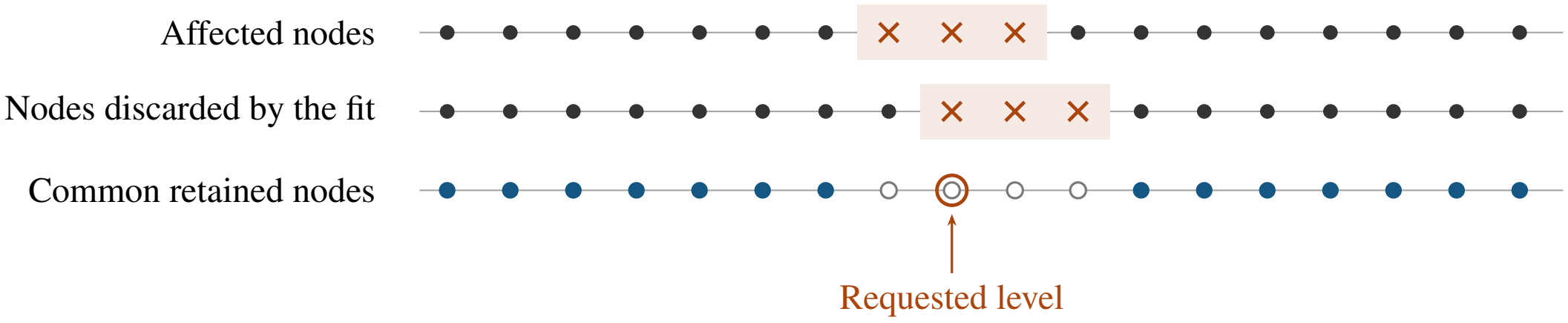

\subsection{A polynomial bound after two deletions}
Compare the chosen deletion with one covering every bin that meets $I$. At least $M-2k$ nodes survive both (Figure~\ref{fig:recovery}). Clearing denominators gives a polynomial $P Q_0-P_0 Q$ of degree at most $2m$. We show how the surviving nodes control it even inside the deleted bins.

Suppose a vector polynomial $U_0$ of degree at most $r'=2m$ has norm at most $B'$ at all but $2k$ nodes. Rescale the block to $[0,1]$. Since $\norm{U_0}^2-(B')^2$ has degree at most $2r'$, the set $\{\norm{U_0}>B'\}$ has at most $2r'+1$ components. Each bin contained in this set accounts for one of the at most $2k$ exceptional nodes. Counting these bins and two boundary bins per component bounds the total length by $(2k+2(2r'+1))/M\le3\vartheta$.

Split at the point of interest and orient the longer side as $[0,R']$, with the point at $R'\ge1/2$. On this side the closed set $A=\{\norm{U_0}\le B'\}$ has length $s\ge(1-6\vartheta)R'$. For each degree-$r'$ Chebyshev extremum $u_i$ on $[0,s]$, choose $v_i\in A$ with $|A\cap[0,v_i]|=u_i$. The map $v\mapsto|A\cap[0,v]|$ is $1$-Lipschitz, so $v_i\ge u_i$ and $|v_i-v_j|\ge |u_i-u_j|$. Thus the absolute Lagrange weights can only decrease,
\[
 |\ell_i^{(v)}(R')|
 =\prod_{j\ne i}\frac{R'-v_j}{|v_i-v_j|}
 \le\prod_{j\ne i}\frac{R'-u_j}{|u_i-u_j|}
 =|\ell_i^{(u)}(R')| .
\]
Since $R'\ge s$, the Lagrange weights at $R'$ have the alternating signs of the Chebyshev extrema. Thus $|\ell_i^{(u)}(R')|=\ell_i^{(u)}(R')T_{r'}(2u_i/s-1)$. Interpolating $U_0$ at the new nodes and the rescaled Chebyshev polynomial at the original ones gives
\begin{align*}
 \norm{U_0(R')}&\le B'\sum_i|\ell_i^{(v)}(R')|
 \le B'\sum_i|\ell_i^{(u)}(R')|\\
 &=B'T_{r'}(2R'/s-1)
 \le B'\exp(6r'\sqrt\vartheta)\le n^\epsilon B',
\end{align*}
where $\operatorname{arcosh}((1+6\vartheta)/(1-6\vartheta))=2\operatorname{artanh}(\sqrt{6\vartheta})\le6\sqrt\vartheta$.

\subsection{How errors outside the interval affect a reconstructed score}
Condition on the sampled levels. On a block put
\[
 e(y)=M^{-1}\sum_{j:x'_j\notin I}\norm{O_j-F_{x'_j}(y)}^2.
\]
For a deletion covering the bins meeting $I$, the objective \eqref{eq:fit} of $(P_0,Q_0)$ on $G$ is at most $C n^{2\epsilon}e(y)+C n^{-36}$ by \eqref{eq:witness}, including the penalty. The chosen fit costs no more. At each common node $O_j$ cancels in the difference
\[
 P Q_0-P_0 Q=(P-Q O_j)Q_0-(P_0-Q_0 O_j)Q .
\]
Each squared residual is at most $M$ times its objective, so $\norm{P Q_0-P_0 Q}^2\le CM(n^{4\epsilon}e(y)+n^{-35})$ at the common nodes. At the requested point, interpolation and the lower bounds on $Q,Q_0$ give
\[
 \left\|\frac{P}{Q}-\frac{P_0}{Q_0}\right\|^2
 \le 16 n^{4\epsilon}\norm{P Q_0-P_0 Q}^2
 \le C M n^{6\epsilon}\big(n^{4\epsilon}e(y)+n^{-35}\big).
\]
On $G$, $\norm{F_x}\le C\sqrt{d+L}\,n^{2\epsilon}<n$, so projection cannot increase the error. By \eqref{eq:ratio}--\eqref{eq:witness} the reconstructed normalized score satisfies
\[
 \norm{\widetilde F_x-F_x}^2 \le C M n^{10\epsilon}e(y)+n^{-30}\qquad(y\in G).
\]
This bound is uniform over the block even though the fitted pair may depend on the requested level.

\paragraph{From local errors to the grid.}
Each error in $e(y)$ must be integrated under its own law. On $G$ the change of density costs $q_{v(x)}/q_{v(x'_j)}\le n^{2\epsilon}$. On $G^c$ use the radius-$n$ projection and $\int\norm{F_x}^4q_{v(x)}\le d(d+2)$, since $F_x$ is a conditional mean of $-Z$. Thus at any level in the block,
\[
 \E_{q_{v(x)}}\norm{\widetilde F_x-F_x}^2\le C M n^{12\epsilon}\,\frac{1}{M}\sum_{j:x'_j\notin I} z(x'_j)+O(n^{-25}).
\]
A block carries weight $O(w)$ and each bin contains $\asymp w/(M\Delta)$ interior levels. Thus the expected coefficient of each level outside $I$ in the weighted sample mean is $O(w)M^{-1}O(M\Delta/w)=O(\Delta)$. Since $r\asymp\Delta$, $rK=O(L)$ and $M n^{12\epsilon}=o(\sqrt d)$, summing gives
\[
 \E\widetilde{\Werr}^{\,2}\le C M n^{12\epsilon} W(I^c)+O(Ln^{-25})=o(\delta^2/\sqrt d).
\]
Here $W(I^c)\le b=\delta^2/d$. This proves Lemma~\ref{lem:repair}.

\paragraph{From reconstruction to one sample.}
Condition on the levels drawn for reconstruction. The fields are now fixed Borel functions. Run the sampler of Theorem~\ref{thm:upper} at $B=\sqrt d$ with independent randomness, including fresh query levels. By convexity in the output law, the KL after averaging is at most
\[
 \delta^2/4+O(\sqrt d\,\E\widetilde{\Werr}^{\,2})=\delta^2/4+o(\delta^2).
\]
The factor $M$ per request gives $O_{A'}(\sqrt d\,L^9)$ original calls per run. Only the error outside $I$ enters the bound. Inside $I$ the replies can be arbitrary finite measurable functions.

\section{From general profiles to a single interval}\label{app:cases}

\subsection{Proof of Theorems~\ref{thm:location} and~\ref{thm:width}}\label{sec:extensions}

We prove Result~2 under the grid promise \eqref{eq:promise} and its pointwise counterpart. In the latter model we may query any $v>0$ and the jointly Borel score field satisfies, for every real $x$,
\begin{equation}\label{eq:all}
           z(x)\le n^{-2}+(E^2/H)\1_I(x).
\end{equation}
The same rates and width ranges hold in both models. In \eqref{eq:all} the extra allowance has area $E^2$. In \eqref{eq:promise} a single grid node in $I$ can carry all of $E^2$. Take $C_H$ large and $c_E$ small enough for Theorem~\ref{thm:profile} and the constant factors below.

\paragraph{Known interval (Theorem~\ref{thm:location}).}
For $H\ge C_H\ellstar$ take $\U=\{(E^2)\}$ on $I$. The grid constraint in Theorem~\ref{thm:profile} is exactly \eqref{eq:promise} since $W(I^c)+(W(I)-E^2)_+=\max\{W(I^c),\En^2-E^2\}$. As $\Phi=HE^2$, the theorem gives both bounds in either model.

For $H<C_H\ellstar$ we can enlarge $I$ to width $C_H\ellstar$ in $[0,1]$ without violating \eqref{eq:promise}. Under \eqref{eq:all} this would lower the allowed height. For $H>c\ellstar$ first restrict to the grid. At most $1+H/\Delta$ nodes lie in $I$, so $H\gg\Delta$ bounds the extra error by $O(E^2)$ and we can enlarge $I$ on the grid. For $H\le c\ellstar$ use Appendix~\ref{app:recovery}. Both give $\wt O(\sqrt d)$ calls.

For the lower bound at every width, hold $I$ fixed and vary the test windows of Appendix~\ref{app:lower}. They need only $n^{-2}$ per level, with $rKn^{-2}=o(b)$, so even at $E=0$ they force $\Omega(\sqrt{d/L})$ calls. This covers $dHE^2/\delta^2=O(\sqrt{dL})$ up to logs when $H<C_H\ellstar$.

\paragraph{Wide hidden interval (Theorem~\ref{thm:width}).}
For $H\ge C_H\ellstar$ the upper bound follows from \eqref{eq:interface} at $B=\max\{\sqrt d,C_2dE^2/\delta^2\}$ since $H\gg\Delta$ gives $\En^2=O(b+E^2)$ in either model. Choose $C_2$ large and then $c_E$ small enough that $B\le d$.

For the lower bound take $J\asymp1/H$ disjoint candidate intervals in $[0,1]$, skipping alternate ones to avoid shared endpoints. All constrain the same reference run. For $\U=\{E^2\mathbf e_i:1\le i\le J\}$ the hull consists of $E^2p$ for probability vectors $p$. Cauchy--Schwarz, tight at uniform $p$, gives
\[
     \Phi(\U)=H E^2\max_p\left(\sum_{i=1}^J\sqrt{p_i}\right)^2
             =JH E^2\asymp E^2 .
\]
Thus the number of locations cancels the saving from the width in Theorem~\ref{thm:profile}.

\paragraph{Short hidden interval (Theorem~\ref{thm:width}).}
For $H\le c\ellstar$ the baseline lower bound still applies. The sampler in Appendix~\ref{app:recovery} matches it using only $W(I^c)\le b$, which follows also from \eqref{eq:all} since $rKn^{-2}=o(b)$. This matters for $H\ll\Delta$, when one node could contribute $(r/H)E^2$.

\paragraph{Intermediate widths.}
For hidden $I$ with $c\ellstar<H<C_H\ellstar$, we still have $\En^2=O(b+E^2)$. If $E/\delta\le d^{-1/4}$, \eqref{eq:interface} at $B=C_4\sqrt d$ for large $C_4$ gives $\wt O(\sqrt d)$ calls, covering all widths at this accuracy. The full dependence on $E$ here remains open.

\subsection{Fixed height and the role of the background}

In \eqref{eq:all}, fix the height by setting $E^2=H\rho^2$ with $\rho\le c_\rho\delta$ for a small constant $c_\rho$. For all widths,
\begin{equation}\label{eq:height}
 \mathcal Q_{\rm hid}^{\rm peak}=\wt\Theta(\sqrt d+dH\rho^2/\delta^2),\qquad
 \mathcal Q_{\rm loc}^{\rm peak}=\wt\Theta(\sqrt d+dH^2\rho^2/\delta^2).
\end{equation}
The area accounts for one factor of $H$, and knowing the location gives the other. At $H=d^{-1/4}$ the hidden and known costs are nearly $d^{3/4}$ and $\sqrt d$ for $\rho=c_\rho\delta$, versus $d$ and $d^{3/4}$ for fixed $E=c_E\delta$.

For $H\ge C\ellstar$, substituting $E^2=H\rho^2$ gives \eqref{eq:height}. For $H<C\ellstar$ the interval contains at most $1+H/\Delta$ grid points, so
\[
 \En^2\le rKn^{-2}+r(1+H/\Delta)\rho^2\lesssim Ln^{-2}+(H+\Delta)\rho^2 .
\]
In \eqref{eq:interface} take $B\asymp\sqrt d+d(H+\Delta)\rho^2/\delta^2=O(\sqrt{dL})$. Up to logs, the baseline absorbs both extra terms in \eqref{eq:height}.

The background allowance $b=\delta^2/d$ serves two purposes. It leaves room for the reconstruction loss in Appendix~\ref{app:recovery} and lets the lower bound cancel tiny but detectable score changes outside $I$.

\paragraph{Other positive background allowances.}
On the grid, fix $A_b>0$ and suppose $b\ge n^{-A_b}$ and $b+\sup_{u\in\U}\sum_i u_i\le c_0\delta^2$. For widths at least $C(A_b)\ellstar$ the rate becomes
\[
           \wt\Theta\!\left(\sqrt d+\frac{d}{\delta^2}\big(b+\Phi(\U)\big)\right).
\]
To control the term $db/B_0$ in \eqref{eq:prof-hist}, set
\[
 B_0=\min\{d,\max\{\sqrt d,Mdb/\delta^2\}\},\qquad
 db/B_0\le\delta^2/M+b .
\]
Each $B_i$ rises by at most $B_0-\sqrt d$. Since $\sum_i h_i\le1$, this adds $O_M(db/\delta^2)$ to the work in \eqref{eq:prof-physical}, proving the upper bound.

For the converse, take $c_0\le c_E^2$. All inputs with $\En^2\le b$ are admissible, so Theorem~\ref{thm:main} with $E=\sqrt b\ge d^{-(1+A')A_b/2}$ gives the background term. For the profile term use $p=n^{A_b+2}$ in Lemma~\ref{books:common} and Appendix~\ref{app:lower}, so $rKp^{-2}=o(b)$. Increasing the width constant covers $\log p=(A_b+2)L$ in the tail bounds. The larger bound gives the claimed rate.

\subsection{How much of the location needs to be communicated?}

For $0\le E\le c_E\delta$ in \eqref{eq:promise}, a public deterministic encoder sees only $I$ and sends one of $2^\ell$ labels. The sampler must succeed for every input and every interval witnessing its promise. For $C\ellstar\le H\le1$ and arbitrary left endpoints in $[0,1-H]$, the optimal worst-case cap over encoder and sampler pairs is
\begin{equation}\label{eq:bits}
 \wt\Theta\!\left(\sqrt d+
 \frac{d E^2}{\delta^2}\max\{H,2^{-\ell}\}\right).
\end{equation}
For the lower bound restrict to $J=\lfloor1/H\rfloor$ intervals $[(j-1)H,jH]$. At least $m=\lceil J/2^\ell\rceil$ share a label. Taking every other one in order leaves at least $m/2$ disjoint closed intervals. They constrain the same reference run, so the hidden-interval calculation above gives $\Phi\ge mHE^2/2$. Since $mH\asymp\max\{H,2^{-\ell}\}$, this proves the lower bound even for this finite list.

For an upper bound on the list, group consecutive intervals in batches of $m$. Each batch fits in an interval of width $mH$, so Theorem~\ref{thm:location} applies. In particular, for $H=1/J$ the optimal cap is $\wt\Theta(\sqrt d+(dE^2/\delta^2)m/J)$. For arbitrary locations with $H<1$, partition $[0,1-H]$ into $2^\ell$ equal cells and send the cell of the left endpoint, breaking ties deterministically. Each label then needs width only $H+(1-H)2^{-\ell}\le2\max\{H,2^{-\ell}\}$. Apply the same theorem to these intervals. For $H=1$ the interval is already known.

\filbreak
\section{The largest score error compatible with sampling}\label{app:threshold}

Section~\ref{sec:limit} used the identity $-K'=z$ to find the critical constant. We first show that a finite sampler can attain it up to the stated margin. We control the initial law in Section~\ref{sec:start:new} and the rest of the path in Section~\ref{sharp:upper}. Section~\ref{sharp:pair} then proves the converse by placing the drop in $K$ where the budget allows it.

\begin{theorem}[Query bounds near the feasibility threshold]\label{thm:sharp}
Put $\omega=(dL)^{-1/2}$ and $\kappa_d=r/\Delta-1/d$. Use the weighted grid budgets \eqref{eq:promise} and \eqref{eq:budget} with $d^{-A'}\le\delta\le1/10$. For some constants $C_0,C_H>0$, the total query rates of Theorems~\ref{thm:location} and~\ref{thm:width} and \eqref{eq:bits} extend to
$0\le E^2/\delta^2\le\kappa_d-C_0\omega$ in the same width ranges, with $C_H$ as the large width constant. For $C_H\ellstar\le H\le1$, both with and without location information,
\begin{equation}\label{eq:sharp-location}
 \kappa_d-C_0\omega
 \le \Estar(H)^2/\delta^2
 \le \kappa_d+n^{-10}<2 .
\end{equation}
Under the total error promise \eqref{eq:budget} alone, the supremum $E_{\mathrm{crit,tot}}$ of feasible budgets satisfies
\begin{equation}\label{eq:sharp-total}
 \frac r\Delta-\frac{C}{L^2}
 \le \frac{E_{\mathrm{crit,tot}}^2}{\delta^2}
 \le \frac r\Delta-\frac{c\delta^2}{L^2} .
\end{equation}
Equation~\eqref{eq:rate} holds for $E\ge d^{-A}$ with $E^2/\delta^2\le r/\Delta-C/L^2$. At either displayed upper bound on $E^2/\delta^2$, sampling can fail even if the estimated scores at all positive variances are revealed. The budget is still measured on the public grid.
\end{theorem}

The distinct-level guarantee of Theorem~\ref{thm:main} retains its original error range. For fixed $\delta$, \eqref{eq:sharp-total} gives $E_{\mathrm{crit,tot}}^2/\delta^2=2-\Theta_\delta(L^{-2})$ since $r/\Delta=2+O(\Delta)$. This deficit accounts for the three outcomes in Section~\ref{sec:limit}.

\subsection{Starting with a short part of the same sampler}\label{sec:start:new}

A Gaussian start can cost order $\delta^2/L^2$ in KL. This fits the margin in \eqref{eq:sharp-total}, but exceeds the $O(\omega\delta^2)$ available in \eqref{eq:sharp-location}. The interval promise gives us a way to improve the start. Even when $I$ is hidden, all levels with $x>1$ lie outside $I$ and share a budget of $b$. There we can afford to repeat a short cycle that preserves $p_a$ and contracts distances under the exact dynamics.

\begin{lemma}[Initialization under the interval promise]\label{warm:new}
Under \eqref{eq:promise} we can generate a starting law $S_a$ without knowing $I$.
The initialization is independent of the later reconstruction, uses $O(L^4)$ calls
on every run and satisfies
\[
 \KL(p_a\|S_a)\le C L b=o(\omega\delta^2).
\]
\end{lemma}
\begin{proof}
Couple two exact runs, one from the sampler's Gaussian start and one from $p_a$. Comparing with the first costs nothing at initialization. By the final reset the runs are close enough to switch to the second at little cost.

A cycle runs from $a$ to $2a$, then resets $y$ to $(y+\sqrt3\,G)/2$ for a fresh standard Gaussian $G$. The exact dynamics send $p_a$ to $p_{2a}$ and the reset maps $p_{2a}$ back to $p_a$. Start the sampler at a standard Gaussian. For all $N=\lceil100L\rceil$ cycles use the fixed steps of Section~\ref{trans:fallback} with one independent fit $\wh m$ from Sections~\ref{grid:sample}--\ref{grid:fit}. Each cycle has $\lceil3a^2R^2d/\beta^2\rceil=O(1)$ steps. With $O(L^2)$ drift evaluations per step and $O(L)$ calls per evaluation, the cap is $O(L^4)$.

\lead{Contraction} Start the exact diffusions at $Z$ and $Z+aX$ for independent $Z\sim\N(0,\I)$ and $X\sim\nu$. Share the Brownian increments and the first $N-1$ Gaussian resets. Write $y_j,y'_j$ for the states just before reset $j$. In squared time the drift of $U_{t^2}=tY_t$ has derivative bounded in operator norm by $R^2d$. Over a cycle of squared-time length $3a^2$, Gr\"onwall bounds the growth factor in $Y$ by $(a/(2a))e^{3a^2R^2d}\le1$ for large $d$. Each shared reset halves the distance, so
\[
 \|y_N-y'_N\|\le2^{1-N}\|aX\|\le2^{1-N}aR\sqrt d .
\]

\lead{Cost of the simulated steps} For the first exact run and the sampler, record the common fit, initial state, step endpoints and first $N-1$ resets. Only the simulated steps contribute to KL. To apply the score guarantee under $p_t$ to a Gaussian start, write $\varphi$ for the standard Gaussian density. Jensen's inequality and a Gaussian tail bound give
\[
 \log\frac{p_a(z)}{\varphi(z)}\ge a\langle z,\E X\rangle-\tfrac12a^2R^2d,
 \qquad
 \Prb\{\varphi(Z)>2p_a(Z)\}\le e^{-c/(a^2d)}=O(n^{-100}).
\]
On the complementary event the initial submeasure is dominated by $2p_a$. Exact transitions and resets preserve domination by $2p_t$. On the exceptional set both drifts of $U_s$ have norm at most $R\sqrt d$, so the drift term in \eqref{trans:fixed} costs at most $\tfrac12(2R\sqrt d)^2(3a^2)=6R^2a^2d$ per cycle per unit mass.

The first exact run is independent of the fit. Blocks meeting $[a,2a]$ end by $2a+w=o(1)$, so every node they use has $x>1$ and lies outside $I$. By \eqref{grid:energy} and \eqref{grid:W},
\[
 \E\!\int_a^{2a} t\,\E_{p_t}\|\wh m_t-m_t\|^2\dd t
 \lesssim \sum_{\mathcal B:\,\mathcal B\cap[a,2a]\ne\varnothing}\E W_{\mathcal B}
 \lesssim b+n^{-16}.
\]
Since $\dd(t^2)=2t\,\dd t$, \eqref{trans:fixed} bounds the KL per cycle by $O(b+n^{-16}+da^2n^{-100}+n^{-40})$.

\lead{The final reset} Given a history $\mathcal H$ ending at $y_N$, the sampler uses $K_{y_N}$ with $K_y=\N(y/2,3\I/4)$. The reference draws $y'_N$ from the coupling conditional on $\mathcal H$ and uses $K_{y'_N}$, giving marginal $p_a$. By convexity, the conditional KL of this mixture to $K_{y_N}$ is at most
\[
 \E\!\left[\KL(K_{y'_N}\|K_{y_N})\mid\mathcal H\right]
 =\tfrac16\E\!\left[\|y_N-y'_N\|^2\mid\mathcal H\right]
 \lesssim 4^{-N}a^2d .
\]
The chain rule and data processing give
\[
 \KL(p_a\|S_a)
 \lesssim N(b+n^{-16}+da^2n^{-100}+n^{-40})+4^{-N}a^2d
 =O(Lb)=o(\omega\delta^2),
\]
since $Lb/(\omega\delta^2)=L^{3/2}/\sqrt d\to0$ uniformly.
\end{proof}

\subsection{Upper bounds on the sampling error}\label{sharp:upper}

The cycles in Lemma~\ref{warm:new} use only the background budget $b$. On the path from $a$ to $T$, a single fixed segment may carry the full budget, so a constant factor loss in fitting could exhaust our KL allowance. For all fixed segments draw the more accurate fit $\widetilde m$ of \eqref{grid:sharp-mean} independently of the initialization, mesh and adaptive fit. Since the fixed segments have disjoint interiors, Lemma~\ref{fit:new} gives the following bound for their contribution to \eqref{assembly:charge}.
\begin{equation}\label{eq:sharp-fixed}
 \E\int_{\mathcal T_f} t\,\E_{p_t}\|\widetilde m_t-m_t\|^2\,\dd t
 \le (1+C_1\omega)\frac\Delta r\,\En^2+O(n^{-16}).
\end{equation}

\paragraph{Total budget.}
Use fixed steps throughout $[a,T]$ starting at $\Gamma=\N(0,\I)$, so $\KL(p_a\|\Gamma)\le a^2R^2d/2$ by convexity. The shared cap \eqref{trans:pool} limits the $O(dL)$ steps to $O(dL)$ drift evaluations in total and adds $O(n^{-80})$ to KL. Each evaluation costs $O_{A'}(1)$ calls by Lemma~\ref{fit:new}. Combining \eqref{assembly:charge} and \eqref{eq:sharp-fixed} gives
\begin{equation}\label{eq:threshold-sampler}
 \KL(\pi\|S)\le \frac{R^2\delta^2}{8L^2}
 +(1+C_1\omega)\frac\Delta r\,\En^2+O(n^{-12}).
\end{equation}
As $\omega=o(L^{-2})$, choosing $C$ sufficiently large proves feasibility at the left endpoint of \eqref{eq:sharp-total}.

\paragraph{A wide interval.}
Under \eqref{eq:promise}, initialize as in Lemma~\ref{warm:new} and keep only the state at $a$. If $I$ is hidden, use fixed steps throughout as above. Only the first term in \eqref{eq:threshold-sampler} changes, to $o(\omega\delta^2)$.

Knowing $I$ lets us save calls away from it. For $H\ge C_H\ellstar$, use the segment schedule of Appendix~\ref{app:upper} with $B_1=d$ and choose $B_0=\sqrt{dL}$ so that $db/B_0=\omega\delta^2$. Segments within distance $H/4$ of $I$ use fixed steps and have total log length $O(H)$. All others are adaptive with $D_P=D_0=L^2\sqrt{dL}<d$. Since $|\dd t/\dd x|\le T$, \eqref{count:rates} gives $D_*\lesssim D_0+dH$ and Lemma~\ref{assembly:schedule} gives a cap of $\wt O(\sqrt d+dH)$.

Near $I$ the block width $O(1/\sqrt{dL})$ and rotation shift $O(1/d)$ sum to $o(H)$. Thus adaptive queries reach only blocks outside $I$ (Appendix~\ref{app:upper}). Each has $\lambda_{\mathcal B}=dL^2/D_0$, so disjointness and \eqref{grid:W} bound the adaptive term in \eqref{assembly:charge} by
\[
 C\frac{dL^2}{D_0}\big(b+n^{-16}\big)=O(\omega\delta^2).
\]
Combining \eqref{eq:sharp-fixed} with the initialization bound covers both cases. For $E^2/\delta^2\le\kappa_d-C_0\omega$, the background $b/\delta^2=1/d$ cancels the $-1/d$ in $\kappa_d$, giving
\[
 \begin{aligned}
 \frac{\KL(\pi\|S)}{\delta^2}
 &\le (1+C_1\omega)\frac{\Delta}{r}\frac{\En^2}{\delta^2}+C_2\omega\\
 &\le (1+C_1\omega)\frac{\Delta}{r}\left(\kappa_d-C_0\omega+\frac1d\right)+C_2\omega\\
 &=(1+C_1\omega)(1-C_0\omega\Delta/r)+C_2\omega\le 1
 \end{aligned}
\]
for sufficiently large $C_0$, since $\Delta/r\to1/2$.

\paragraph{Why the rates still match.}
For $E\le c_*\delta$ with $c_*$ small, use Theorems~\ref{thm:main}--\ref{thm:width} and Appendix~\ref{app:cases}. Take the exponent in Theorem~\ref{thm:main} larger than $A,A'$ so it covers $c_*\delta$. Above this range $(E/\delta)^2\asymp1$, so the lower bounds at $c_*\delta$ still match by monotonicity. Enlarge shorter given intervals to width $C_H\ellstar$ within $[0,1]$ for $\wt O(\sqrt d)$ calls. For $\ell$ bits use the cover in Appendix~\ref{app:cases}. Lemma~\ref{lem:repair} allows arbitrary replies inside a short hidden interval.

\subsection{A single shift works for two different targets}\label{sharp:pair}

The heat equation controls an integral, but a grid node can hit a narrow peak. Shifting the peak might help one target and hurt the other. Reflection gives both the same error curve. Scaling all latent vectors then shifts both curves together.

Let $V$ be a finite prior on the cube and $V^-$ its reflection through the origin. Given a fair sign $\Sigma=\sigma$, draw a sign $J$ with mean $\sigma\theta$ for $0<\theta<1/2$. Draw $X$ from $V$ or $V^-$ according as $J=1$ or $-1$. For independent $Z\sim\N(0,\I)$ set
\[
 Y_x=X+\sqrt{v(x)}Z,\qquad P_{\sigma,x}=\law(Y_x\mid\Sigma=\sigma),
 \qquad D_x=\law(Y_x).
\]
Supply the scores of $D_x$ for both targets. By reflection, the KL to $D_x$ and the normalized squared score error are independent of the sign. Denote them by $K(x)$ and $z(x)$. Then
\begin{equation}\label{eq:sharp-heat}
 K(x)=\mathrm I(\Sigma;Y_x)\le f:=\mathrm I(\Sigma;J)
 =\tfrac12\sum_{\pm}(1\pm\theta)\log(1\pm\theta),
 \qquad -K'(x)=z(x).
\end{equation}
For these finite Gaussian mixtures, the heat equation and integration by parts give
\[
 \partial_v\KL(p\|q)=-\tfrac12\int p\|\nabla\log(p/q)\|^2,\qquad v'(x)=2v(x),
\]
which proves the derivative identity. For general mixture weights, see \citet[Theorem~1]{zhao}. The function $f$ increases from zero to more than $0.1$ and satisfies $f\asymp\theta^2$. If a test recovers $J$ from $Y_x$ with error $e\le1/2$, the Markov chain $\Sigma\to J\to Y_x$ gives
\[
 f-K(x)=\mathrm I(\Sigma;J\mid Y_x)\le \mathrm H(J\mid Y_x)\le h_2(e).
\]

Scale every latent vector by $e^{-\tau}$ with $0\le\tau\le\Delta$ and supply the scaled mixture scores. This preserves the cube and gives $K_\tau(x)=K(x+\tau)$ and $z_\tau(x)=z(x+\tau)$, since the variance in \eqref{eq:z} cancels the squared score scaling. Identical replies force one output law $S$ for the two targets $\pi_{\pm,\tau}$. With their average $\bar\pi_\tau$,
\[
 \tfrac12\sum_{\pm}\KL(\pi_{\pm,\tau}\|S)
 =K(\tau)+\KL(\bar\pi_\tau\|S).
\]
If $K(\tau)>\delta^2$ throughout the cell, no common output can meet both tolerances. It remains to find a shift meeting the score budget. For uniform $\tau$, the cells $[x_k,x_k+\Delta]$ tile $[0,X_*+\Delta]$, so \eqref{eq:sharp-heat} gives
\begin{equation}\label{eq:sharp-shift}
 \E_\tau\En^2=\frac r\Delta\sum_k\int_{x_k}^{x_k+\Delta}z(x)\,\dd x
 =\frac r\Delta\big(K(0)-K(X_*+\Delta)\big).
\end{equation}
Restricting the sum to any subset of grid nodes gives their expected error.

\paragraph{A prescribed wide interval.}
By \eqref{eq:sharp-heat}, the error concentrates where $K$ drops from near $f$ to near zero. Placing the drop in the middle half of $I$ keeps it inside $I$ after any allowed shift.
Write $x_-,x_c,x_+$ for the quarter, half and three-quarter points of $I$. Use $\ell_w$ from Section~\ref{books:plant} and $Q_x=\law(r_0U+\sqrt{v(x)}Z)$ for a uniform sign vector $U$ independent of $Z$, so $Q_0=Q$ from Appendix~\ref{app:books}. Let $V$ be uniform on the slots of a book of $M$ independent sign words scaled by $r_0=R/3$, with $|\log M-d\mathcal I(x_c)|\le1$. Since $-\mathcal I'$ is bounded below on $[0,1]$, both $d\mathcal I(x_-)-\log M$ and $\log M-d\mathcal I(x_+)$ are at least $cdH$. The tail bound \eqref{eq:info-tail} at half of either gap is at most $n^{-80}$ for $H\ge C_H\ellstar$.

At $x_-$ declare $J=1$ if some word has $\ell_w(Y_{x_-})>u_-=(d\mathcal I(x_-)+\log M)/2$. Under $V$ the generating slot fails with probability at most $n^{-80}$. Under $V^-$ the observation comes from $-w$. Given the slot, its word $w$ and the observation $y$, the other words remain independent and uniform, each with expected likelihood ratio one. The probability that any of them passes is at most $Me^{-u_-}\le e^{-cdH}$. The generating slot cannot pass when $\ell_{-w}(y)>u_-$, since
$\ell_w(y)+\ell_{-w}(y)=-2\sum_i\log\cosh(r_0 y_i/v)\le0$.
By \eqref{eq:info-tail}, $\ell_{-w}(Y_{x_-})\le u_-$ has probability at most $n^{-80}$.

Write $V_x=V*\N(0,v(x)\I)$. At $x_+$ condition again on the generating slot, its word $w$ and the observation. Jensen's inequality over the remaining slots gives, with $\ell=\ell_w(Y_{x_+})$,
\[
 \E_{\rm book}\KL(V_{x_+}\|Q_{x_+})
 \le \E\log\frac{e^\ell+M-1}{M}
 \le e^{-cdH}+n^{-80}\log(1+2^d)\le n^{-70},
\]
since $\ell-\log M\le-cdH$ except with probability $n^{-80}$ and $\ell\le d\log 2$ always. Fix a book for which the two testing errors and this divergence sum to at most $n^{-60}$. By reflection, the two components have equal KL to $Q_{x_+}$. Their average KL to this reference bounds $\mathrm I(J;Y_{x_+})$, so with $\xi=h_2(n^{-60})$,
\[
 K(x_-)\ge f-\xi,\qquad
 K(x_+)\le \mathrm I(J;Y_{x_+})\le \KL(V_{x_+}\|Q_{x_+})\le n^{-60}.
\]

Choose $f=(1+n^{-12})\delta^2$. Since $\Delta<H/4$ and $\delta\ge1/n$, every shift gives $K(\tau)\ge f-\xi>\delta^2$. Cells based outside $I$ lie in $[0,x_-]\cup[x_+,\infty)$, whence
\[
 \E_\tau W(I^c)\le(r/\Delta)(\xi+n^{-60}),\qquad
 \E_\tau\En^2\le(r/\Delta)f .
\]
To control both budgets with one shift, choose $\tau$ with $\En^2+n^5W(I^c)$ at most its mean. For both targets,
\[
 \En^2+n^5W(I^c)
 \le\frac r\Delta\big(f+n^5(\xi+n^{-60})\big)
 \le \left(\frac r\Delta+n^{-10}\right)\delta^2 .
\]
Hence $W(I^c)\le Cn^{-5}\delta^2\le b$ and $\En^2\le b+(\kappa_d+n^{-10})\delta^2$.
This proves the impossibility claim in \eqref{eq:sharp-location} even for a specified interval. The strict inequality follows from $r/\Delta=2+2\Delta+O(\Delta^2)$ and $\Delta=o(1/d)$.

\paragraph{Total budget alone.}
By \eqref{eq:sharp-shift}, information surviving at $X_*+\Delta$ reduces the score error needed to hide the target. Two opposite points suffice.
Take $V$ concentrated at $r_0\ones$ and $f=(1+c_0\delta^2/L^2)\delta^2$ for a small constant $c_0>0$. Throughout $[0,\Delta]$ the sign of the coordinate sum decodes $J$ with error $e^{-\Omega(d)}$, so $K(\tau)>\delta^2$. At $X_*+\Delta$, the projection onto $\ones/\sqrt d$ in noise units is standard Gaussian shifted by $Ju$, where $u=r_0\sqrt d\,(a/2)e^{-\Delta}=r_0\delta e^{-\Delta}/(4L)$. For either target the probability of a positive projection differs from $1/2$ by $\theta(\Phi_{\rm G}(u)-1/2)$ in magnitude, with $\Phi_{\rm G}$ the standard normal distribution function. Pinsker's inequality gives, uniformly for small $c_0$,
\[
 K(X_*+\Delta)\ge 2\theta^2\big(\Phi_{\rm G}(u)-1/2\big)^2
 \ge c_2\delta^4/L^2 ,
\]
since $\theta^2\asymp f\asymp\delta^2$ and $\Phi_{\rm G}(u)-1/2\asymp u$. Take $c_0<c_2/2$ and a shift no worse than the mean in \eqref{eq:sharp-shift}. Then
\[
 \En^2/\delta^2\le(r/\Delta)\big[1-(c_2-c_0)\delta^2/L^2\big],
\]
which proves the upper bound in \eqref{eq:sharp-total}. \hfill$\square$

\section{Per-level error bounds and finer grids}\label{app:uniform}

In the model of \citet{xp} the sampler may query any $\sigma>0$, with $\sigma^2 e_v^2\le\eps^2$ at $v=\gamma^2+\sigma^2$. The logarithmic factor in the weighted grid bound persists in KL even with access to every level.

\subsection{From per-level error bounds to a weighted guarantee}

Let $\En_{\rm int}$ denote the error in \eqref{eq:budget} restricted to $2\le k<K$, avoiding the singularity at $\sigma=0$. For $d^{-A'}\le\delta\le 0.1$ and fixed $A'>0$, Section~\ref{sec:results} gives $v_k=\gamma^2(1+r)^{k-1}$, $r\asymp1/(dL)$ and $K=O(dL^2)$. Since $\Delta_k=rv_k$ and $(1+r)^j-1\ge jr$,
\begin{equation}\label{uniform:transfer}
 \En_{\rm int}^2
 \le\eps^2\sum_{k=2}^{K-1}\frac{rv_k}{v_k-\gamma^2}
 \le\eps^2\left(rK+\sum_{j=1}^{K-2}\frac1j\right)
 \lesssim \eps^2 L .
\end{equation}
The sampler in Theorem~\ref{thm:upper} never queries the endpoints, so we can assign them exact scores and take $\En=\En_{\rm int}$.

A single level can exhaust the grid budget, so the converse fails. Adding a vector of norm $E/\sqrt{\Delta_k}$ to the exact score at just one interior $v_k\ge2\gamma^2$ gives $\En_{\rm int}=E$ yet $\sqrt{v_k-\gamma^2}\,e_{v_k}\ge E/\sqrt{2r}$.

\begin{corollary}\label{uniform:cost}
Fix $A,A'>0$ and suppose $d^{-A'}\le\delta\le 0.1$ and $d^{-A}\le\eps\le c\delta/\sqrt L$ for sufficiently small $c$. Under \eqref{books:uniform} the smallest worst-case query cap for either $\KL(\pi\|S)\le\delta^2$ or $\HH(\pi,S)\le\delta$ is
\[
 \widetilde\Theta\!\left(\sqrt d+d\eps^2/\delta^2\right).
\]
For fixed $\delta$ the cap for $\TV(\pi,S)\le\delta$ is $\widetilde\Theta(\sqrt d+d\eps^2)$. The same statements hold for access and promises restricted to the interior grid.
\end{corollary}
\begin{proof}
By \eqref{uniform:transfer}, take $E=C\eps\sqrt L$ in Theorem~\ref{thm:main} and apply $\TV\le\HH\le\sqrt{\KL}$. The lower bounds of Theorem~\ref{books:theorem} allow every $\sigma>0$, so they also hold on the interior grid.
\end{proof}

\subsection{Error can accumulate over logarithmically many noise scales}

Biasing a sign changes the score most where the sign becomes hard to infer. With one sign at each of $\Theta(\log d)$ scales, the errors peak at different levels and all biases remain visible at the target variance.

Let $\mathcal R_D$ be the infimum of the worst-case loss $D(\pi,S)$ under \eqref{books:uniform} over samplers with any finite call cap and access to every $\sigma>0$.

\begin{proposition}\label{uniform:floor}
For fixed $A>0$ and $d^{-A}\le\eps\le1$,
\[
 \mathcal R_{\KL}\asymp_A\eps^2\log d,\qquad
 \mathcal R_{\HH^2}\asymp_A\min\{1,\eps^2\log d\}.
\]
\end{proposition}
\begin{proof}
Use the interior grid at $\delta_0=\min\{0.1,\eps\}$. Theorem~\ref{thm:upper} at $B=d$ and \eqref{uniform:transfer} give forward KL at most $\delta_0^2/4+C\eps^2\log(d/\delta_0)=O_A(\eps^2\log d)$. Use $\HH^2\le\min\{2,\KL\}$ for the second upper bound.

\lead{One oracle for many targets}
Repeat $RU_j$ on disjoint blocks of $2^j$ coordinates for $0\le j<k=\lfloor\log_2(d+1)\rfloor$, setting unused coordinates to zero. Under target $\theta\in\{-1,1\}^k$, the signs $U_j$ are independent with means $\theta_j\tanh\alpha$, $\alpha=\eps/4$. Supply every target with the scores for unbiased signs.

At variance $v=\gamma^2+\sigma^2$, projecting block $j$ onto its constant unit vector and dividing by $\sqrt v$ gives $W_j=r_jU_j+G_j$, with $r_j=R\sqrt{2^j/v}$ and $G_j$ standard normal. The posterior mean of $U_j$ given $W_j$ is $\tanh(r_jW_j+\theta_j\alpha)$. The score difference on this block lies along that unit vector with magnitude
\[
 \frac{r_j}{\sqrt v}\left|\tanh(r_jW_j+\theta_j\alpha)-\tanh(r_jW_j)\right|
 \le\frac{r_j}{\sqrt v}\alpha e^{2\alpha}\sech^2(r_jW_j),
\]
since $|(\log\sech^2)'|\le2$. By symmetry we may evaluate the even function $\sech^4(r_jW_j)$ under unbiased signs. The resulting density of $W_j$ is $\varphi(w)e^{-r_j^2/2}\cosh(r_jw)$, where $\varphi$ is the standard normal density. Thus for $G\sim\N(0,1)$,
\[
 \E\sech^4(r_jW_j)=e^{-r_j^2/2}\E\sech^3(r_jG)\le e^{-r_j^2/2}.
\]
By orthogonality and $\sigma^2\le v$,
\[
 \sigma^2 e_v^2\le\alpha^2e^{4\alpha}\sum_j r_j^2e^{-r_j^2/2}
 \le\alpha^2e^{4\alpha}\sum_j\int_{r_j^2/2}^{r_j^2}2e^{-x/2}\dd x
 \le4\alpha^2e^{4\alpha}<\eps^2,
\]
where the intervals have disjoint interiors because $r_{j+1}^2=2r_j^2$.

\lead{Detecting the biases at the target variance}
At variance $\gamma^2$ even the smallest block has signal-to-noise ratio $R/\gamma>2$. Take the signs of the block sums, breaking ties deterministically. The projected output law $S'$ is common to all $\theta$. The projected target $P_\theta$ is a product of signs with means $\theta_j b_j$, where
\[
 b_j=(2\Phi_{\rm G}(R\sqrt{2^j}/\gamma)-1)\tanh\alpha\ge0.95\eps/8 .
\]
Here $\Phi_{\rm G}$ is the standard normal cdf and $\tanh\alpha\ge\alpha/2$ for $\alpha\le1/4$. For uniform $\theta$, the mixture $U=\E_\theta P_\theta$ is uniform. Splitting the log ratio at $U$ and applying Pinsker's inequality to each sign gives
\[
 \E_\theta\KL(P_\theta\|S')
 =\E_\theta\KL(P_\theta\|U)+\KL(U\|S')\ge\tfrac12\sum_j b_j^2 .
\]
For Hellinger distance, average the affinity over the independent signs. Since $(1+\sqrt{1-b_j^2})/2\le1-b_j^2/4$, Cauchy--Schwarz gives
\begin{align*}
 \E_\theta\sum_x\sqrt{P_\theta(x)S'(x)}
 &=\left(\sum_x\sqrt{U(x)S'(x)}\right)
   \prod_j\frac{\sqrt{1+b_j}+\sqrt{1-b_j}}2\\
 &\le\prod_j(1-b_j^2/4)^{1/2}
 \le\exp\!\left(-\tfrac18\sum_j b_j^2\right).
\end{align*}
Thus $\E_\theta\HH^2(P_\theta,S')\ge 2(1-\exp(-\sum_j b_j^2/8))$. Since $\sum_j b_j^2\gtrsim\eps^2\log d$ and both divergences decrease under projection, the worst-case losses have the claimed lower bounds.
\end{proof}

\subsection{A finer grid for smaller tolerances}
Under \eqref{eq:budget} we can extend Theorem~\ref{thm:upper} to all $0<\delta\le1/10$. For $L\le d^{1/4}$ the proof in Section~\ref{assembly:single} applies since $\Delta M_g^2/w=O(L^{3/2}/\sqrt d)=o(1)$ for fixed $\lambda$, $T\zeta=o(\min_i\ell_i)$ and $e^{-\Omega(d)}=O(n^{-500})$.

For $L>d^{1/4}$ we have $BL^2>d$, so the fixed mesh suffices. The shortest bins may now have no interior grid point. To ensure one in each bin, divide each bin's log image of length $l$ into $\max\{2,\lceil l/\Delta\rceil\}$ equal pieces. Their endpoints give $O((d+L)L^2)$ nodes since the lengths sum to $X_*$ and there are $O(\sqrt d L^{3/2})$ bins. Replace $r$ in the budget by $b_k=v_{k+1}/v_k-1$, repeating the last ratio at the endpoint.

In each interior bin $i$, draw a node strictly inside it with probability proportional to $b_k/\alpha_k$, where $\alpha_k=s\,t'(\phi_k)/t_k$ as in Appendix~\ref{app:grid}. Here $\int_i\alpha^{-1}|\dd x|=1$ and both $t$ and $t'$ vary by at most constant factors. The cells starting at interior nodes cover at least half the bin in log noise, so
\[
 \sum_{j\in S_i} b_j/\alpha_j\gtrsim1,\qquad
 \E[\alpha_k\one_{\{\kappa_i=k\}}]=\frac{b_k}{\sum_{j\in S_i}b_j/\alpha_j}\lesssim b_k .
\]
The polynomial estimates in \eqref{grid:energy} require only one representative per interior bin and the width bound $dw^2=O(1/(\lambda^2L))$, valid for all $L$. Applying the fixed segment comparison proves the claim.

\section{How fixing the available levels changes the query cost}\label{app:pool}

The sampler in Theorem~\ref{thm:main} draws fresh levels on each run. Fixing them across runs lets the oracle concentrate its entire error budget there. Even unlimited queries may then be insufficient.

Fix $\Lambda\subseteq\{1,\ldots,K\}$ before seeing the input or drawing any randomness. Queries on $\Lambda$ may be repeated and adaptive, while \eqref{eq:budget} covers the full grid. Let $Q_P^*$ be the minimum worst-case call cap for \eqref{eq:target} over samplers and sets with $|\Lambda|\le P$, and $P_{\min}$ the least $P$ with $Q_P^*<\infty$. Fix $A,A'>0$ and $d^{-A'}\le\delta\le0.1$ with $d$ sufficiently large.

\subsection{How many levels must be available?}

Masking the change in target on all of $\Lambda$ gives the leading constant for large $E/\delta$. Hiding the change in a gap forces $\Lambda$ to meet every sufficiently wide interval in $[0,1]$.

\begin{theorem}[Size of a fixed set of levels]\label{pool:minimum}
Fix $0<\epsilon_0<\sqrt2$ and suppose $d^{-A}\le E\le(\sqrt2-\epsilon_0)\delta$. Put
\[
 m_1=\sqrt d\,L^{3/2},\qquad D_0=\tfrac12\log d,\qquad
 P_\star=\frac{D_0}{r}\left(\frac E\delta\right)^2 .
\]
Then
\begin{equation}\label{pool:range}
 \max\left\{c_A\sqrt{d/L},(1-o(1))P_\star\right\}
 \le P_{\min}\le C_{\epsilon_0}(m_1+P_\star).
\end{equation}
If $P_\star/m_1\to\infty$, then $P_{\min}=(1+o(1))P_\star$.
\end{theorem}

For fixed $\delta$ and fixed $0<E/\delta<\sqrt2$, we have $rK\sim 2D_0$, so the required fraction $P_{\min}/K$ tends to $(E/\delta)^2/2$. Even at $E/\delta=d^{-1/4}$, a fixed set needs $P_{\min}\sim P_\star\asymp\sqrt d\,L^2$ levels (take $A\ge A'+1/4$). Drawing levels afresh on each run takes only $O(\sqrt d\,L^{3/2})$ levels and $\widetilde O(\sqrt d)$ calls by Theorem~\ref{thm:main}.

\begin{proof}
\lead{Hiding information on the available levels}
Suppose $\Lambda$ permits sampling. Use the reflected pair of Section~\ref{sharp:pair} with a fair sign $\Sigma$, $\E[J\mid\Sigma]=\theta\Sigma$ and $X=JU$ for an independent $U\sim V$. Write $K_0(x)=\mathrm I(\Sigma;Y_x)$ and $f=\mathrm I(\Sigma;J)$. Scaling $X$ by $e^{-\tau}$ for $\tau\ge0$ preserves the cube and shifts $x$ to $x+\tau$ after rescaling the observation. By \eqref{eq:sharp-heat} the mixture score then has normalized squared error $-K_0'(x+\tau)$ for either target.

Supply the mixture score on $\Lambda$ and exact scores elsewhere. Identical replies on $\Lambda$ force average forward KL at least $K_0(\tau)$ by Section~\ref{sharp:pair}. Thus $K_0(\tau)>\delta^2$ forces the common error above budget,
\[
 \En^2=r\sum_{k\in\Lambda}[-K_0'(x_k+\tau)]>E^2 .
\]

To keep $J$ recoverable over a long range of shifts, concentrate $V$ at $R\ones$ and choose $\theta\in(0,1/2)$ with $f=(1+1/L)\delta^2$ as in \eqref{eq:sharp-heat}. For $0\le\tau\le D_-=D_0-\log L$, the coordinate sum has signal-to-noise ratio $R\sqrt d\,e^{-\tau}/\gamma\ge RL/\gamma$. Its sign estimates $J$ with error at most $e^{-cL^2}$, so Section~\ref{sharp:pair} gives $K_0(\tau)\ge f-o(\delta^2/L)>\delta^2$ throughout.

Average over $[0,D_-]$. Each available level contributes at most $rf/D_-$ since $0\le K_0\le f$, so
\[
 E^2<\E_\tau\En^2=\frac r{D_-}\sum_{k\in\Lambda}
 \big[K_0(x_k)-K_0(x_k+D_-)\big]\le\frac{r|\Lambda|f}{D_-}.
\]
Consequently $|\Lambda|>D_- E^2/(rf)=(1-\log L/D_0)P_\star/(1+1/L)$.

\lead{Covering the range of levels}
Suppose $\Lambda$ misses a closed interval $I\subset[0,1]$ of width $C_A\sqrt{L/d}$ in log noise. Use the reflected codebook of Section~\ref{sharp:pair} with $f=2\delta^2$ to concentrate the drop of $K_0$ in the gap. At the quarter and three-quarter points $x_-,x_+$ of $I$ this gives
\[
 K_0(x_-)\ge f-h_2(n^{-2A-30}),\qquad K_0(x_+)\le n^{-2A-30},
\]
where $h_2$ is binary entropy. Increasing $C_A$ makes the tails in \eqref{eq:info-tail} at most $n^{-2A-40}$. The testing and Jensen bounds in Section~\ref{sharp:pair} then give a single book with both testing errors and the divergence to the product law at $x_+$ bounded by $n^{-2A-30}$.

For $0\le\tau\le\Delta<|I|/4$, we have $K_0(\tau)\ge K_0(x_-)>\delta^2$. The cells $[x_k,x_k+\Delta]$ for $k\in\Lambda$ have disjoint interiors and avoid $(x_-,x_+)$. Averaging again, now over $[0,\Delta]$, gives
\begin{align*}
 E^2<\E_\tau\En^2
 &=\frac r\Delta\sum_{k\in\Lambda}\int_{x_k}^{x_k+\Delta} -K_0'(x)\,\dd x\\
 &\le\frac r\Delta\big[f-K_0(x_-)+K_0(x_+)\big]=o(d^{-2A})\le E^2,
\end{align*}
a contradiction. Packing disjoint intervals in $[0,1]$ yields $|\Lambda|\gtrsim_A\sqrt{d/L}$ regardless of the number of calls.

\lead{Choosing enough levels}
In each interior bin of Section~\ref{grid:sample}, retain $T_i\subseteq S_i$ and draw one node with probability proportional to $a_k$. By \eqref{grid:draw} each retained $z(x_k)$ has expected weight $1/\sum_{j\in T_i}a_j$. Since $\sum_k z(x_k)\le E^2/r$, we need this weight slightly below $r\delta^2/E^2=D_0/P_\star$ to absorb the fitting loss in \eqref{grid:energy}.

Fix $\lambda_0\le\lambda\le\log L$ and set $q=(1+\lambda^{-1/2})P_\star$. To reach $\sum_{j\in T_i}a_j\ge q/D_0$, keep
\[
 k_i=\left\lceil (1+\lambda^{-1})\frac{q\Delta}{D_0}|S_i|\right\rceil
\]
nodes with largest $a_j$ per interior bin, breaking ties by index. Since $P_\star\Delta/D_0=(\Delta/r)(E/\delta)^2\le(\sqrt2-\epsilon_0)^2/2<1$, large enough $\lambda_0$ ensures $1\le k_i\le |S_i|$. The average $a_j$ can only increase, so \eqref{grid:weightmass} gives
\[
 \sum_{j\in T_i}a_j\ge \frac{k_i}{|S_i|}\sum_{j\in S_i}a_j
 \ge (1+\lambda^{-1})\frac{q}{D_0}(1-o(1/\lambda))\ge q/D_0 .
\]
Fix $\Lambda=\bigcup_i T_i$ and draw fresh independent representatives across bins on each run. Averaging \eqref{grid:energy} gives
\[
 \E\int_a^T t g_t\,\dd t\le (1+C/\lambda)\frac{D_0 E^2}{r q}+O(n^{-16}).
\]
Run the fixed steps of Section~\ref{trans:fallback} from a standard Gaussian at $a$. The shared allowance \eqref{trans:pool} costs $O(dL)$ drift evaluations at $O(\lambda L)$ calls each. Since $\dd(t^2)/2=t\,\dd t$ in \eqref{trans:fixed}, the KL chain rule and convexity give
\begin{align*}
 \KL(\pi\|S)
 &\le \frac{R^2\delta^2}{8L^2}+\E\int_a^T t g_t\,\dd t+O(n^{-12})\\
 &\le \left(\frac{R^2}{8L^2}+\frac{1+C/\lambda}{1+\lambda^{-1/2}}\right)\delta^2+O(n^{-12})
 <\delta^2
\end{align*}
uniformly for sufficiently large $\lambda_0$ and $d$.

Omitting the first bin of each block gives $t_k\gtrsim w/M_g^2$ at every eligible node. Thus $x_k\le\log(CT M_g^2/w)=D_0+O(\log L)$. Summing $k_i$ and allowing one extra level per bin for rounding gives
\[
 |\Lambda|\le(1+\lambda^{-1})q\,\frac{\Delta\sum_i|S_i|}{D_0}+J_g
 \le (1+\lambda^{-1})q\left(1+O\left(\frac{\log L}{L}\right)\right)+O(\lambda^2m_1).
\]
A fixed $\lambda$ proves the upper bound in \eqref{pool:range}. When $P_\star/m_1\to\infty$, take $\lambda=\min\{\log L,(P_\star/m_1)^{1/3}\}$. Then $\lambda\to\infty$ and $\lambda^2m_1=o(P_\star)$, proving the leading constant.
\end{proof}

\subsection{How many calls are needed on a fixed set?}

Retaining a fraction $P/K$ of each bin can multiply the expected error by $K/P$. This factor also multiplies the extra calls needed to control the error.

\begin{theorem}[Query cost with restricted access]\label{pool:theorem}
Let $J_g$ be the number of interior bins in Section~\ref{grid:sample} for a fixed $\lambda$. For $2J_g\le P\le K$ and $d^{-A}\le E\le c\delta\sqrt{P/K}$ with $c>0$ sufficiently small,
\[
 Q_P^*=\widetilde\Theta\left(\sqrt d+d\,\frac KP\,\frac{E^2}{\delta^2}\right).
\]
The sampler uses at most $J_g$ distinct levels per run.
\end{theorem}
\begin{proof}
Retain the $\lceil P|S_i|/(2K)\rceil$ largest weights per interior bin and sample as above. Then $|\Lambda|\le P/2+J_g\le P$ and $\sum_{j\in T_i}a_j\ge(P/2K)\sum_{j\in S_i}a_j\ge P/(4K\Delta)$. The conditional estimates in Lemma~\ref{assembly:schedule} hold for every choice of representatives, so the proof of Theorem~\ref{thm:upper} gives
\[
 \E W_{\rm fit}\lesssim (K/P)\En^2+n^{-16},\qquad
 \KL(\pi\|S)\le\delta^2/4+C(d/B)(K/P)\En^2 .
\]
Take $B=\max\{\sqrt d,2Cd(K/P)(E/\delta)^2\}\le d$.

Conversely, fix any $\Lambda$ of size at most $P$ and allocate normalized squared error $(E')^2=E^2/(rP)$ to each available level. Since $rK=\Theta(L)$,
\[
 d^{-A-1}\le d^{-A}/\sqrt{rK}\le E'\le c\delta/\sqrt{rK}\le\delta .
\]
Use the alternatives of Appendix~\ref{app:books} at error $E'$ on $\Lambda$ and supply exact target scores elsewhere. By \eqref{books:oracle},
\[
 \En^2\le\sum_{k\in\Lambda} r v_k\frac{\gamma^2(E')^2}{2v_k^2}
 \le rP(E')^2/2\le E^2 .
\]
On $\Lambda$ the sampler sees exactly the replies from those alternatives. Its public promise stays at $E$ in every test, so the coupling and visit counts in Appendix~\ref{app:books} give
\[
 \E_Q N\gtrsim_{A+1}\sqrt{d/\log d}+\frac{d}{rP}\frac{E^2}{\delta^2}.
\]
Since $1/(rP)=(K/P)/(rK)$, the second term matches up to a logarithmic factor.
\end{proof}

In Theorem~\ref{pool:minimum}, if $P_\star/m_1\to\infty$ and $P\sim P_\star$, then $E'\sim\delta/\sqrt{D_0}$. The same lower bound applies with any exponent above $A'$ for $E'$. Thus asymptotically minimal sets require $\Omega(d/\log d)$ calls. Our construction uses $\widetilde O(d)$.

\filbreak
\section{Comparing the query bounds on a common grid}\label{app:compare}

Table~\ref{tab:compare} counts calls to a fixed grid oracle. The samplers of \citet{benton} and \citet{ccdr} choose their own evaluation times, while the lower bound of \citet{xp} excludes the target level $v_1=\gamma^2$. We show how to supply the missing evaluations in each case. We use the \href{https://proceedings.mlr.press/v306/chen26p.html}{ICML version} of \citet{ccdr} and the NeurIPS version of \citet{xp}.

\subsection{Evaluating earlier samplers on the public grid}\label{app:conversion}

The exponential integrator uses the score at the noisier end of each step. The rejection sampler uses the other end. We construct one estimate whose squared error, weighted by the variance increment, is small for either choice.

Fix the representatives from Section~\ref{grid:sample}. At $x=\log(T/t)$ convert the fitted mean back to a score by
\[
 \sqrt v\,\bar s_x(y)=t\wh m_t(ty)-ty,\qquad
 g(x):=v\,\E_{q_v}\|\bar s_x-\nabla\log q_v\|^2=t^2g_t,\qquad v=t^{-2},
\]
where $g_t$ is the mean squared error in Lemma~\ref{grid:reconstruction}. Each evaluation costs $O(L)$ public queries.

An integral bound on $g$ can miss peaks at prescribed times. We therefore shift the interior mesh points together. For $h_0\lesssim 1/(dL)$ set $N=\lceil X_*/h_0\rceil$, $h=X_*/N$ and draw $U\sim\mathrm{Unif}(0,h)$ independently. Take
\[
 \bar x_0=0,\qquad \bar x_{j+1}=U+jh\quad(0\le j<N),\qquad \bar x_{N+1}=X_* .
\]
The public query levels stay fixed. Put $V_j=\gamma^2e^{2\bar x_j}$, $D_j=V_{j+1}-V_j$ and $\bar e_j^2=g(\bar x_j)/V_j$. Then
\begin{equation}\label{compare:transfer}
 \E\sum_{j=0}^N D_j\big(\bar e_j^2+\bar e_{j+1}^2\big)
 \lesssim\E\left[h\sum_{j=0}^{N+1} g(\bar x_j)\right]\lesssim \En^2+n^{-16}.
\end{equation}
Indeed, each summand is at most $(D_j/V_j)[g(\bar x_j)+g(\bar x_{j+1})]$ with $D_j/V_j\lesssim h$. Uniformity on each cell and \eqref{grid:energy} give
\[
 \E_U\left[h\sum_{j=1}^N g(\bar x_j)\right]
 =\sum_{j=0}^{N-1}\int_{jh}^{(j+1)h}g(x)\,\dd x
 =\int_{a/2}^T t g_t\,\dd t\lesssim W_{\rm fit} .
\]
For fixed $\lambda$ the shortest bin has length $\asymp1/(\sqrt d L^{5/2})$. At either unshifted endpoint, \eqref{grid:block} gives
\[
 h g(\bar x_j)\le hT\max_i A_i\lesssim\frac{hT W_{\rm fit}}{\min_i\ell_i}
       \lesssim \frac{L^{3/2}}{\sqrt d}W_{\rm fit}=o(W_{\rm fit}).
\]
Averaging over the representatives by \eqref{grid:W} proves \eqref{compare:transfer}. Below we condition on the mesh and representatives, then use convexity of KL in the output law.

\subsection{Total calls for the exponential integrator and rejection sampling}\label{app:two-upper}

\paragraph{The exponential integrator.}
Apply \href{https://arxiv.org/pdf/2308.03686}{Theorem 2 in Appendix C} of \citet{benton} to $\law(X/\gamma)$. At Ornstein--Uhlenbeck time $s_j=\tfrac12\log(1+V_j/\gamma^2)$ the observation has law $\law(e^{-s_j}(X+\sqrt{V_j}Z)/\gamma)$. Run backwards to $s_0=(\log 2)/2$ and rescale by $\gamma e^{s_0}$ to target $\pi$. The stopping parameter they denote by $\delta$ is $s_0$, independent of our precision.

The discretization term of order $dhL$ suggests $h_0=c_1\delta^2/(dL)$. The steps $b_j=s_{j+1}-s_j$ satisfy $b_j\le h$ and $b_j\le\kappa\min\{1,s_j\}$ for $\kappa=O_\gamma(h)$. At the start of a reverse step the squared score error is $(\gamma^2+V_{j+1})\bar e_{j+1}^2$. Using $\log(1+x)\le x$ and $V_{j+1}\le 2V_j$ in the score term of their proof of Lemma~8 yields
\[
 \sum_{j=0}^N b_j(\gamma^2+V_{j+1})\bar e_{j+1}^2
 \le\sum_{j=0}^N \frac{\gamma^2+V_{j+1}}{2(\gamma^2+V_j)} D_j\bar e_{j+1}^2
 \le\sum_{j=0}^N D_j\bar e_{j+1}^2 .
\]
Their general second-moment bound applies with $\E\|X/\gamma\|^2\le R^2d/\gamma^2$. With $s_{N+1}=O(L)$ and $V_{N+1}=16dL^2/\delta^2$, the remaining contributions are bounded up to constants by
\[
 \kappa^2 d(N+1)+\kappa d s_{N+1}+\kappa R^2d/\gamma^2+(1+R^2/\gamma^2)d e^{-2s_{N+1}}
 \lesssim c_1\delta^2+\delta^2/L^2.
\]
By \eqref{compare:transfer} the KL is at most $\delta^2$ for small $c_1,c_E$ and large $d$. The $O(dL^2/\delta^2)$ steps cost $O(dL^3/\delta^2)$ calls.

\paragraph{First-order rejection sampling.}
Use Theorem~4.1 of \citet{ccdr} with $h_0=c_2/(dL)$, tolerance $n^{-6}$ and clipping threshold one. Take unit scaling, so their forward marginals are $q_{V_0},\ldots,q_{V_{N+1}}$ with added variances $D_j$. Their step condition (11) holds for small $c_2$ since
\[
 V_j/D_j\ge(e^{2h}-1)^{-1}\gtrsim dL/c_2,\qquad
 d\log(n^6)+\log^2(n^6)=O(dL).
\]
From $y_+$ at variance $V_{j+1}$ propose $y\sim q=\N(y_+,D_j\I)$. For each mark draw $u\sim\mathrm{Unif}[0,1]$ and set
\[
 W_y=\clip_1\big\langle y-y_+,\bar s_{\bar x_j}\big(uy+(1-u)y_+\big)\big\rangle .
\]
With a Gaussian start $\N(0,V_{N+1}\I)$, convexity bounds the initial KL by $R^2d/(2V_{N+1})$. Theorem~4.1 then gives, for the uncapped output law $S_\infty$,
\[
 \KL(\pi\|S_\infty)\lesssim
 \frac{R^2d}{2V_{N+1}}+(N+2)n^{-6}+\sum_{j=0}^N D_j\bar e_j^2 .
\]

A rare failure can still cost a large forward KL. To impose a deterministic cap we bound how much truncation can reduce the probability of any event. Given $y$ and the mark count $J$, the independent marks in their Algorithm~1 give mean acceptance probability $((1+\E W_y)/2)^J$. Averaging over $J\sim\mathrm{Poisson}(2)$ gives $a(y)=\exp(\E W_y-1)\ge e^{-2}$. Reject if $J>m=\lceil C_0L\rceil$. For large $C_0$, the new acceptance probability $a_m$ and $\bar a_m=\int a_m\,\dd q$ satisfy
\[
 (1-n^{-8})a(y)\le a(y)-\Prb\{J>m\}\le a_m(y)\le a(y),
 \qquad (1-\bar a_m)^m\le (1-e^{-2}/2)^m\le n^{-8}.
\]
Try at most $m$ independent proposals and draw a fresh Gaussian if all fail. For any event $A$, the truncated and original kernels $\mathsf K_m$ and $\mathsf K$ satisfy
\[
 \mathsf K_m(A)\ge [1-(1-\bar a_m)^m]\frac{\int_A a_m\,\dd q}{\bar a_m}
 \ge (1-n^{-8})^2\frac{\int_A a\,\dd q}{\int a\,\dd q}
 =(1-n^{-8})^2 \mathsf K(A).
\]
Composing these bounds gives $S_m\ge(1-n^{-8})^{2(N+1)}S_\infty$ for the capped output law. Thus truncation adds at most $-2(N+1)\log(1-n^{-8})$ to KL. Averaging over the mesh and representatives using \eqref{compare:transfer} gives KL at most $\delta^2$ for small $c_E$ and large $d$. Each of the $O(dL^2)$ steps uses at most $m^2$ marks at $O(L)$ calls per mark, hence $O(dL^5)$ calls per run.

\subsection{A lower bound with access to both endpoints}\label{app:xp-transfer}

The oracle of \citet{xp} accepts any added noise standard deviation $\sigma>0$ and has $L^2$ score error at most $\eps/\sigma$ at total variance $\gamma^2+\sigma^2$. In their Theorem~2.1(4) take $p=2$, $\rho=0.01$ and fixed $a\ge1$. With at most $d^a$ calls and too few levels on every execution path, the TV error is at least $1-\rho$ with probability at least $1-\rho$ over their instances. Thus a uniform TV guarantee below $0.99$ requires at least a constant times
\[
 B_d=\frac{d\log(R/\gamma)}{\sqrt{dH_0}+H_0}\asymp\sqrt{d/\log d}
\]
distinct levels. Here $H_0=\log(d/\eps)+\log(R/\gamma)$, $R,\gamma$ are fixed and $d^{-O(1)}\le\eps\le1$.

By \eqref{uniform:transfer} the interior levels contribute $O(\eps^2 L)$ to the error budget. At $v_1=\gamma^2$ the oracle would require $\sigma=0$. A slight contraction of the signal makes every required noise level positive.

Set $b=\sqrt{1-1/d}$ and run our sampler for the latent vector $bX$, which remains in the cube. For a query at $(v_k,y)$ return $b^{-1}s_{\sigma_k}^{\rm in}(y/b)$ with $\sigma_k^2=v_k/b^2-\gamma^2>0$. This preserves both counts. Since $b(X+\sqrt{\gamma^2+\sigma_k^2}Z)=bX+\sqrt{v_k}Z$, the squared error is at most $\eps^2/(v_k-b^2\gamma^2)$. Separating the first level and using $(1+r)^j-1\ge jr$ gives
\[
 \sum_{k=1}^K\frac{\Delta_k}{v_k-b^2\gamma^2}
 =rd+\sum_{j=1}^{K-1}\frac{r(1+r)^j}{(1+r)^j-b^2}
 \le rd+\sum_{j=1}^{K-1}\left(r+\frac1j\right)=O(L).
\]
Thus $\eps=c_3 E/\sqrt L$ with small $c_3$ meets the full promise and remains at least inverse polynomial.

By Pinsker's inequality the output divided by $b$ is within $\delta/\sqrt2$ of $\law(X+\gamma Z/b)$ in TV. Conditional on $X$, changing the variance from $\gamma^2/b^2$ to $\gamma^2$ costs $d(b^{-2}-1-\log b^{-2})/2=O(1/d)$ in KL. Hence the TV error for the original target is at most $\delta/\sqrt2+O(d^{-1/2})$, giving the claimed lower bound.

\subsection{A Jacobian threshold can be linear in the dimension}\label{app:peak}

The faster variant in Theorem~4.4 of \citet{ccdr} uses a bound on the Jacobian of the true score $s_v^\star=\nabla\log q_v$. With unit scaling, their Assumption~4.3 requires that at each variance $v$ in the schedule,
\[
 \Prb_{Y\sim q_v}\{v\|\nabla s_v^\star(Y)\|_{\op}>L_\eps\}\le\eps^2/d^8 .
\]
Even at the target variance this can require $L_\eps$ of order $d$. For a sharp probability bound over a class of analytic densities, see \citet[Corollary~5.1]{gaojiao}.

\begin{proposition}\label{prop:code}
For $R=1$ and $\gamma=1/4$, there are laws $\nu$ on the cube of intrinsic dimension $\Theta(d)$ in the sense of Definition~4.6 of \citet{ccdr} such that
\[
 \Prb_{Y\sim q_{\gamma^2}}\{\gamma^2\|\nabla s_{\gamma^2}^\star(Y)\|_{\op}\ge c d\}\ge c'/d
\]
for absolute $c,c'>0$ and all sufficiently large $d$.
\end{proposition}
\begin{proof}
For well-separated codewords, the posterior variance is large when the true word and its competitors both carry substantial mass. We find a single signal strength at which this happens with probability $\Omega(1/d)$, then rescale the code to put this transition at the target noise level.

Choose $M=\lfloor e^{d/32}\rfloor$ sign vectors at pairwise squared distance at least $d$, and let $X$ be uniform on them. Independent signs work with positive probability since Hoeffding bounds the failure probability by $M^2e^{-d/8}=o(1)$.

Draw $Z\sim\N(0,\I)$ independently of $X$. Along $y_t=tX+Z$, let $q(t)$ be the posterior probability assigned to the true codeword $X$. For a competitor $W$ put $\Delta=W-X$. Its log posterior odds against $X$ are
\[
  b_W(t)=t Z\cdot\Delta-t^2\|\Delta\|^2/2,\qquad
  q(t)=(1+\textstyle\sum_{W\ne X}\exp(b_W(t)))^{-1}.
\]
Let $\mathcal G$ be the event that $\|Z\|\le2\sqrt d$ and $Z\cdot\Delta\le\|\Delta\|^2/2$ for every competitor. Conditional on $X$, the second condition fails with probability at most $Me^{-d/8}$ by a Gaussian union bound, so $\Prb(\mathcal G)=1-o(1)$. On $\mathcal G$, taking $t_0=1/512$ gives
\[
 \begin{aligned}
 b_W(t_0)&\ge -(4t_0+2t_0^2)d &&\Longrightarrow&
 q(t_0)&\le [1+(M-1)e^{-(4t_0+2t_0^2)d}]^{-1}<1/4,\\
 b_W(2)&\le -\|\Delta\|^2\le-d &&\Longrightarrow&
 q(2)&\ge [1+(M-1)e^{-d}]^{-1}>3/4
 \end{aligned}
\]
for large $d$, since $4t_0+2t_0^2<1/32$. On $\mathcal G$ throughout $[0,2]$, $|q'|\le\max_{W\ne X}|b'_W|\le12d$. Thus $q$ spends at least $1/(24d)$ units of time in $[1/4,3/4]$ between $t_0$ and $2$. Averaging gives a deterministic $t^\circ\in[t_0,2]$ with
\[
 \Prb\{\mathcal G,\ q(t^\circ)\in[1/4,3/4]\}\ge (1-o(1))/(48d).
\]

For $u=X/\sqrt d$, each competitor satisfies $u\cdot(X-W)=\|\Delta\|^2/(2\sqrt d)\ge\sqrt d/2$. At $t=t^\circ$ write $C_t(y)=\Cov(X\mid y_t=y)$. Splitting the posterior according to whether the word equals $X$ gives, on the event above,
\[
 \|C_t(y_t)\|_{\op}\ge u^\top C_t(y_t)u
 \ge q(t)(1-q(t))\,d/4\gtrsim d .
\]

Now take $b=\gamma t^\circ\in[1/2048,1/2]$ and $\nu=\law(bX)$. Then $Y=bX+\gamma Z=\gamma y_{t^\circ}$ has law $q_{\gamma^2}$. Differentiating the Gaussian mixture gives
\[
 \gamma^2\nabla s_{\gamma^2}^\star(Y)
 =\gamma^{-2}\Cov(bX\mid Y)-\I
 =(t^\circ)^2 C_{t^\circ}(y_{t^\circ})-\I .
\]
Since $t^\circ\ge1/512$, the operator norm is at least $cd$ for large $d$ on the same event. The scaled words are at least $b\sqrt d$ apart, so their covering number at radius $\gamma/\sqrt d$ is $M$. Thus the intrinsic dimension is $1+\log M=\Theta(d)$.
\end{proof}
At fixed $\eps$, the probability $c'/d$ exceeds the allowed $\eps^2/d^8$. Hence $L_\eps=\Omega(d)$ is necessary on these examples. The matching upper bound follows from the covariance formula since $v\ge\gamma^2$ and the posterior covariance has trace at most $d$.

\end{document}